\documentclass[letterpaper]{article} 
\usepackage[preprint]{aaai2027}
\usepackage[hyphens]{url}  
\usepackage{graphicx} 
\usepackage{natbib}  
\usepackage{caption} 
\usepackage{textcomp}
\usepackage{booktabs}
\usepackage{multirow}
\usepackage{amsmath}
\usepackage{amssymb}

\usepackage{subfig}
\usepackage{algorithm}
\usepackage{algpseudocode}

\newcommand{\std}[1]{\ensuremath{\pm}\,#1}
\newcommand{\best}[1]{\textbf{#1}}
\newcommand{\second}[1]{\underline{#1}}

\title{Class-Structured Optimal Transport Flow Matching for Joint Classification of Hyperspectral and LiDAR Data} 

\author{
    Yuechen Zhao\equalcontrib\textsuperscript{\rm 1},
    Quan Zhang\equalcontrib\textsuperscript{\rm 1},
    Weilong Zhu\textsuperscript{\rm 1},
    Yongquan Feng\corresponding\textsuperscript{\rm 1},
    Dongzi Wang\textsuperscript{\rm 2},
    Yuanxi Peng\textsuperscript{\rm 1}
}

\affiliations{
    \textsuperscript{\rm 1}College of Computer Science and Technology,
    National University of Defense Technology, Changsha 410073, China\\
    \textsuperscript{\rm 2}Key Laboratory, Engineering University of PAP,
    Xi'an 710086, China\\
    \{yczhao, zq, zl, fengyongquan12\}@nudt.edu.cn,
    wangdongzi91@hotmail.com, pyx@nudt.edu.cn
}

\begin{document}

\pagestyle{plain}
\maketitle
\thispagestyle{plain}

\begin{abstract}
Hyperspectral imagery (HSI) and Light Detection and Ranging (LiDAR) data provide complementary spectral and structural information, naturally synergizing to boost multimodal joint classification performance. Existing methods primarily rely on discriminative decision boundaries, making it difficult to characterize class-specific distributions and accurately represent mixed pixels in boundary regions. To address this issue, we propose Class-Structured Optimal Transport Flow Matching (CSOT-FM) for joint HSI-LiDAR classification, reformulating the task as a continuous distribution transport problem. Specifically, we employ class-level optimal transport to establish correspondences between unimodal HSI and LiDAR samples and their fused features from the same class, and use a velocity network to learn class-level continuous transport processes. Furthermore, we select candidate neighboring classes for boundary pixels and explicitly construct continuous transition regions between these pixels and neighboring class distributions to enhance boundary-sample representations. Experiments on four datasets demonstrate that precise class-level modeling effectively improves model performance.

\end{abstract}

\begin{links}
    \link{Code}{https://github.com/ZhangQuan-hub/CSOT-FM}
\end{links}

\section{Introduction}
Hyperspectral imagery (HSI) is capable of acquiring continuous, fine-grained spectral signatures of ground objects, which underpins various applications such as precision agriculture \cite{ang2021big,guo2025cmtnet}, food safety \cite{pu2023recent,feng2025high}, and remote sensing \cite{zhang2026agformer,zhao2026adinfn}. Multi-source image fusion has also been widely explored to exploit spatial-spectral complementarity in hyperspectral imaging \cite{11367377,liu2025low,zhu2025spatial,cao2026discrete}. Among various HSI-based applications, classification stands as a crucial task, seeking to predict land-cover categories at the pixel level. However, relying solely on the HSI modality suffers from severe \textbf{intra-class variance} and the \textbf{confounding effects of mixed pixels} \cite{li2019deep,khodadadzadeh2014spectral}. To mitigate these limitations, LiDAR data offers complementary elevation and geometric structure attributes \cite{lidar1,lidar2}, thereby facilitating the differentiation of land covers that exhibit spectral similarities but structural discrepancies. Consequently, the joint classification of HSI and LiDAR data has emerged as a crucial approach to enhancing classification accuracy in complex scenes \cite{xu2025complementary,zhang2026adaptive}.

\begin{figure}[tbp]
    \centering
    \includegraphics[width=1.0\linewidth]{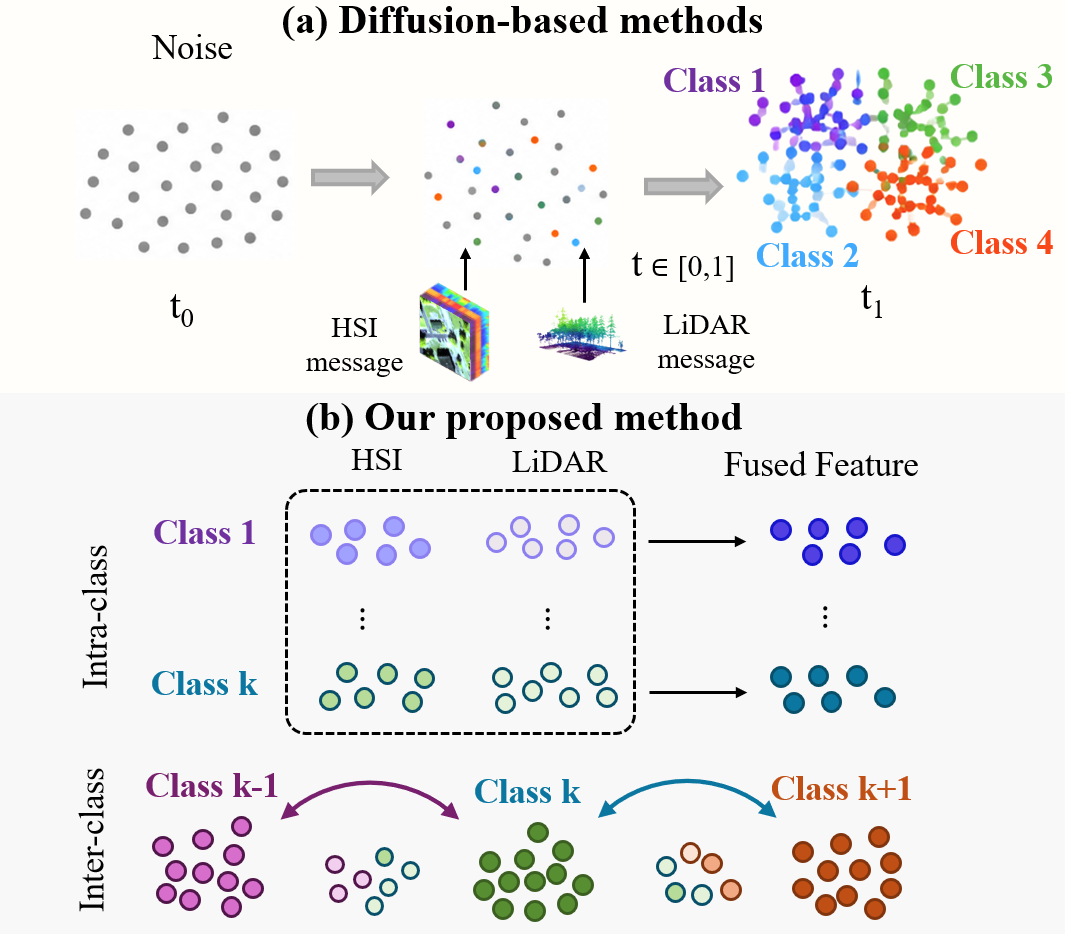} 
    \caption{Conceptual comparison between diffusion-based methods and the proposed CSOT-FM. (a) Diffusion-based methods learn a global transport from noise to the overall feature distribution, while intra-class correspondences are not explicitly matched and inter-class overlaps remain entangled. (b) CSOT-FM performs class-wise distribution modeling and explicitly constructs transition maps between different classes.}
    \label{fig:conception}
\end{figure}

Early approaches for HSI-LiDAR joint classification primarily relied on hand-crafted features \cite{tradition2}, shallow classifiers \cite{dalponte2008fusion}, or simple feature concatenation \cite{man2015pixel,liao2014combining}, which struggled to fully exploit the complementary relationships between heterogeneous modalities. In recent years, deep learning-based methods have significantly advanced the field. Convolutional Neural Networks (CNNs) \cite{coucnn,ccrnet} are capable of extracting discriminative local spectral and spatial features, while Transformers \cite{gltnet,crosshl,msaf} excel at modeling long-range dependencies. Furthermore, state space models (SSMs) such as Mamba \cite{dpmamba,emamba} have demonstrated notable advantages in long-sequence modeling and computational efficiency. By leveraging end-to-end learning, these deep learning methods have substantially enhanced multimodal feature representation and effectively mitigated the limitations of traditional methods regarding their reliance on manual feature engineering and insufficient context modeling.

However, most existing deep learning methods still belong to the discriminative paradigm, which directly maps HSI and LiDAR features to pixel-level category labels. These methods mainly focus on learning decision boundaries and lack explicit modeling of the class-conditional feature distribution \cite{li2026fuzzy}. For the joint classification task, relying solely on hard discriminative boundaries is often difficult to fully reflect the true data distribution, which is mainly reflected in the following three aspects:  \textbf{1) Complex intra-class variation.} Complex spectral, spatial, and structural variations usually exist within the same category. For example, buildings will exhibit different characteristics due to differences in materials, illumination, and shadows; therefore, a category should be regarded as a continuous distribution rather than a collection of discrete samples.  \textbf{2) Overlapping inter-class distributions.} Distribution overlaps often exist between different categories due to similarities, such as houses and roads, grass and trees. Relying solely on classification boundaries easily leads to category confusion. \textbf{3) Strong uncertainty in boundary regions.} HSI-LiDAR boundary regions have strong uncertainty, which originates from the low spatial resolution characteristic of hyperspectral images \cite{martin2012spatial}. Boundary pixels are often mixed pixels, containing similar spectral characteristics. Discriminative models usually force-map them to a single category, making it difficult to describe boundary ambiguity.

In recent years, generative models such as Generative Adversarial Networks (GANs) \cite{gendetection2}, Variational Autoencoders (VAEs) \cite{genanomaly2,gendetection3}, and Diffusion models \cite{genclassification1,genclassification2} have provided new insights for solving the above problems by learning class-conditional distributions instead of simply optimizing decision boundaries. Due to their high generalizability, diffusion models have gained widespread application, notably playing a crucial role in this joint classification task. However, traditional diffusion models rely on multi-step stochastic sampling, which entails a large computational overhead \cite{song2020denoising}. In contrast, Flow Matching \cite{lipman2023flow,zhang2026structure}, as a generative method capable of directly learning continuous probability transport paths, provides a more efficient solution for distribution modeling. Despite its advantages in distribution modeling, directly applying Flow Matching to the HSI-LiDAR joint classification task still presents two limitations. First, existing Flow Matching methods typically perform only global distribution transport without class-conditional constraints, making it difficult to ensure accurate intra-class matching and sufficient inter-class separation. Second, conventional Flow Matching lacks explicit modeling of continuous class transitions, limiting its capability to represent boundary-area mixed pixels whose spectrally blended characteristics frequently lead to inter-class confusion. Fig. \ref{fig:conception} shows the conception figure.

To address the above issues, we propose Class-Structured Optimal Transport Flow Matching (CSOT-FM) for the HSI-LiDAR joint classification task, which formulates heterogeneous multimodal classification as a continuous distribution transport problem under class-structured constraints. Specifically, we introduce class-discriminative optimal transport flow, which establishes correspondences between unimodal samples and fused samples of the same class through intra-class optimal transport. A velocity network is then employed to learn the continuous transport from the HSI and LiDAR class distributions to their corresponding fused class distributions. Furthermore, we construct continuous transition distributions between the ground-truth class and candidate neighboring classes and project fused samples onto the corresponding distributional transition regions to accurately model class-boundary distributions. In summary, our main contributions are as follows:
\begin{enumerate}
    \item We formulate the HSI-LiDAR joint classification task as a continuous distribution transport problem under class-structured constraints.
    
    \item We explicitly model the intra-class transport from different modalities to fused representations and characterize boundary samples prone to misclassification within distributional transition regions.
    
    \item Generalization experiments on four datasets and extensive ablation studies demonstrate the effectiveness of the proposed method.
\end{enumerate}

\begin{figure*}[tbp]
    \centering
    \includegraphics[width=1.0\linewidth]{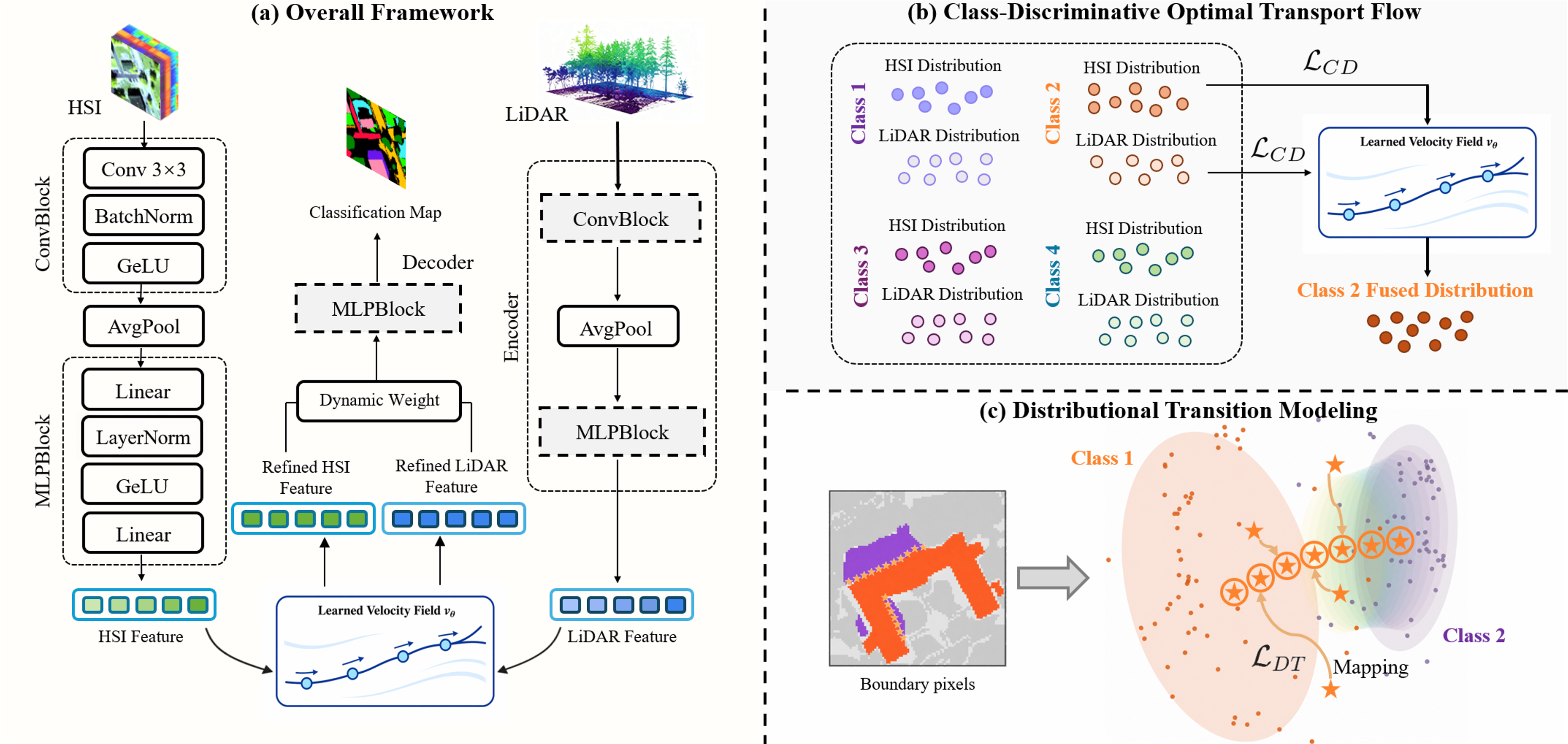} 
    \caption{Our proposed CSOT-FM. (a) The overall framework. (b) Class-Discriminative Optimal Transport Flow employs intra-class correspondences to learn continuous transport from unimodal HSI/LiDAR features toward fused class distributions. (c) Distributional Transition Modeling constructs inter-class transition paths to guide boundary-pixel representations toward appropriate positions.}
    \label{fig:framework}
\end{figure*}

\section{Methodology}
We first introduce the general formulations of Flow Matching and Optimal Transport. Next, we present the concrete details of our method.
\subsection{Preliminaries and Problem Formulation}

\textbf{Flow Matching.}
Flow Matching learns a continuous velocity field that transports a source state (or distribution) $z_0$ to a target state $z_1$ \cite{lipman2023flow}. Let $t \sim U(0,1)$ denote the transport time drawn from a uniform distribution $U(0,1)$, and $z_t$ the intermediate state. The linear transport path is defined as
\begin{equation}
\label{eq:linear_path}
z_t=(1-t)z_0+t z_1.
\end{equation}
Flow-based models are trained by regressing the velocity of this path:
\begin{equation}
\label{eq:fm_loss}
\mathcal{L}_{FM}
=
\mathbb{E}_{t,z_0,z_1}
\left[
\left\lVert
v_\theta(z_t,t)-(z_1-z_0)
\right\rVert_2^2
\right],
\end{equation}
where $\mathcal{L}_{FM}$ denotes the Flow Matching loss, $v_\theta(\cdot)$ is the velocity field parameterized by $\theta$ and $\mathbb{E}_{t,z_0,z_1}[\cdot]$ denotes the expectation over the transport time and pairs of states.

\textbf{Optimal Transport with the Wasserstein Distance.}
The proposed method subsequently determines sample correspondences at the distribution level. The fundamental objective of Optimal Transport (OT) is to find a valid transport plan between two distributions that minimizes the total cost of transporting the source distribution to the target distribution \cite{gabriel2019computational}. Given empirical distributions $\mathcal{P}$ and $\mathcal{Q}$ with samples $a_i$ and $b_j$, respectively, let $\gamma$ denote a transport plan and let $\Pi(\mathcal{P},\mathcal{Q})$ denote the set of all valid transport plans. When the transport cost is the squared Euclidean distance, the squared 2-Wasserstein distance is defined as
\begin{equation}
\label{eq:wasserstein}
W_2^2(\mathcal{P},\mathcal{Q})
=
\min_{\gamma\in\Pi(\mathcal{P},\mathcal{Q})}
\sum_{i,j}
\gamma(i,j)
\lVert a_i-b_j\rVert_2^2,
\end{equation}
where the transport plan that attains the minimum is denoted by $\gamma^*$ and represents the optimal sample correspondence between the two distributions.

\textbf{Problem Formulation.}
Given a hyperspectral image $X$ and its corresponding LiDAR image $Y$, our objective is to predict a semantic category for each labeled pixel:
\begin{equation}
\label{eq:prediction}
\hat{c}_i
=
\arg\max_{k\in\{1,\dots,C\}}
[f(z_i^F)]_k,
\end{equation}
where $X\in\mathbb{R}^{H\times W\times B}$ denotes the HSI, $Y\in\mathbb{R}^{H\times W\times b}$ denotes the LiDAR image, $H$ and $W$ are the image height and width, $B$ and $b$ are the numbers of HSI and LiDAR channels, $C$ is the number of categories, $\hat{c}_i$ is the predicted label, $z_i^F$ is the fused representation of pixel $i$, and $f(\cdot)$ is the classification head.

\subsection{Class-Discriminative Optimal Transport Flow}

HSI and LiDAR are heterogeneous modalities whose feature distributions are not naturally aligned. Directly pulling their representations together may compromise the discriminative characteristics of each modality. In this section, we use optimal transport within each category to establish soft correspondences between unimodal and fused representations, and employ Flow Matching to learn continuous transport from HSI/LiDAR distributions to the fused distribution on a per-class basis. The overall framework is shown in Fig. \ref{fig:framework}.

We first use modality-specific encoders to extract HSI and LiDAR features and map them into a latent space of the same dimensionality. Specifically, $x_i$ and $y_i$ denote the HSI and LiDAR inputs of pixel $i$, respectively, while $E_X(\cdot)$ and $E_Y(\cdot)$ denote the two encoders. Their outputs are $z_i^X=E_X(x_i)$ and $z_i^Y=E_Y(y_i)$, where $z_i^X,z_i^Y\in\mathbb{R}^{d}$ and $d=128$ is the dimensionality of the latent space.

Next, we define the fused distribution of samples belonging to the same category. Let $\Omega_c=\{i\mid c_i=c\}$ be the set of labeled samples in category $c$. The fused samples $z_i^F$ characterize the category distribution as
\begin{equation}
\label{eq:class_distribution}
\mathcal{D}_c
=
\frac{1}{|\Omega_c|}
\sum_{i\in\Omega_c}
\delta_{z_i^F},
\end{equation}
where $\delta$ denotes the Dirac distribution, and $\mathcal{D}_c$ is the fused distribution of category $c$.

The shared target for class-wise OT is $s_i=\alpha_i z_i^X+(1-\alpha_i)z_i^Y$. We then determine the transport cost between a unimodal sample and a fused sample. The transport cost from sample $z_i^m$ of modality $m$ to fused sample $s_r$ is defined as
\begin{equation}
\label{eq:ground_cost}
J_{m,c}(i,r)
=
\lVert z_i^m-s_r\rVert_2^2
+
\lambda_p\lVert p_i-p_r\rVert_2^2,
\end{equation}
where $i,r\in\Omega_c$, $m\in\{X,Y\}$, $p_i$ and $p_r$ are the spatial coordinates of the pixels, and $\lambda_p=30$ is the balancing weight. This cost jointly considers the distance between latent features and their spatial proximity.

\begin{equation}
\label{eq:entropic_ot}
\begin{aligned}
\pi_{m,c}^{*}
&=
\arg\min_{\pi_{m,c}\in\Pi_c}
\Bigg[
    \left\langle \pi_{m,c}, J_{m,c} \right\rangle
\\
&\qquad
    + \epsilon
    \sum_{i,r\in\Omega_c}
    \pi_{m,c}(i,r)
    \log \pi_{m,c}(i,r)
\Bigg],
\end{aligned}
\end{equation}
where $\Pi_c$ is the set of transport plans within category $c$, $\pi_{m,c}^{*}(i,r)$ is the optimal transport mass from $z_i^m$ to $s_r$, the entropy regularization term produces a smoother soft coupling, $\epsilon=30$ is the entropy regularization coefficient, and $\langle\cdot,\cdot\rangle$ denotes the matrix inner product. In practice, this equation is solved using the Sinkhorn algorithm with 10 iterations \cite{cuturi2013sinkhorn}. Appendix~\ref{sec:sinkhornsolver} details the solver.

For $z_i^m$ and its target sample $s_r$, we construct a continuous path from the unimodal representation to the shared target:
\begin{equation}
\label{eq:conditional_path}
\begin{aligned}
z_{t,i,r}^{m,c}
&=
(1-t)z_i^m+t s_r,
\qquad
t\sim U(0,1).
\end{aligned}
\end{equation}
The OT correspondences obtained above are converted into the following Flow Matching objective:
\begin{equation}
\label{eq:cd_loss}
\begin{aligned}
\mathcal{L}_{CD}
={}&
\sum_{m\in\{X,Y\}}
\sum_{c=1}^{C}
\sum_{i,r\in\Omega_c}
\pi_{m,c}^{*}(i,r)
\\
&\quad\times
\mathbb{E}_{t}
\Bigg[
\left\lVert
v_\theta
\left(
z_{t,i,r}^{m,c},t
\right)
-
\left(
s_r-z_i^m
\right)
\right\rVert_2^2
\Bigg]
\\[1mm]
&+
\beta
\sum_{c\neq c'}
\max
\left(
0,\,
1-
W_2
\left(
\mathcal{D}_c,\mathcal{D}_{c'}
\right)
\right),
\end{aligned}
\end{equation}
where the Wasserstein distance is introduced to enlarge inter-category separations and prevent different categories from becoming excessively close. $\beta=0.2$ is the balancing weight. This loss models the distributional transition from HSI or LiDAR features to fused features within the same category.

An MLP computes $\alpha_i$ from paired encoder features and their element-wise absolute differences and products. We use this scalar to construct the class-wise OT target and to fuse the refined features $\tilde{z}_i^X$ and $\tilde{z}_i^Y$ obtained after
three steps of the midpoint method per modality:
\begin{equation}
\label{eq:refined_fusion}
z_i^F=\alpha_i\tilde{z}_i^X+(1-\alpha_i)\tilde{z}_i^Y.
\end{equation}

\subsection{Distributional Transition Modeling}

In real-world remote-sensing scenes, some pixels lie at category interfaces. Their latent representations are close to adjacent categories and exhibit a transition from one distribution to another. Simply enlarging inter-category distances may force these samples toward category interiors, thereby compromising the physical authenticity of continuous land-cover transitions. We aim to model continuous transition distributions between adjacent categories to provide appropriate positions for boundary samples.

We first identify potentially confusing neighboring categories for each sample. Specifically, we select the top-$K$ closest alternative categories in the fused latent space. To avoid introducing excessive notation, for sample $i$, we denote its ground-truth category by $c_1=c_i$, and a candidate neighboring category by $c_2$. The candidate set is defined as
\begin{equation}
\label{eq:neighbor_set}
\begin{gathered}
\mathcal{B}_i
=
\operatorname{TopK}_{c_2\in\{1,\dots,C\}\setminus\{c_1\}}
\left(
-
\left\lVert
z_i^F-\bar{z}_{c_2}^F
\right\rVert_2
\right),
\\[2pt]
\bar{z}_{c_2}^F
=
\frac{1}{|\Omega_{c_2}|}
\sum_{j\in\Omega_{c_2}}
z_j^F ,
\end{gathered}
\end{equation}
where $\mathcal{B}_i$ is the set of candidate neighboring categories for sample $i$, $\bar{z}_{c_2}^F$ is the center of the fused samples in category $c_2$, and $K=2$ by default. For $c_2 \in \mathcal{B}_i$, the inter-category ground cost matrix $J_{c_1,c_2}$ between category $c_1$ and candidate category $c_2$ is defined as: $J_{c_1,c_2}(r_1, r_2) = \lVert z_{r_1}^F - z_{r_2}^F \rVert_2^2, \quad \text{for } r_1 \in \Omega_{c_1}, r_2 \in \Omega_{c_2}$, where $z_{r_1}^F$ and $z_{r_2}^F$ represent the fused samples belonging to category $c_1$ and $c_2$, respectively. The optimal transport coupling $\Gamma_{c_1,c_2}^* \in \mathbb{R}^{\vert{}\Omega_{c_1}\vert{} \times \vert{}\Omega_{c_2}\vert{}}$ is then obtained using the Sinkhorn procedure.

We then construct continuous transition distributions between categories. A family of intermediate distributions along the Wasserstein geodesic is defined as 
\begin{equation}
\label{eq:transition_distribution}
\mathcal{D}_{c_1\rightarrow c_2}^{\rho}
=
\sum_{r_1 \in \Omega_{c_1}} \sum_{r_2 \in \Omega_{c_2}}
\Gamma_{c_1,c_2}^{*}(r_1,r_2)
\delta_{(1-\rho)z_{r_1}^F+\rho z_{r_2}^F},
\end{equation}
where $\mathcal{D}_{c_1\rightarrow c_2}^{\rho}$ is the intermediate distribution from category $c_1$ to category $c_2$, $\rho$ denotes the transition position, and $\rho=0$ and $\rho=1$ correspond to categories $c_1$ and $c_2$, respectively.

Based on the above construction, we determine the position of each sample within the transition band. For sample $i$ with ground-truth category $c_1$ and candidate neighboring category $c_2\in\mathcal{B}_i$, its fused representation $z_i^F$ is projected onto the family of transition distributions from $c_1$ to $c_2$:
\begin{equation}
\label{eq:transition_position}
\begin{gathered}
\rho_{i,c_2}^{*}
=
\arg\min_{\rho\in[0,\rho_0]}
W_2^2
\left(
\delta_{z_i^F},
\mathcal{D}_{c_1\rightarrow c_2}^{\rho}
\right) ,
\end{gathered}
\end{equation}
where $\rho_{i,c_2}^{*}$ is the position of sample $i$ in the transition band from $c_1$ to $c_2$, and $\rho_0=1/2$ is the projection upper bound used to restrict the projected position. The scalar can be then converted into a distribution: the target transition distribution of sample $i$ with respect to candidate category $c_2$ is $\mathcal{D}_i^{DT}(c_2)=\mathcal{D}_{c_1\rightarrow c_2}^{\rho_{i,c_2}^{*}}$, where $c_1=c_i$.

Finally, we constrain the fused feature according to its position in the transition band:
\begin{equation}
\label{eq:dt_loss}
\mathcal{L}_{DT}
=
\sum_i
\sum_{c_2\in\mathcal{B}_i}
W_2^2
\left(
\delta_{z_i^F},
\mathcal{D}_i^{DT}(c_2)
\right).
\end{equation}
This loss moves $z_i^F$ toward its expected best-matching inter-class transition distribution.

\subsection{Overall Objective and Training Strategy}

The main supervised classification loss is defined by cross-entropy:
\begin{equation}
\label{eq:classification_loss}
\mathcal{L}_{cls}
=
-
\sum_{i\in\Omega_l}
\log
\frac{
\exp([f(z_i^F)]_{c_i})
}{
\sum_{k=1}^{C}
\exp([f(z_i^F)]_k)
},
\end{equation}
where $\Omega_l$ is the set of labeled training pixels, $[f(z_i^F)]_k$ is the logit of pixel $i$ for category $k$, and $c_i$ is the ground-truth category label. The overall optimization objective is
\begin{equation}
\label{eq:total_loss}
\mathcal{L}_{total}
=
\mathcal{L}_{cls}
+
\lambda_{CD}\mathcal{L}_{CD}
+
\lambda_{DT}\mathcal{L}_{DT},
\end{equation}
where $\lambda_{CD}$ and $\lambda_{DT}$ are the weights of the two regularization terms, respectively.

\section{Experiments}

\begin{table*}[t]
    \centering

    {\small
    \setlength{\tabcolsep}{1.2mm}

    \begin{tabular}{@{}l|ccc|ccc|ccc@{}}
        \toprule

        \multirow{2}{*}{Methods}
        & \multicolumn{3}{c|}{MUUFL}
        & \multicolumn{3}{c|}{Houston 2013}
        & \multicolumn{3}{c}{Augsburg}
        \\

        \cmidrule(lr){2-4}
        \cmidrule(lr){5-7}
        \cmidrule(lr){8-10}

        & OA (\%)
        & AA (\%)
        & $\kappa \times 100$

        & OA (\%)
        & AA (\%)
        & $\kappa \times 100$

        & OA (\%)
        & AA (\%)
        & $\kappa \times 100$
        \\

        \midrule

        FusAtNet
        & 77.73\std{1.97}
        & 74.78\std{2.26}
        & 71.34\std{2.49}
        & 88.49\std{1.02}
        & 89.12\std{0.94}
        & 87.56\std{1.10}
        & 58.73\std{5.09}
        & 57.38\std{1.13}
        & 46.29\std{5.07}
        \\

        CouCNN
        & 82.64\std{1.72}
        & 81.29\std{0.94}
        & 77.63\std{2.06}
        & 92.02\std{0.68}
        & 93.21\std{0.71}
        & 91.37\std{0.74}
        & 81.15\std{2.79}
        & 75.91\std{1.75}
        & 74.43\std{3.53}
        \\

        CCR-Net
        & 79.52\std{1.93}
        & 80.00\std{1.35}
        & 73.81\std{2.31}
        & 87.88\std{2.03}
        & 89.20\std{1.69}
        & 86.90\std{2.19}
        & 74.17\std{3.21}
        & 70.13\std{1.84}
        & 65.65\std{3.82}
        \\

        CALC
        & 81.15\std{1.08}
        & 78.26\std{0.85}
        & 75.54\std{1.32}
        & 91.09\std{1.80}
        & 92.23\std{1.56}
        & 90.37\std{1.95}
        & 83.53\std{1.67}
        & 75.13\std{1.67}
        & 77.42\std{2.09}
        \\

        CrossHL
        & \second{83.53\std{1.88}}
        & \second{83.19\std{1.63}}
        & \second{78.82\std{2.25}}
        & 93.49\std{0.84}
        & 94.33\std{0.73}
        & 92.96\std{0.91}
        & 79.12\std{3.51}
        & 72.59\std{2.34}
        & 71.77\std{4.43}
        \\

        DPMamba
        & 80.14\std{1.42}
        & 78.55\std{0.82}
        & 74.57\std{1.67}
        & 91.19\std{2.06}
        & 92.31\std{1.81}
        & 90.47\std{2.23}
        & \second{85.58\std{0.38}}
        & \second{77.68\std{0.95}}
        & \second{80.04\std{0.43}}
        \\

        DiffCLIP
        & 81.72\std{2.77}
        & 82.65\std{0.95}
        & 76.72\std{3.18}
        & 91.38\std{1.04}
        & 92.67\std{0.77}
        & 90.68\std{1.12}
        & 84.89\std{2.52}
        & 77.49\std{1.85}
        & 79.17\std{3.34}
        \\

        MSAF
        & 79.91\std{2.11}
        & 80.05\std{0.83}
        & 74.41\std{2.49}
        & 92.11\std{0.75}
        & 93.14\std{0.62}
        & 91.47\std{0.81}
        & 79.53\std{3.26}
        & 74.03\std{0.98}
        & 72.56\std{4.00}
        \\

        E-Mamba
        & 82.98\std{0.80}
        & 80.21\std{1.11}
        & 78.02\std{0.98}
        & \second{94.18\std{0.86}}
        & \second{94.84\std{0.71}}
        & \second{93.71\std{0.93}}
        & 83.20\std{2.52}
        & 77.02\std{1.35}
        & 76.90\std{3.28}
        \\

        S3Diffuser
        & 81.29\std{1.50}
        & 80.76\std{0.91}
        & 75.97\std{1.77}
        & 90.14\std{1.08}
        & 91.21\std{1.20}
        & 89.34\std{1.17}
        & 82.70\std{4.02}
        & 76.35\std{1.17}
        & 76.48\std{4.94}
        \\

        \midrule

        \textbf{Ours}
        & \best{85.82\std{0.71}}
        & \best{87.55\std{0.97}}
        & \best{81.69\std{0.93}}
        & \best{94.61\std{1.27}}
        & \best{95.44\std{1.02}}
        & \best{94.17\std{1.38}}
        & \best{86.90\std{2.21}}
        & \best{80.94\std{0.69}}
        & \best{81.97\std{2.87}}
        \\

        \bottomrule
    \end{tabular}%
    }
    \caption{Quantitative results on MUUFL, Houston 2013, and Augsburg. The best and second-best results in each column are highlighted in bold and underline, respectively. Results are based on 5 independent runs, with the mean and standard deviation shown on the left and right, respectively.}
    \label{tab:three_dataset_results}
\end{table*}

\begin{table}[t]
    \centering
    {\small
    \setlength{\tabcolsep}{1.2mm}

    \begin{tabular}{@{}l|ccc@{}}
        \toprule

        \multirow{2}{*}{Methods}
        & \multicolumn{3}{c}{Trento}
        \\

        \cmidrule(lr){2-4}

        & OA (\%)
        & AA (\%)
        & $\kappa \times 100$
        \\

        \midrule

        FusAtNet
        & 94.70\std{0.56}
        & 92.17\std{1.06}
        & 92.94\std{0.74}
        \\

        CouCNN
        & 98.62\std{0.96}
        & 97.44\std{2.27}
        & 98.16\std{1.30}
        \\

        CCR-Net
        & 96.88\std{1.47}
        & 96.36\std{1.67}
        & 95.85\std{1.94}
        \\

        CALC
        & 98.58\std{0.55}
        & 97.65\std{0.88}
        & 98.11\std{0.74}
        \\

        CrossHL
        & 96.81\std{0.70}
        & 95.21\std{0.47}
        & 95.75\std{0.92}
        \\

        DPMamba
        & 98.67\std{0.36}
        & \second{97.89\std{0.51}}
        & 98.23\std{0.48}
        \\

        DiffCLIP
        & 98.37\std{0.15}
        & 97.52\std{0.12}
        & 97.83\std{0.20}
        \\

        MSAF
        & 98.47\std{0.70}
        & 97.48\std{1.33}
        & 97.96\std{0.94}
        \\

        E-Mamba
        & 97.81\std{1.02}
        & 97.14\std{1.18}
        & 97.07\std{1.36}
        \\

        S3Diffuser
        & \second{98.68\std{0.40}}
        & 97.88\std{0.64}
        & \second{98.24\std{0.54}}
        \\

        \midrule

        \textbf{Ours}
        & \best{98.79\std{0.43}}
        & \best{98.20\std{0.37}}
        & \best{98.39\std{0.57}}
        \\

        \bottomrule
    \end{tabular}%
    }
    \caption{Classification results on the Trento dataset. The best and second-best results in each column are shown in bold and underlined, respectively.}
    \label{tab:main_trento_class_results}
\end{table}

\begin{figure}[t]
    \centering
    {\small
    \setlength{\tabcolsep}{0pt}
    \begin{tabular*}{\linewidth}{@{\extracolsep{\fill}}cccc@{}}
        \includegraphics[width=0.21\linewidth]{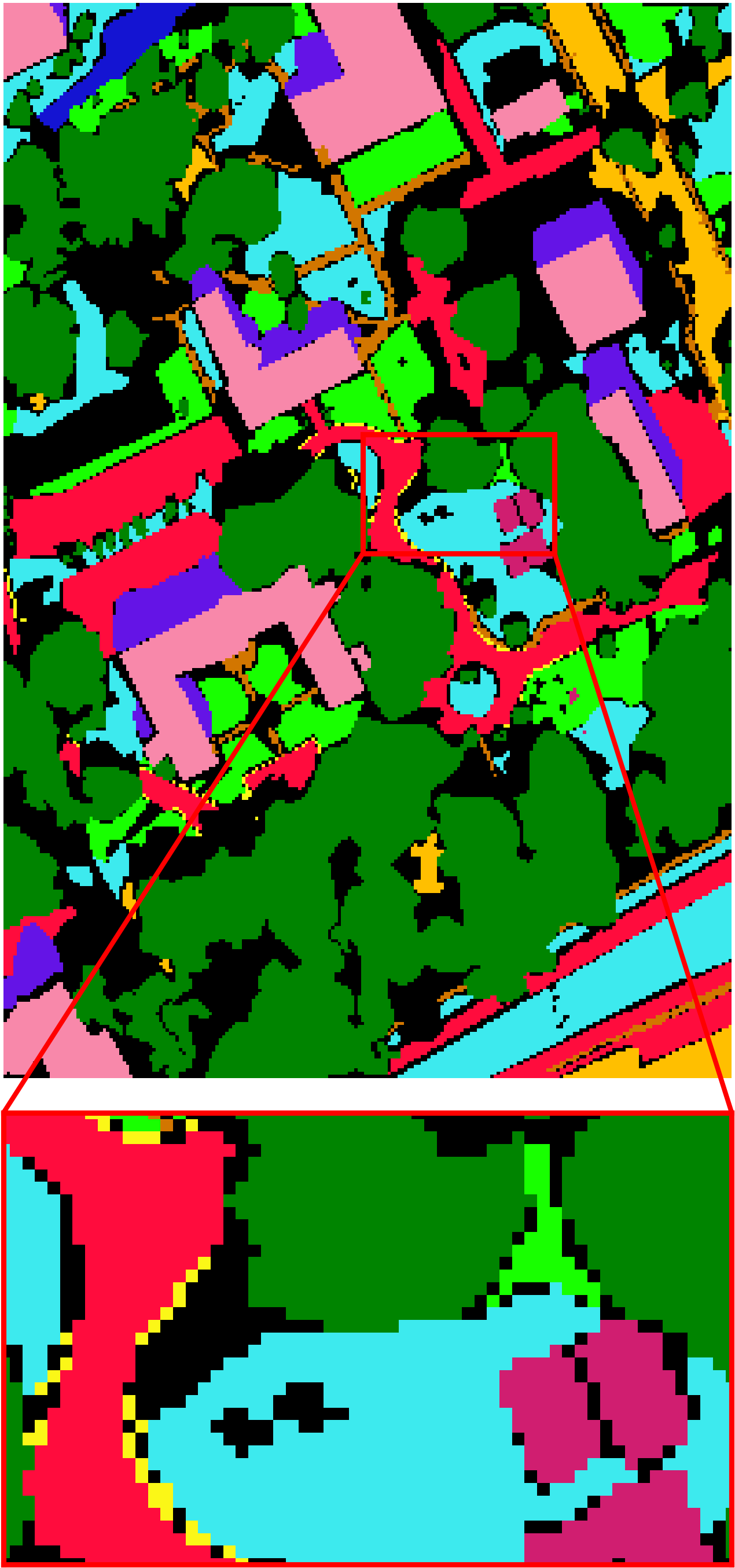} &
        \includegraphics[width=0.21\linewidth]{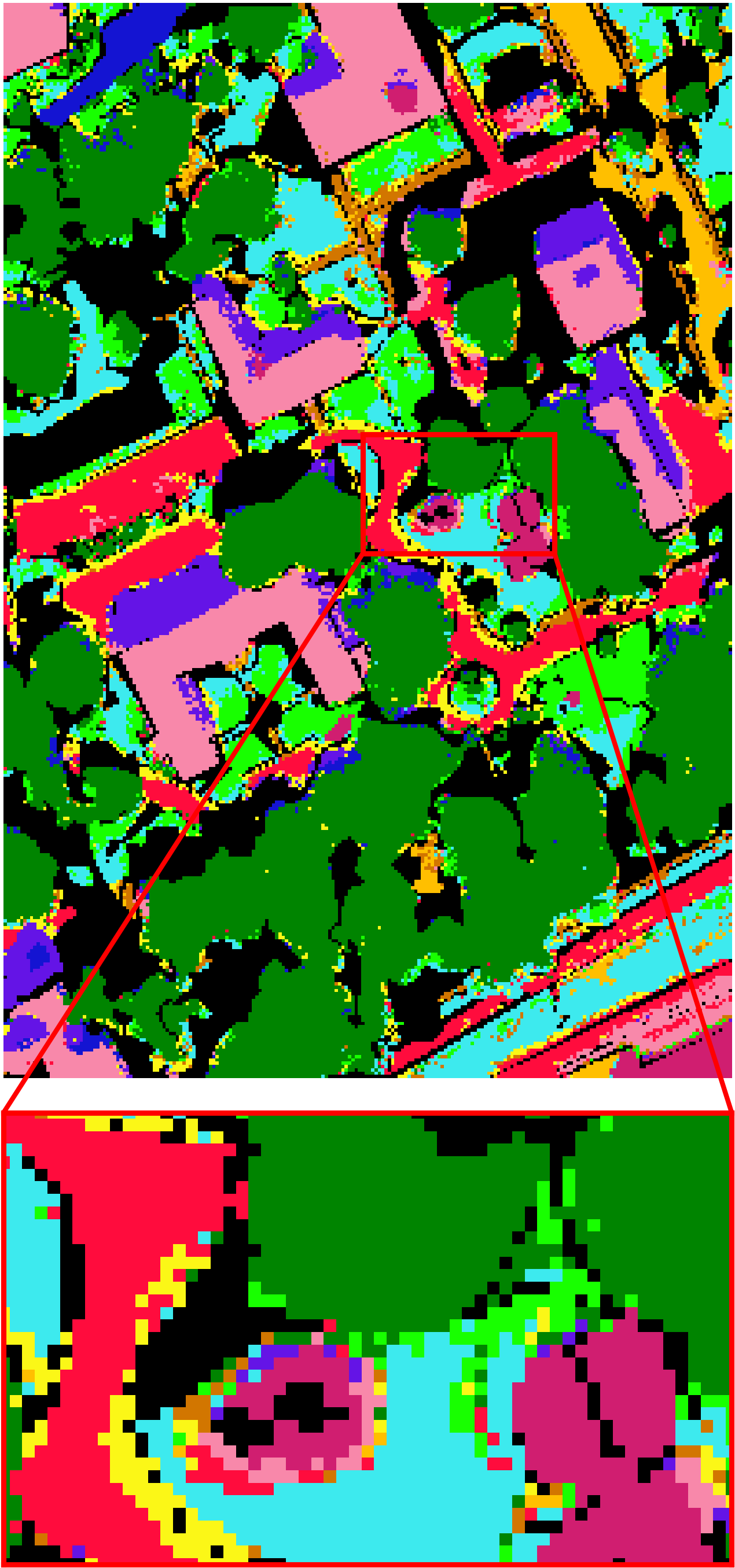} &
        \includegraphics[width=0.21\linewidth]{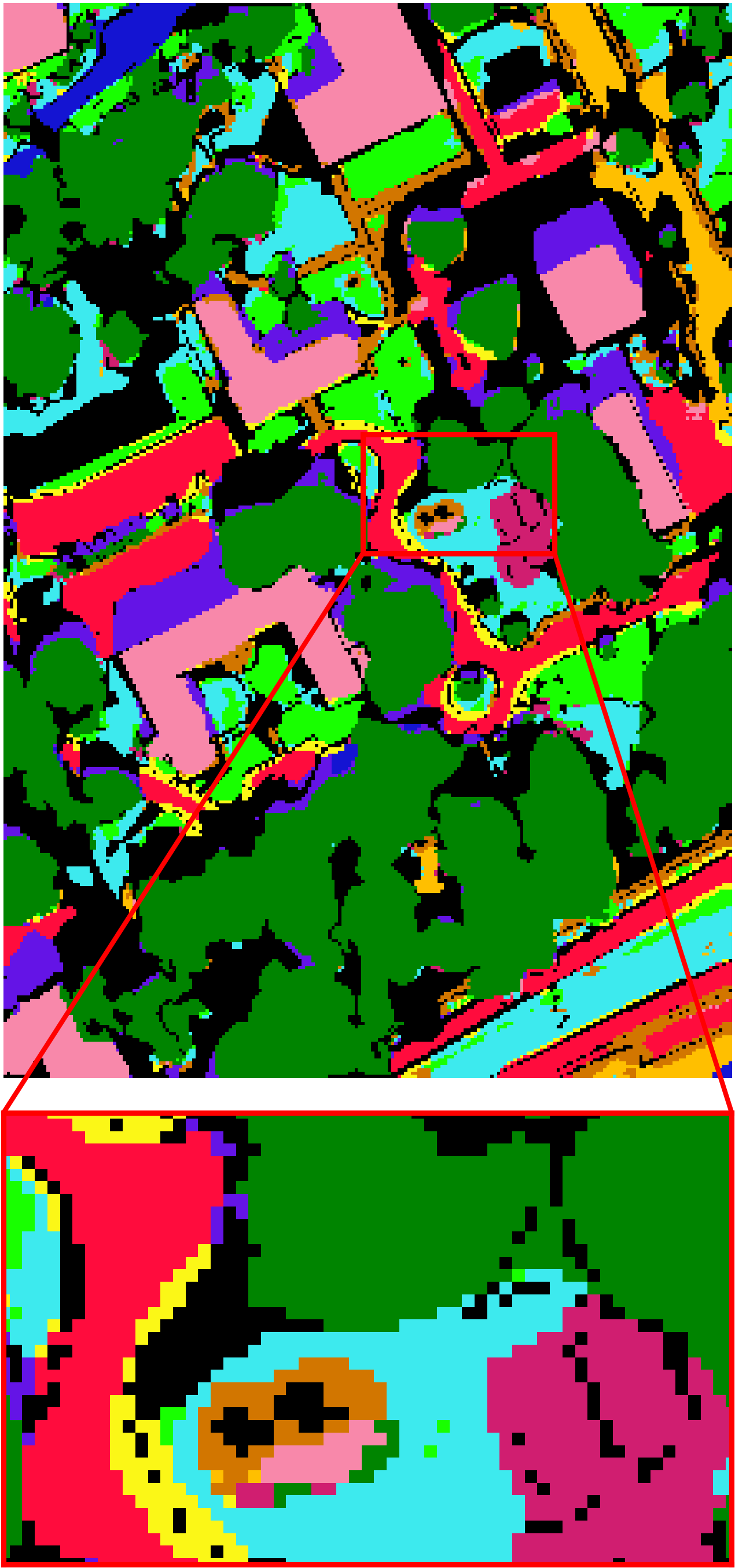} &
        \includegraphics[width=0.21\linewidth]{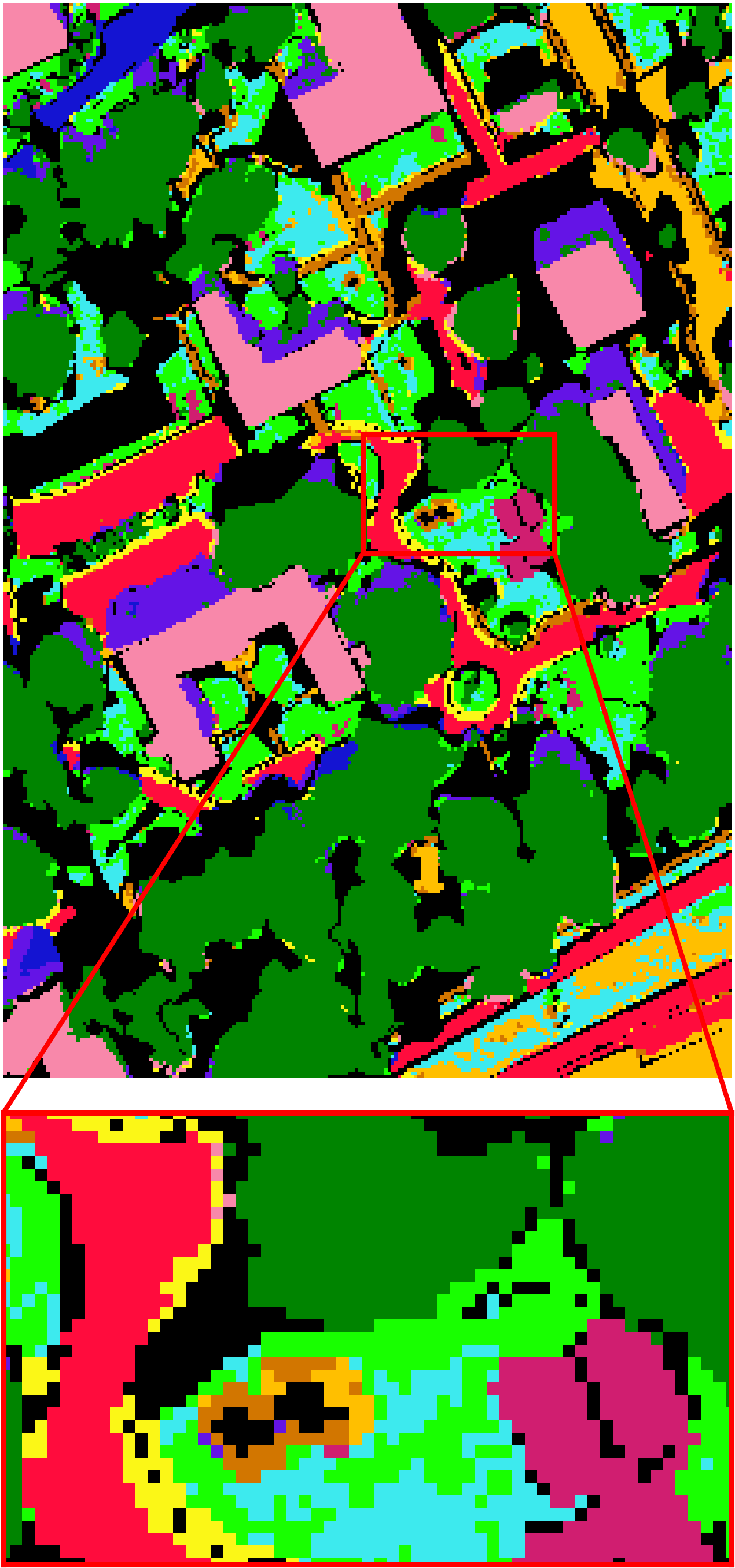} \\
        (a) Ground truth & (b) FusAtNet & (c) CouCNN & (d) CCR-Net \\[2pt]
        \includegraphics[width=0.21\linewidth]{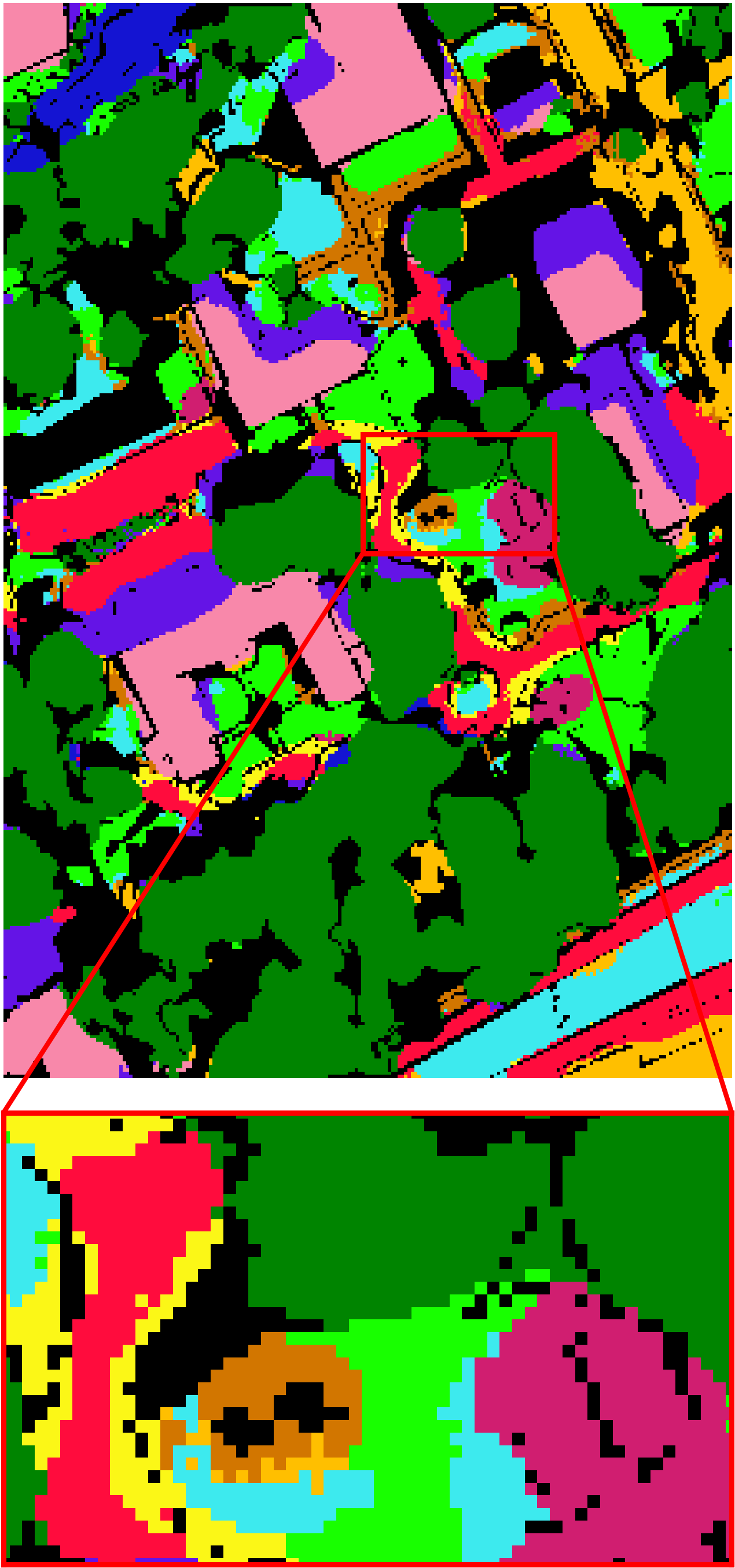} &
        \includegraphics[width=0.21\linewidth]{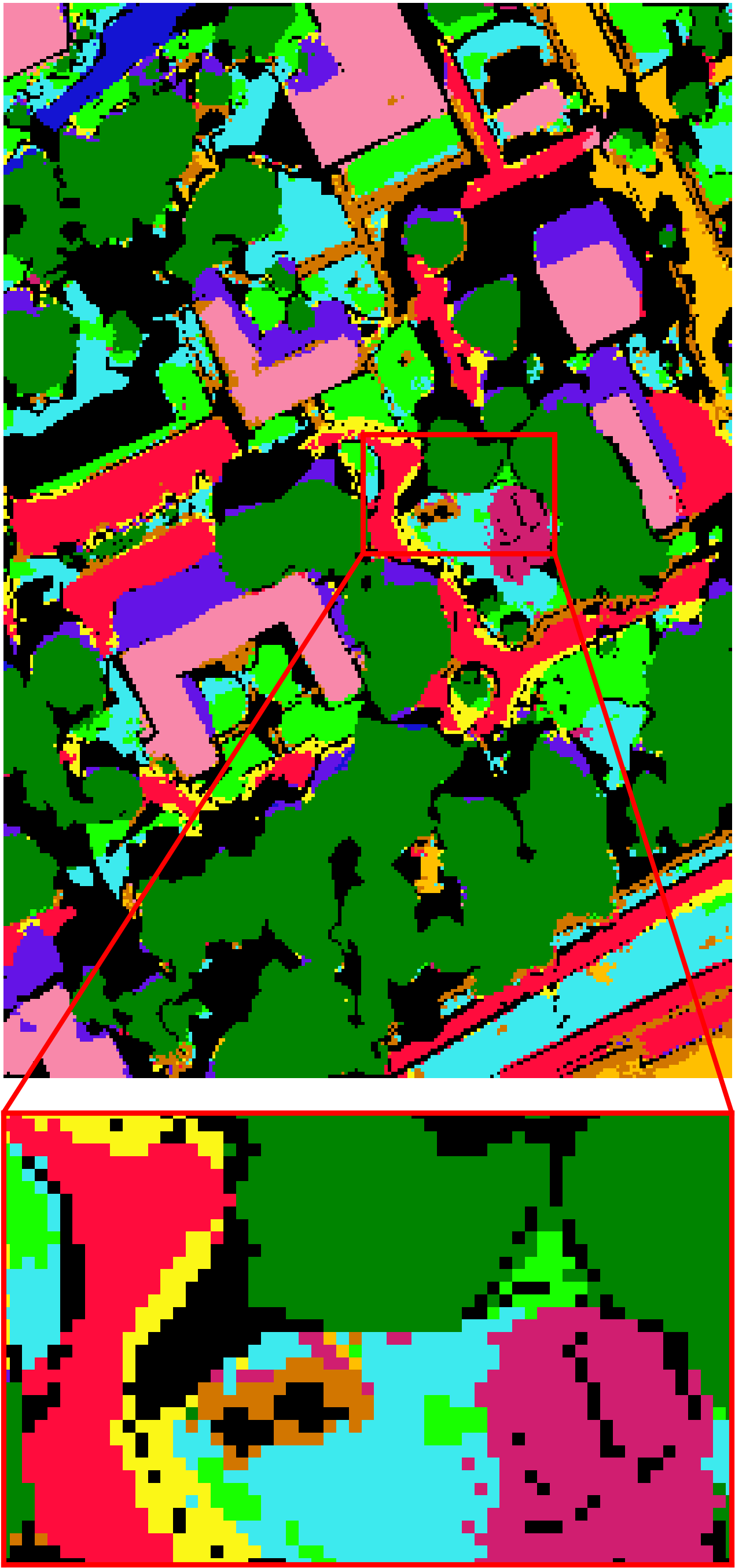} &
        \includegraphics[width=0.21\linewidth]{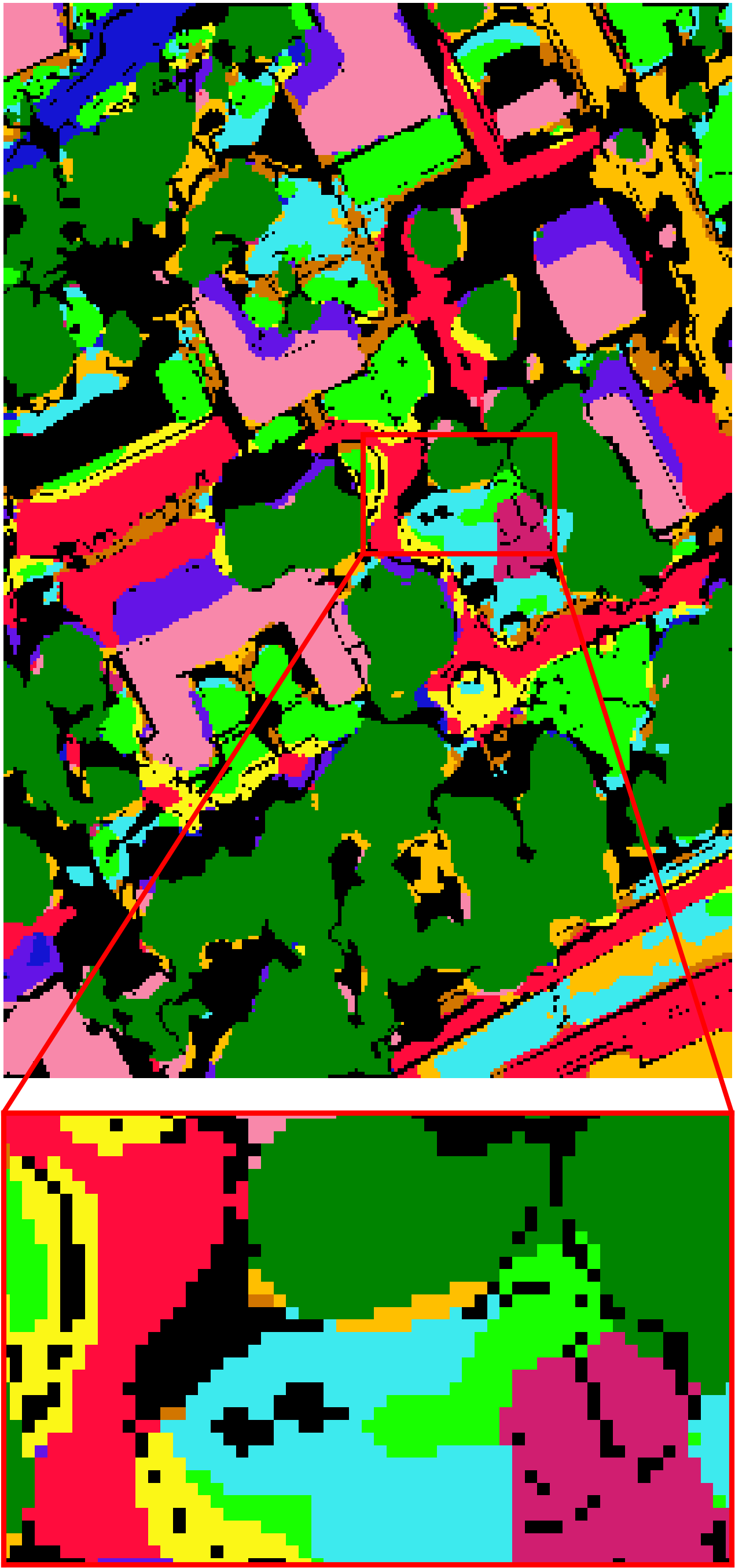} &
        \includegraphics[width=0.21\linewidth]{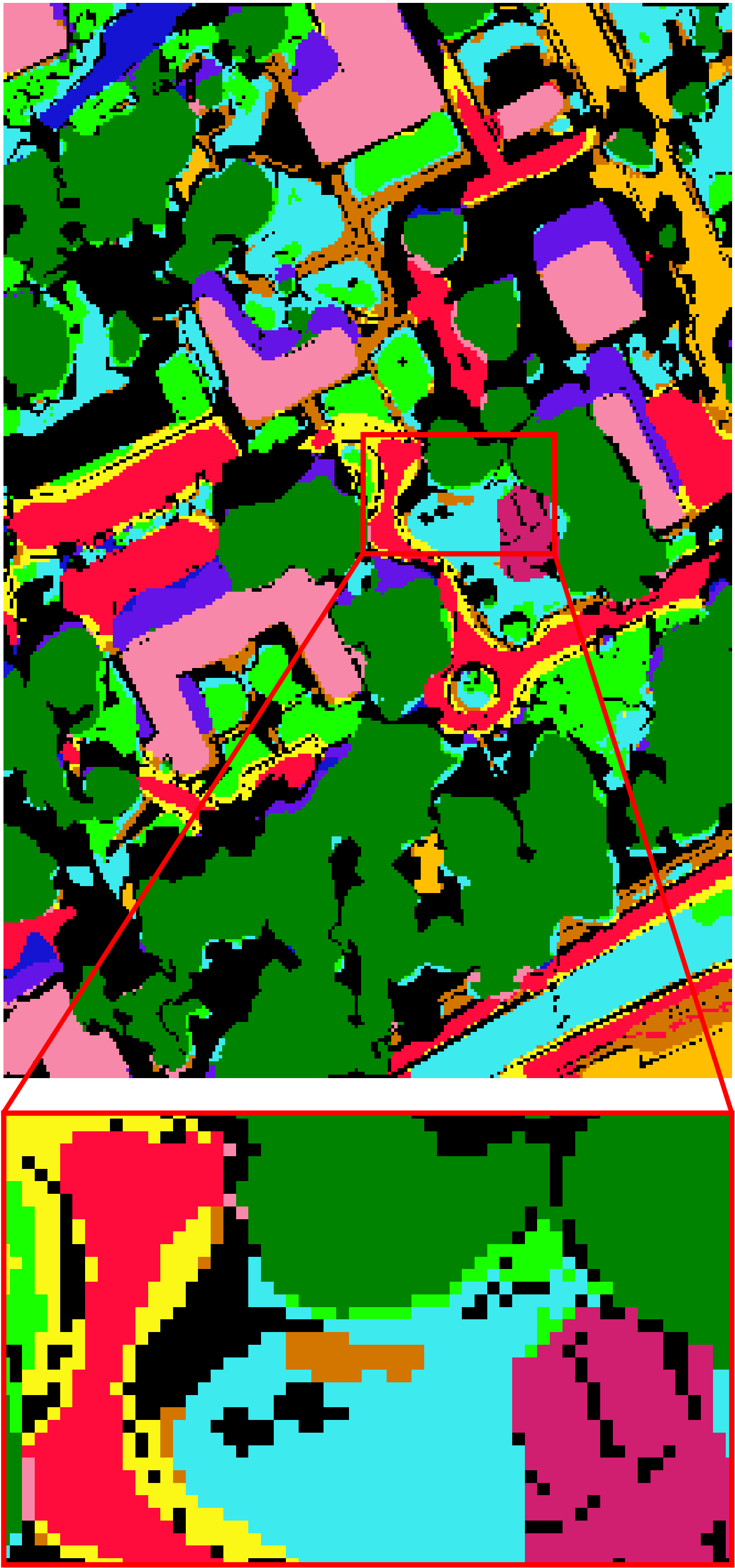} \\
        (e) CALC & (f) CrossHL & (g) DPMamba & (h) DiffCLIP \\[2pt]
        \includegraphics[width=0.21\linewidth]{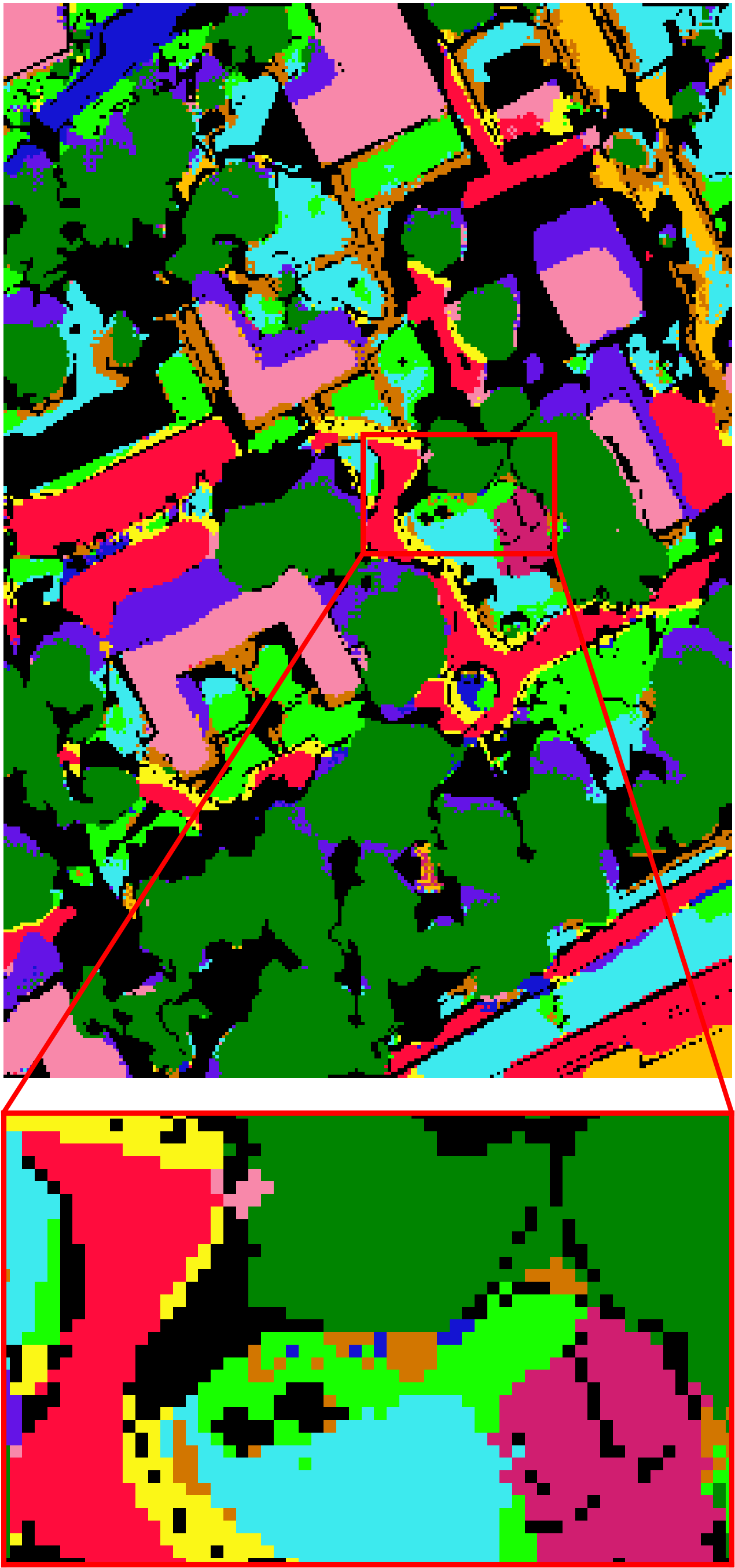} &
        \includegraphics[width=0.21\linewidth]{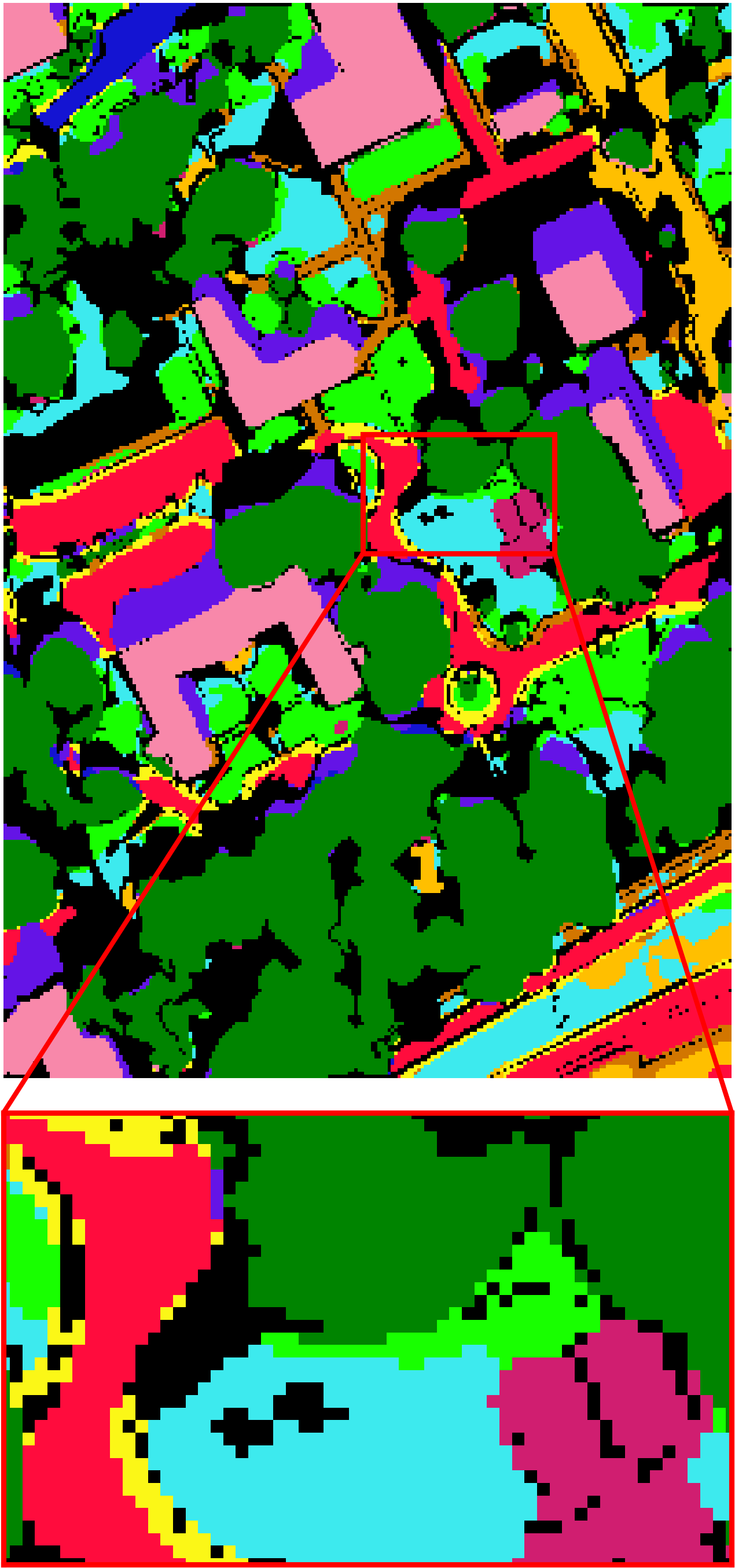} &
        \includegraphics[width=0.21\linewidth]{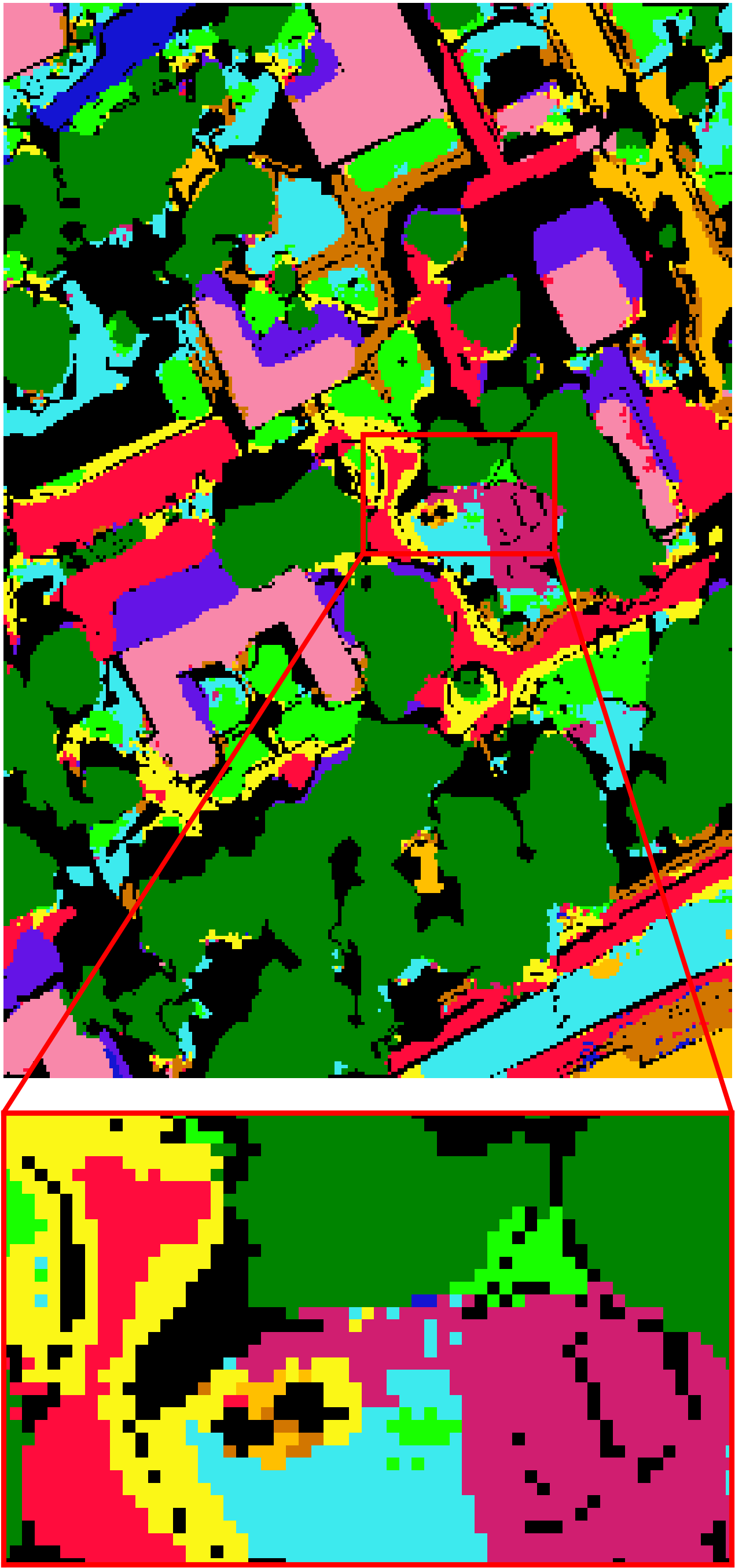} &
        \includegraphics[width=0.21\linewidth]{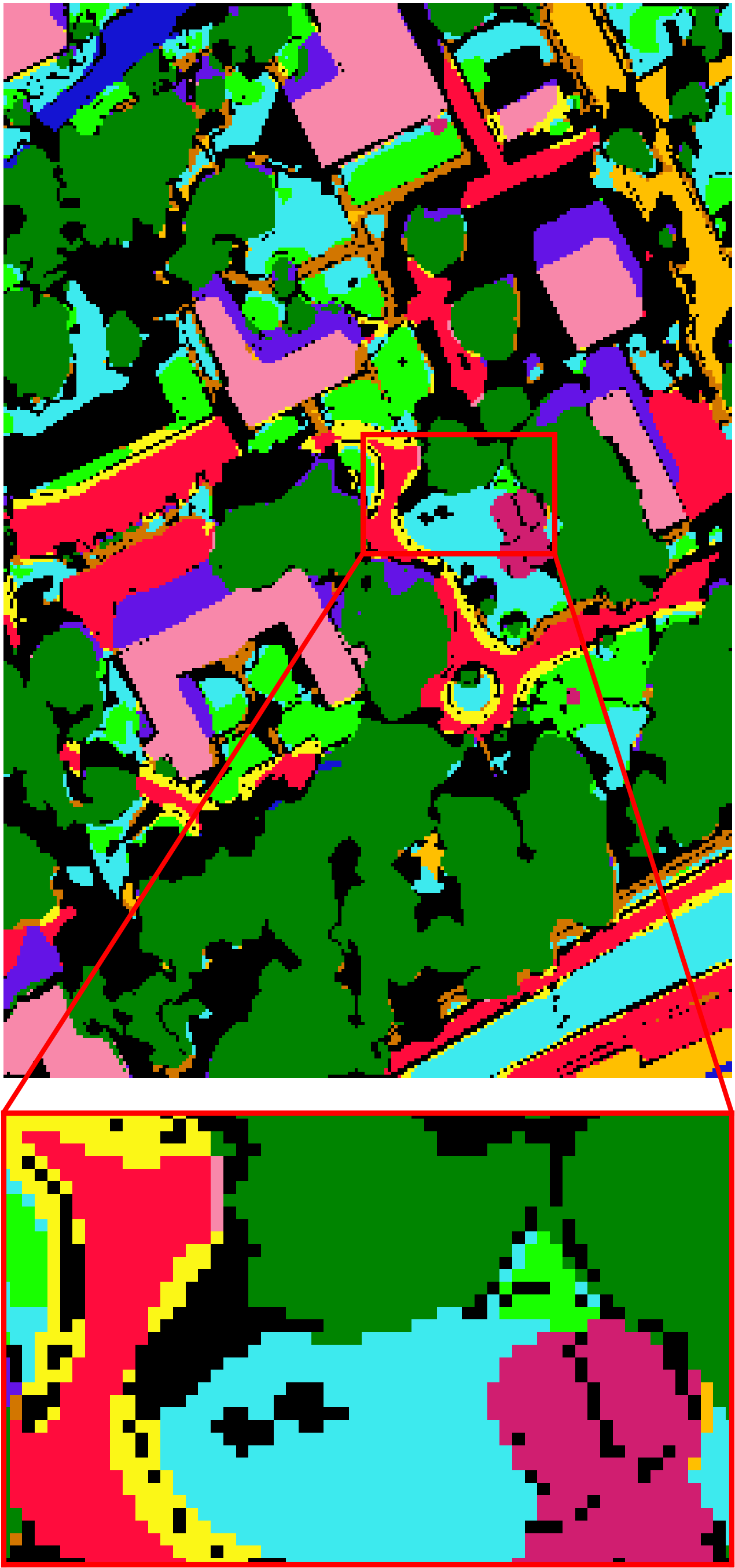} \\
        (i) MSAF & (j) E-Mamba & (k) S3Diffuser & (l) Ours
    \end{tabular*}%
    }
    \par\smallskip
    \includegraphics[width=1\linewidth]{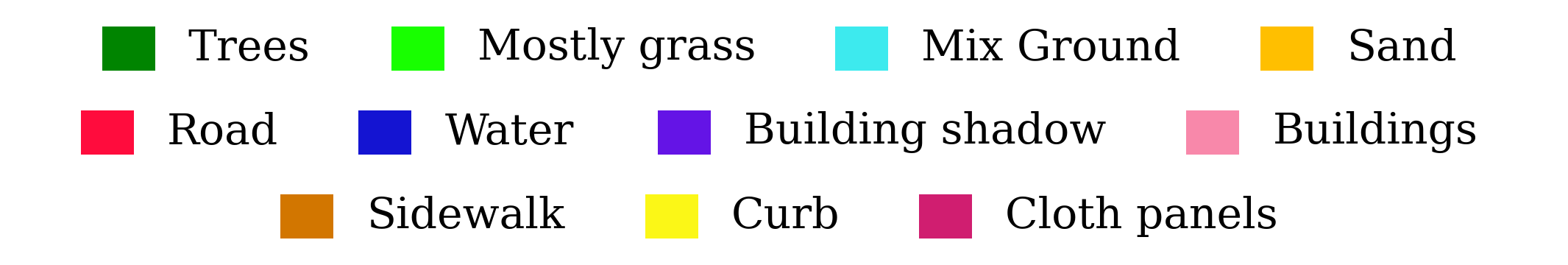}
    \caption{MUUFL classification maps. (a) Ground truth, (b)--(k) comparison methods, and (l) Ours. The area outlined in red is magnified below each map.}
    \label{fig:muufl_results}
\end{figure}

\begin{table}[t]
    \centering
    {
    \small
    \setlength{\tabcolsep}{1mm}

    \begin{tabular}{@{}l c c c c@{}}
        \toprule
        Method
        & Venue
        & Params (M)
        & FLOPs (M)
        & Test Time (ms) \\
        \midrule

        FusAtNet
        & CVPR\textquotesingle20
        & 9.497
        & 866.4
        & 3.220 \\

        CouCNN
        & TGRS\textquotesingle20
        & \underline{0.116}
        & \underline{3.840}
        & \textbf{0.730} \\

        CCR-Net
        & TGRS\textquotesingle22
        & \textbf{0.060}
        & \textbf{0.638}
        & \underline{0.900} \\

        CALC
        & IF\textquotesingle23
        & 0.834
        & 9.780
        & 1.830 \\

        CrossHL
        & TGRS\textquotesingle24
        & 0.401
        & 37.36
        & 1.440 \\

        DPMamba
        & IJCAI\textquotesingle25
        & 0.170
        & 33.59
        & 16.29 \\

        DiffCLIP
        & AAAI\textquotesingle25
        & 10.40
        & 642.1
        & 74.09 \\

        MSAF
        & TIP\textquotesingle26
        & 5.130
        & 7.090
        & 4.100 \\

        E-Mamba
        & IF\textquotesingle26
        & 0.420
        & 30.65
        & 12.03 \\

        S3Diffuser
        & IF\textquotesingle26
        & 2.780
        & 44.61
        & 19.71 \\

        \midrule
        \textbf{Ours}
        & ---
        & 0.474
        & 13.68
        & 38.87 \\
        \bottomrule
    \end{tabular}%
    }
    \caption{Complexity study on the MUUFL dataset. Params, FLOPs, and Test Time denote model parameters, floating-point operations, and single-sample inference latency. The best and second-best results in each column are highlighted in bold and underline, respectively.}
    \label{tab:complexity_muufl}
\end{table}

\begin{figure*}[t]
    \centering
    {\small
    \setlength{\tabcolsep}{0pt}
    \newcommand{\augimgwidth}{0.24\linewidth}
    \begin{tabular*}{\linewidth}{@{\extracolsep{\fill}}cccc@{}}
        \includegraphics[width=\augimgwidth]{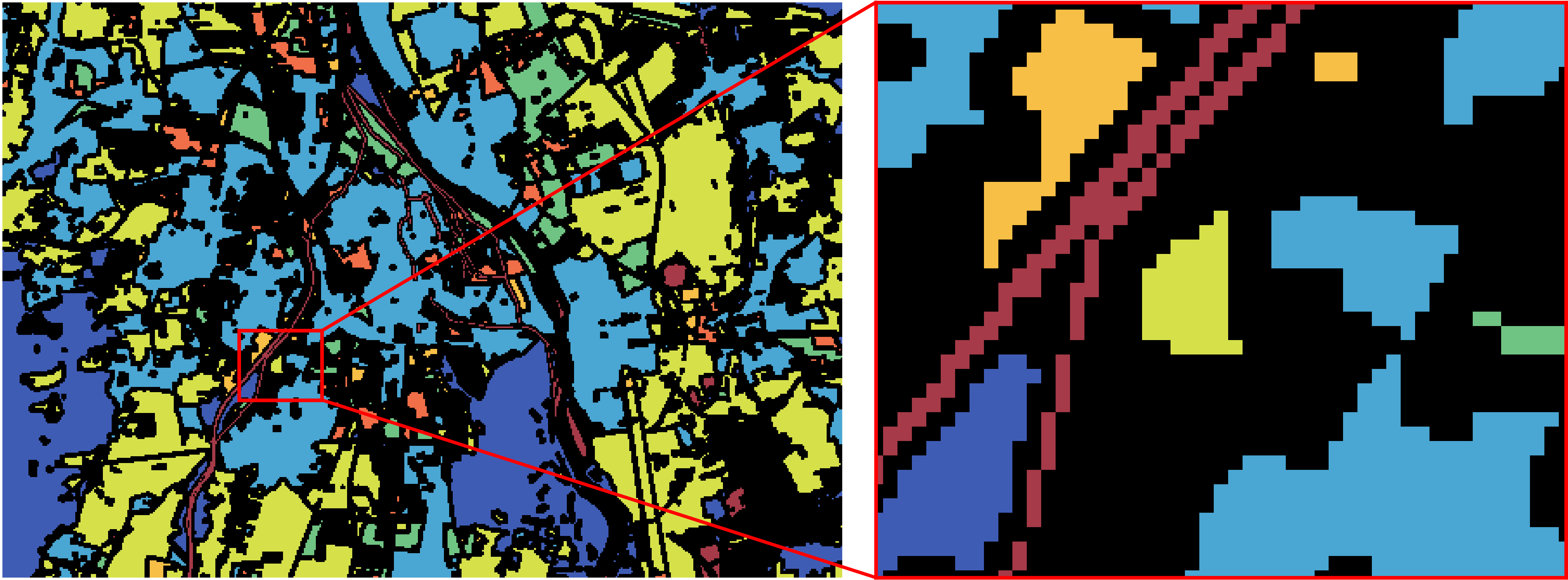} &
        \includegraphics[width=\augimgwidth]{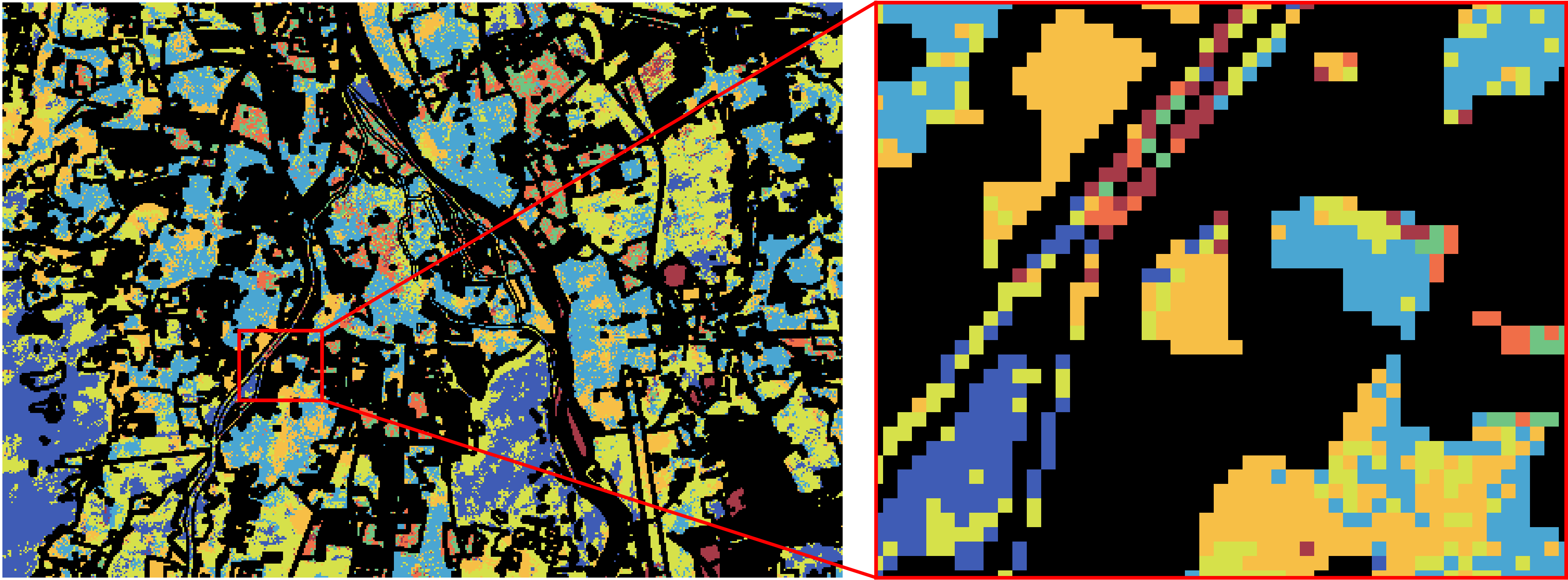} &
        \includegraphics[width=\augimgwidth]{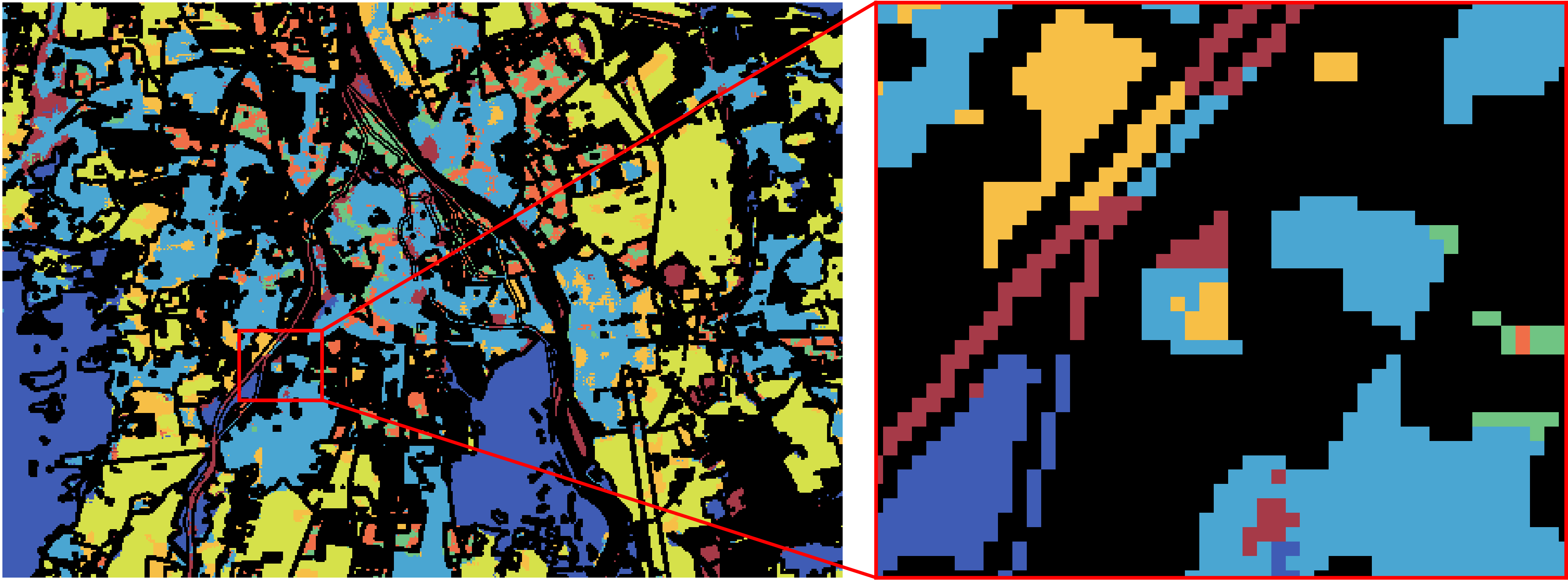} &
        \includegraphics[width=\augimgwidth]{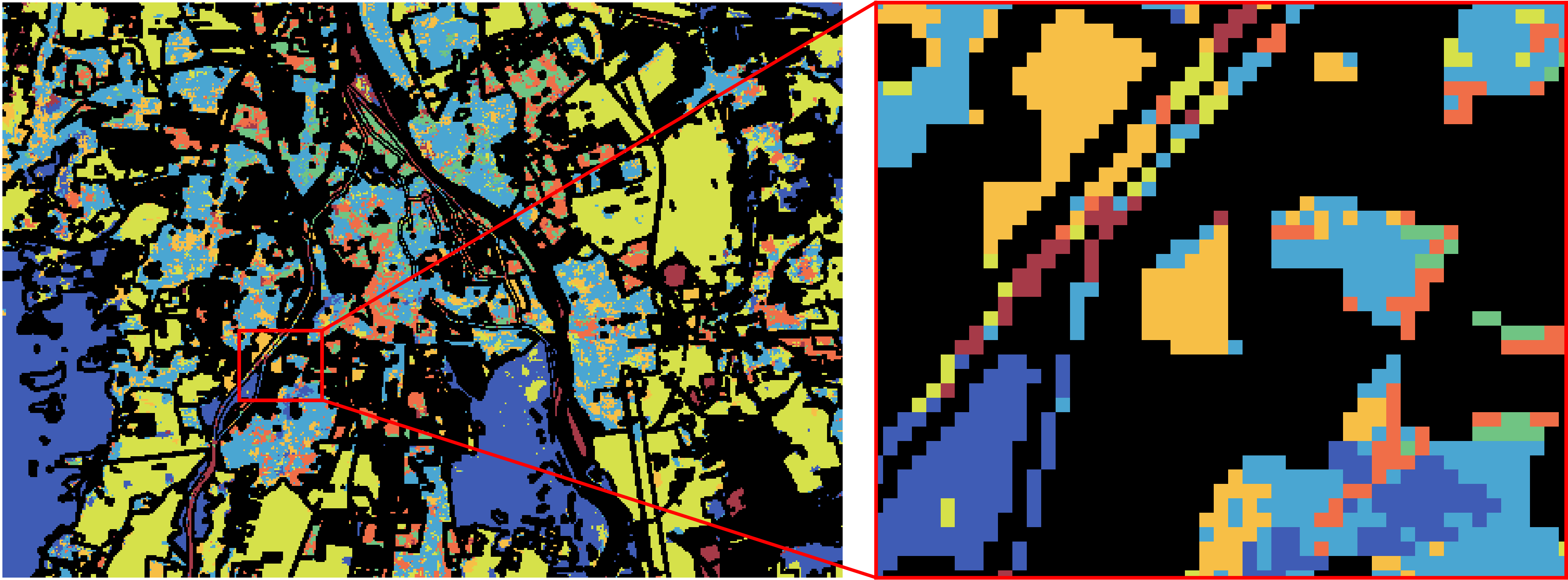} \\
        (a) Ground truth & (b) FusAtNet & (c) CouCNN & (d) CCR-Net \\[2pt]
        \includegraphics[width=\augimgwidth]{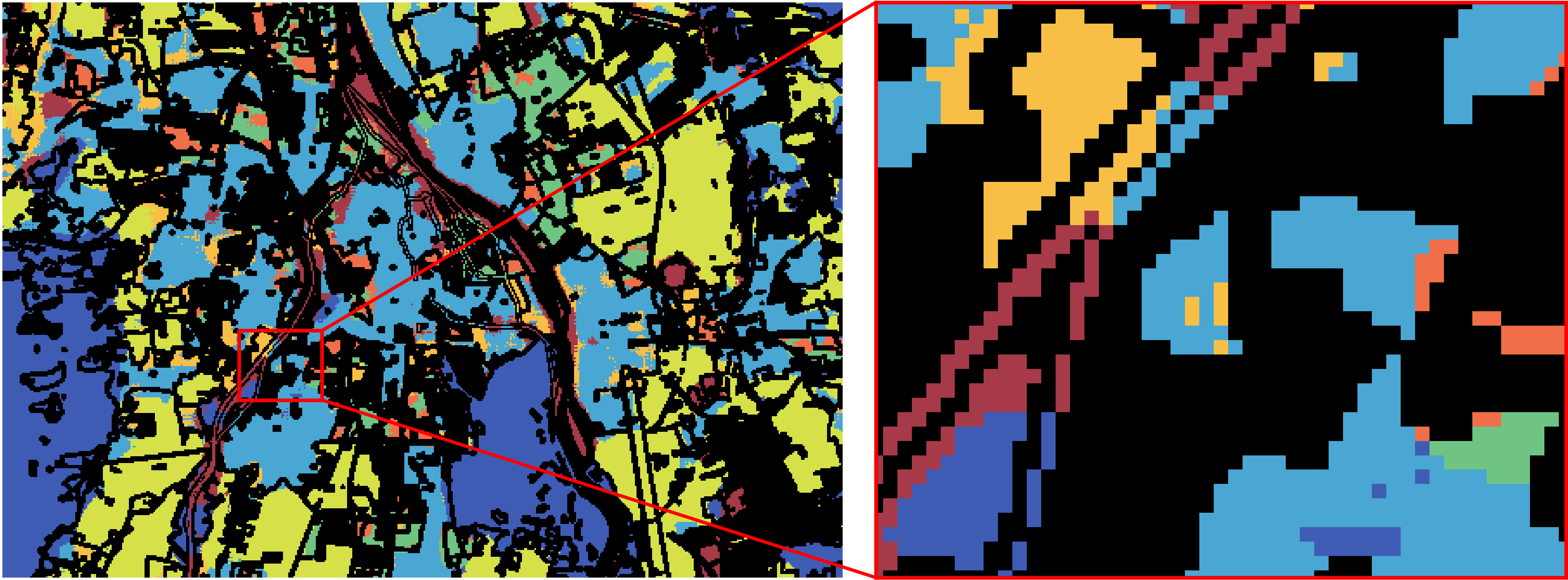} &
        \includegraphics[width=\augimgwidth]{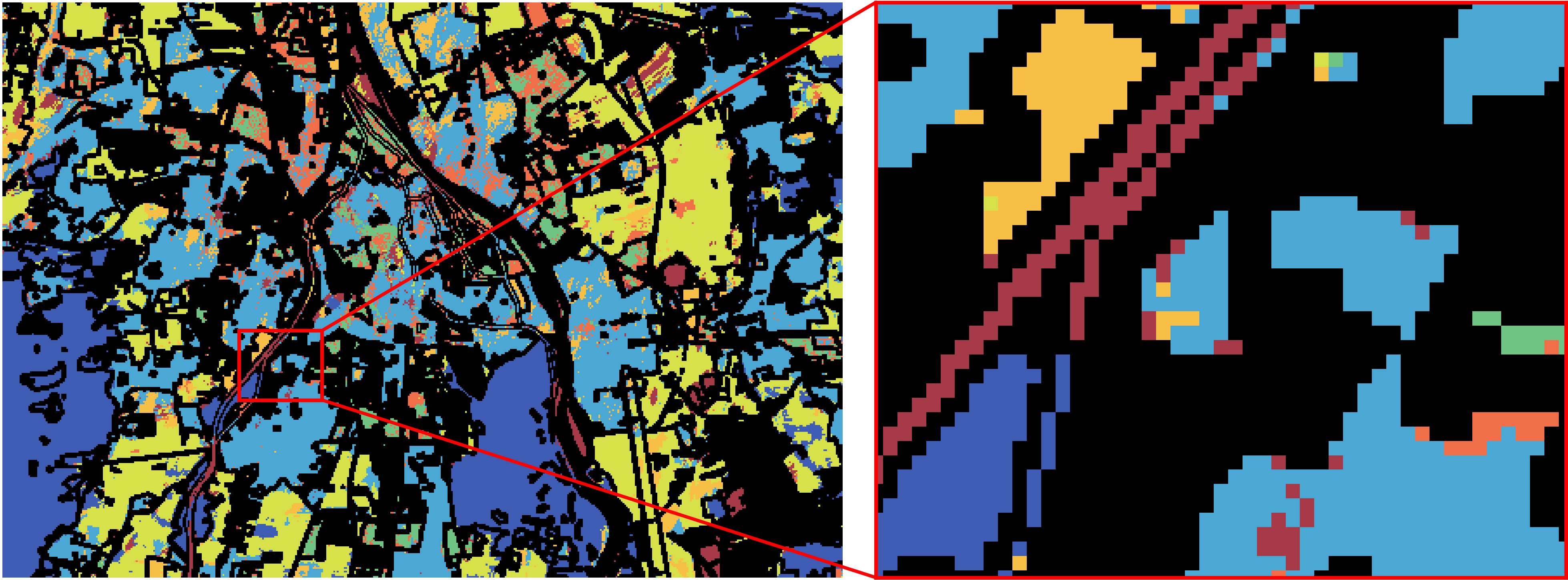} &
        \includegraphics[width=\augimgwidth]{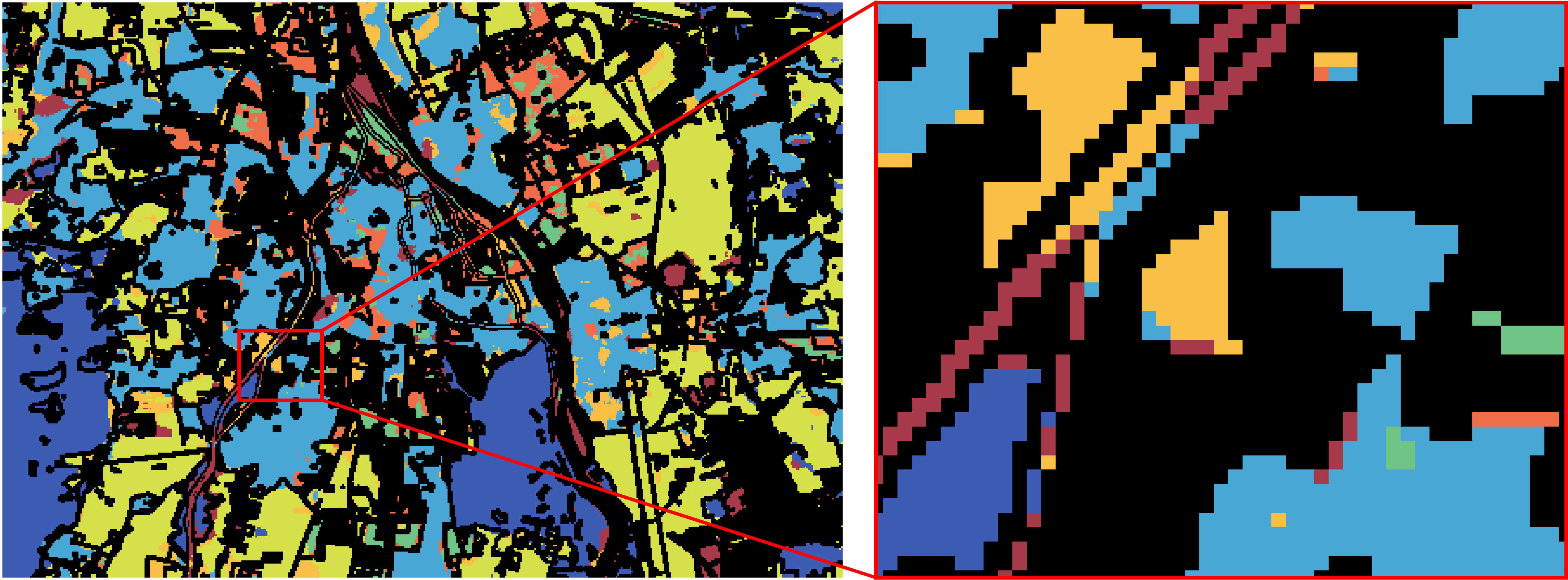} &
        \includegraphics[width=\augimgwidth]{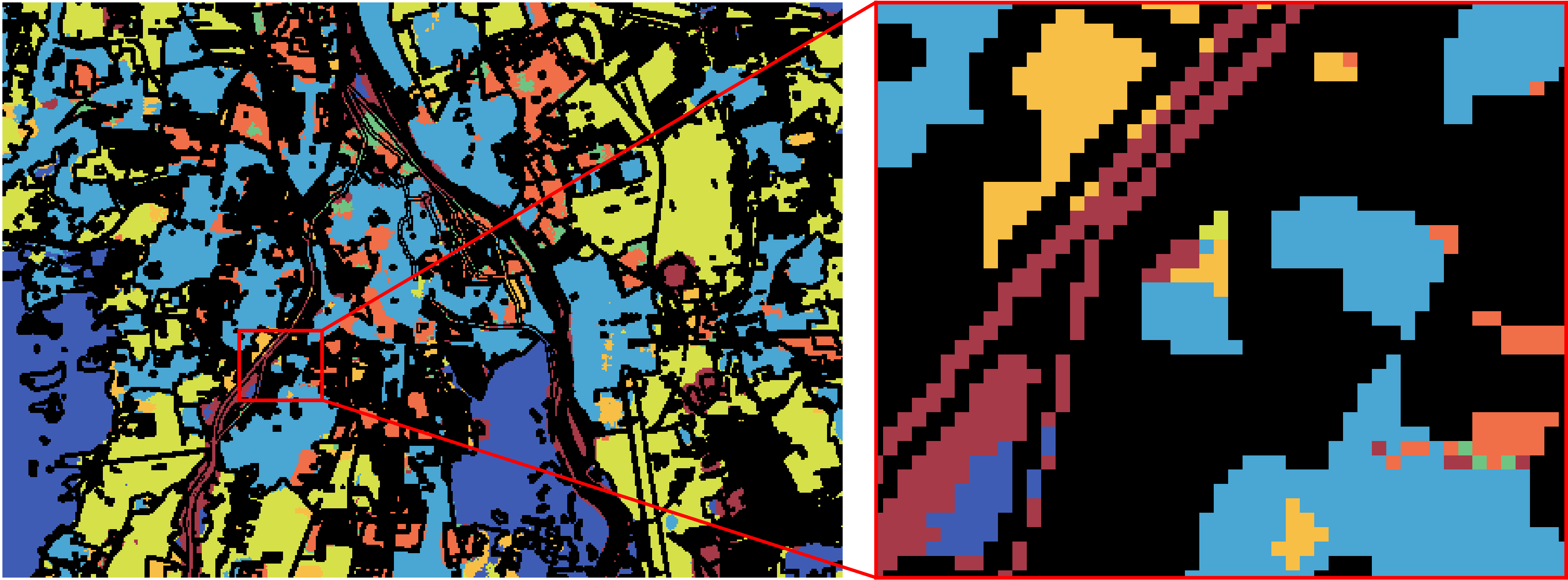} \\
        (e) CALC & (f) CrossHL & (g) DPMamba & (h) DiffCLIP \\[2pt]
        \includegraphics[width=\augimgwidth]{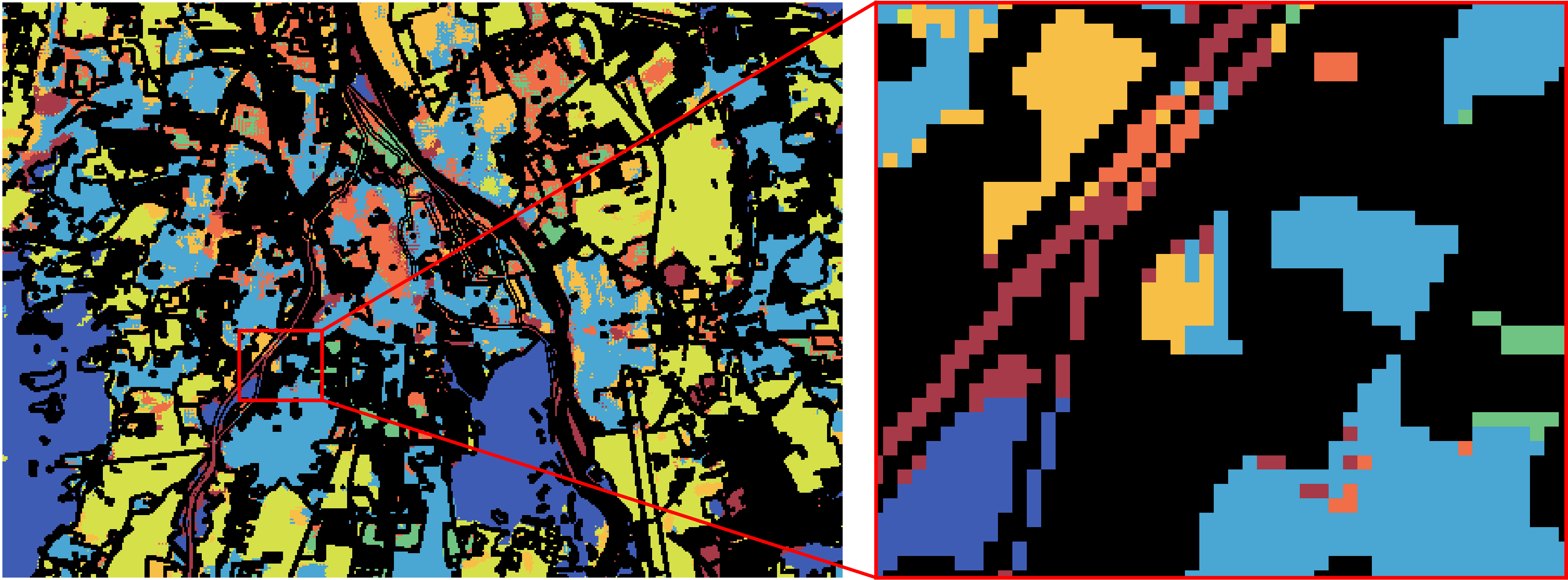} &
        \includegraphics[width=\augimgwidth]{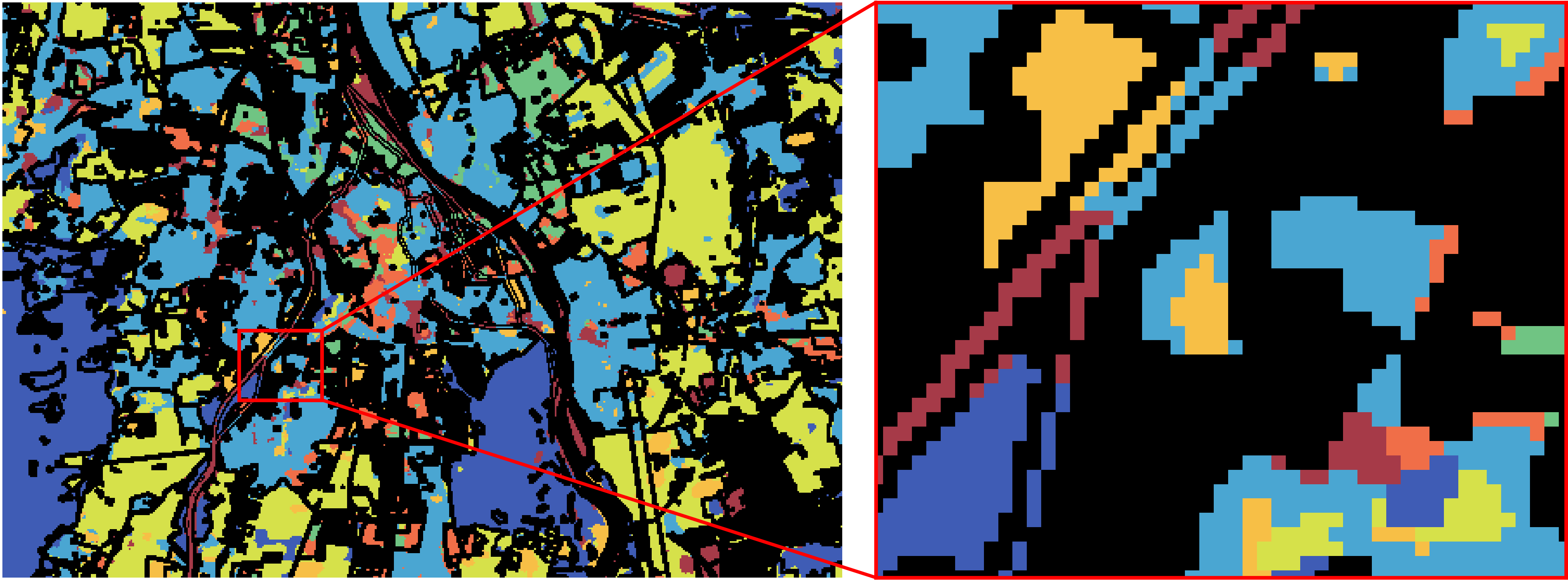} &
        \includegraphics[width=\augimgwidth]{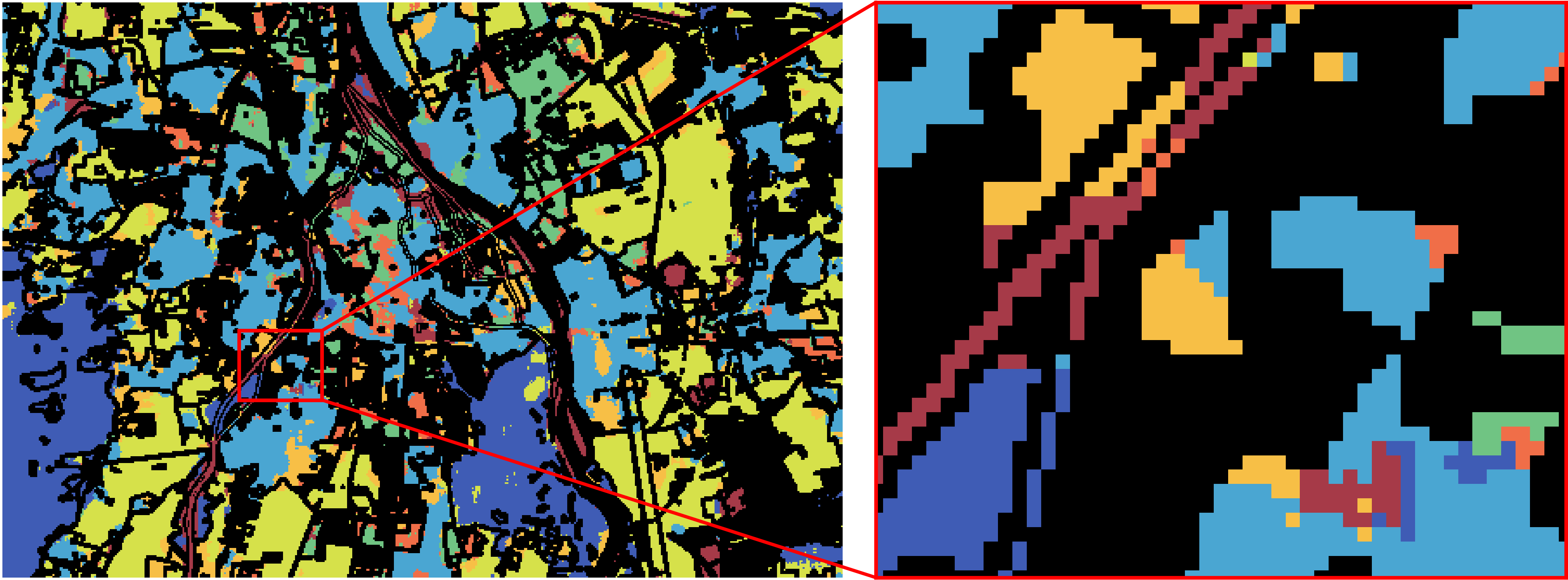} &
        \includegraphics[width=\augimgwidth]{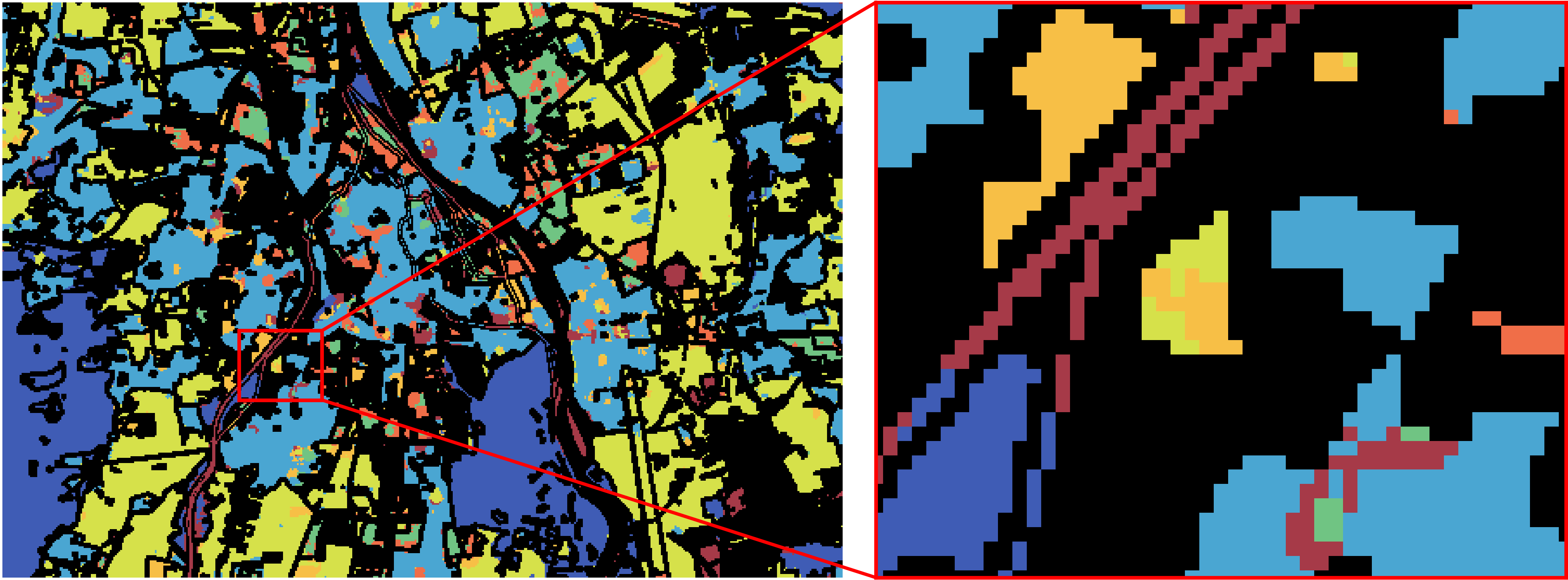} \\
        (i) MSAF & (j) E-Mamba & (k) S3Diffuser & (l) Ours
    \end{tabular*}%
    }
    \par
    \includegraphics[width=0.98\linewidth]{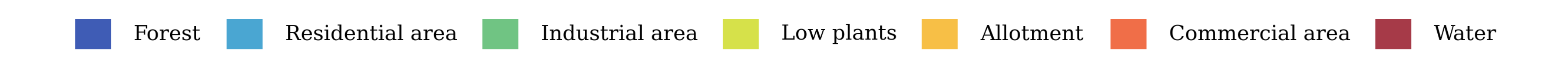}
    \caption{Augsburg classification maps. (a) Ground truth, (b)--(k) comparison methods, and (l) Ours. The area outlined in red is magnified to the right of each map.}
    \label{fig:augsburg_results_main}
\end{figure*}

\subsection{Benchmarks}

\paragraph{Datasets and Evaluation Metrics.} Following common practice, we evaluate our proposed method on four benchmark HSI-LiDAR joint classification datasets, namely MUUFL (11 classes), Houston 2013 (15 land-cover classes), Augsburg (7 land-cover classes), and Trento (6 land-cover classes). For each class, 20 samples are selected for training, 10 for validation, and the remaining samples for testing. All experimental results are reported as the mean and standard deviation over five independent runs. We report three standard metrics to evaluate classification performance: Overall Accuracy (OA), Average Accuracy (AA), and the Kappa coefficient. The role of the Kappa coefficient is to eliminate the influence of random chance, thereby accurately measuring the true classification performance of the model. For reporting convenience, all OA, AA, and Kappa values are multiplied by 100.

\paragraph{Compared Methods.} We compared our method with ten representative HSI-LiDAR joint classification models, categorizing them into: 
(1) CNN-based methods: FusAtNet \cite{fusatnet}, CouCNN \cite{coucnn}, CCR-Net \cite{ccrnet}, and CALC \cite{calc}; 
(2) Transformer-based methods: CrossHL \cite{crosshl} and MSAF \cite{msaf}; 
(3) Mamba-based methods: DPMamba \cite{dpmamba} and E-Mamba \cite{emamba}; and 
(4) Diffusion-based methods: DiffCLIP \cite{diffclip} and S3Diffuser \cite{s3diffuser}.

\subsection{Implementation Details}

In our experiments, the patch size is set to 7, the batch size is set to 64, and our model is trained for 200 epochs. We use the AdamW optimizer with a learning rate of $1 \times 10^{-4}$ and a weight decay of $1 \times 10^{-4}$. The Ordinary Differential Equation (ODE) solver of our method is Midpoint RK2, and the step count is set to 3. The experiments are implemented in Python 3.10 with PyTorch 2.9.1 on Ubuntu 22.04 with an NVIDIA RTX 4090.

\begin{table}[t]
    \centering
    {\small
    \setlength{\tabcolsep}{0.85mm}
    
    \begin{tabular}{@{}c c c c c c c@{}}
        \toprule
         $\mathcal{L}_{cls}$
        & $\mathcal{L}_{CD}$
        & $\mathcal{L}_{DT}$
        & ODE
        & OA (\%)
        & AA (\%)
        & $\kappa \times 100$ \\
        \midrule
         $\checkmark$ & & &
        & 81.73\std{0.52}
        & 83.58\std{0.85}
        & 76.64\std{0.62} \\
         $\checkmark$ & $\checkmark$ & &
        & 84.68\std{0.77}
        & 86.04\std{0.69}
        & 80.26\std{0.97} \\
         $\checkmark$ & & $\checkmark$ &
        & 83.91\std{0.84}
        & 85.39\std{0.85}
        & 79.32\std{0.95} \\
         $\checkmark$ & $\checkmark$ & $\checkmark$ &
        & 85.08\std{0.88}
        & 85.76\std{0.49}
        & 80.69\std{1.10} \\
         $\checkmark$ & $\checkmark$ & $\checkmark$
        & $\checkmark$
        & \best{85.82\std{0.71}}
        & \best{87.55\std{0.97}}
        & \best{81.69\std{0.93}} \\
        \bottomrule
    \end{tabular}%
    }
    \caption{Main ablation study on the MUUFL dataset. The best results are highlighted in bold.}
    \label{tab:ablation_main}
\end{table}

\subsection{Quantitative and Visual Results}

Table~\ref{tab:three_dataset_results} compares our method with existing approaches on MUUFL, Houston 2013, and Augsburg. The computational complexity analysis is presented in Table~\ref{tab:complexity_muufl}. Our method achieves the best OA, AA, and Kappa coefficient. Regarding diffusion-based methods, DiffCLIP and S3Diffuser suffer from a lack of generalizability. Because both methods rely on $50$ ODE steps by default, they incur significantly higher FLOPs. In contrast, our method requires only $3$ steps, as precise modeling enables it to achieve superior performance with reduced FLOPs. Mamba-based approaches, such as DPMamba and E-Mamba, achieve second-best performance on certain individual datasets; as shown in Table \ref{tab:complexity_muufl}, our design still maintains a lower computational cost than Mamba-based architectures. The Transformer-based model CrossHL delivers second-best results on the MUUFL dataset, whereas MSAF yields relatively poor performance across datasets despite its larger parameter count. As for CNN-based methods, all variants show lower classification performance due to the inherent limitations of pure CNN architectures. However, their lower computational overhead, particularly during inference time, makes them suitable for deployment on edge devices with stringent real-time requirements. Notably, our method is also built upon a CNN backbone, demonstrating that explicit and precise modeling of inter-class relationships plays a decisive role in performance. It should be noted that our method exhibits higher inference latency, which stems from the computational overhead of iterative processes such as the Sinkhorn algorithm, making it more applicable to scenarios where real-time execution is not critical. On the Trento dataset, several competing methods already exceed 98\% OA. As shown in Table~\ref{tab:main_trento_class_results}, our method achieves 98.79\% OA, 98.20\% AA, and 98.39 in $\kappa \times 100$, ranking first across all three metrics. It improves upon S3Diffuser by 0.11 percentage points in OA and 0.15 in $\kappa \times 100$, and upon DPMamba by 0.31 percentage points in AA.

Fig.~\ref{fig:muufl_results} illustrates the visual comparison on the MUUFL dataset. For the Mixed Ground class located in the bottom-right region of the map, FusAtNet, CrossHL, and E-Mamba produce visibly inferior reconstruction quality. In the central region, DPMamba and S3Diffuser misclassify nearly all pixels of the Mostly Grass class as Mixed Ground. Fig.~\ref{fig:augsburg_results_main} compares the classification maps on Augsburg. In the lower-right part of the enlarged view, FusAtNet classifies much of the Residential area as Allotment, and CCR-Net fragments the same area with Forest and Commercial area predictions. Our method produces a more coherent Residential area and preserves the continuity of the narrow diagonal region visible in the ground truth.

\begin{table}[t]
    \centering

    {\small
    \setlength{\tabcolsep}{1mm}
    
    \begin{tabular}{@{}l c c c@{}}
        \toprule
        Variant & OA (\%) & AA (\%) & $\kappa \times 100$ \\
        \midrule


        Uniform OT coupling
        & 84.34\std{1.08}
        & 84.79\std{1.61}
        & 79.79\std{1.34} \\

        w/o Spatial Cost
        & 84.00\std{1.10}
        & 85.33\std{0.80}
        & 79.39\std{1.33} \\

        w/o Wasserstein Margin
        & 83.18\std{1.73}
        & 85.46\std{1.01}
        & 78.44\std{2.06} \\

        w/o Top-K selection
        & 84.57\std{1.54}
        & 85.79\std{0.72}
        & 80.10\std{1.87} \\

        Cosine Distance 
        & 85.74\std{0.77}
        & 87.44\std{0.99}
        & 81.59\std{1.00} \\

        \textbf{Ours}
        & \best{85.82\std{0.71}}
        & \best{87.55\std{0.97}}
        & \best{81.69\std{0.93}} \\
        \bottomrule
    \end{tabular}
    }
    \caption{Component ablation study on the MUUFL dataset. The best results are highlighted in bold.}
    \label{tab:ablation_components}
\end{table}

\begin{figure}[!t]
    \centering
    
    \includegraphics[width=1.0\linewidth]{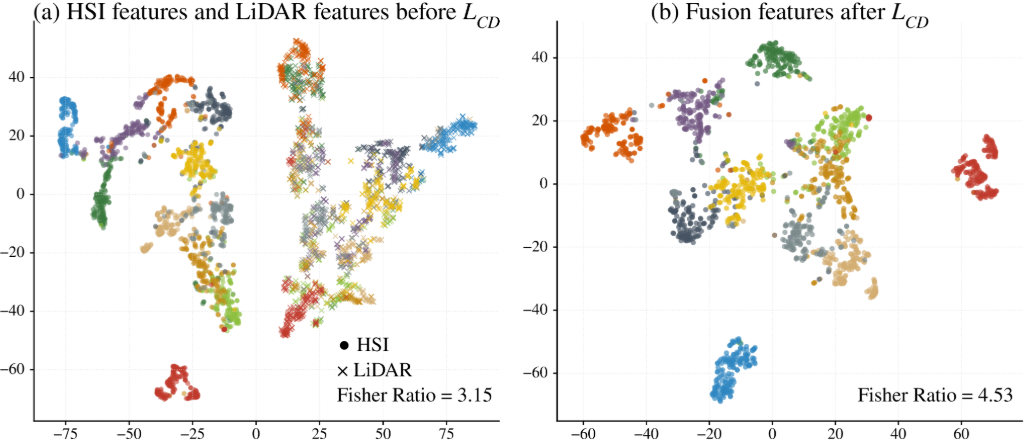}

    \caption{t-SNE map visualization of feature distributions before and after applying \(\mathcal{L}_{CD}\) on the MUUFL dataset. Different colors represent different classes.}
    
    \label{fig:t-sne}
\end{figure}

\begin{figure*}[t]
    \centering
    \includegraphics[width=0.325\linewidth]{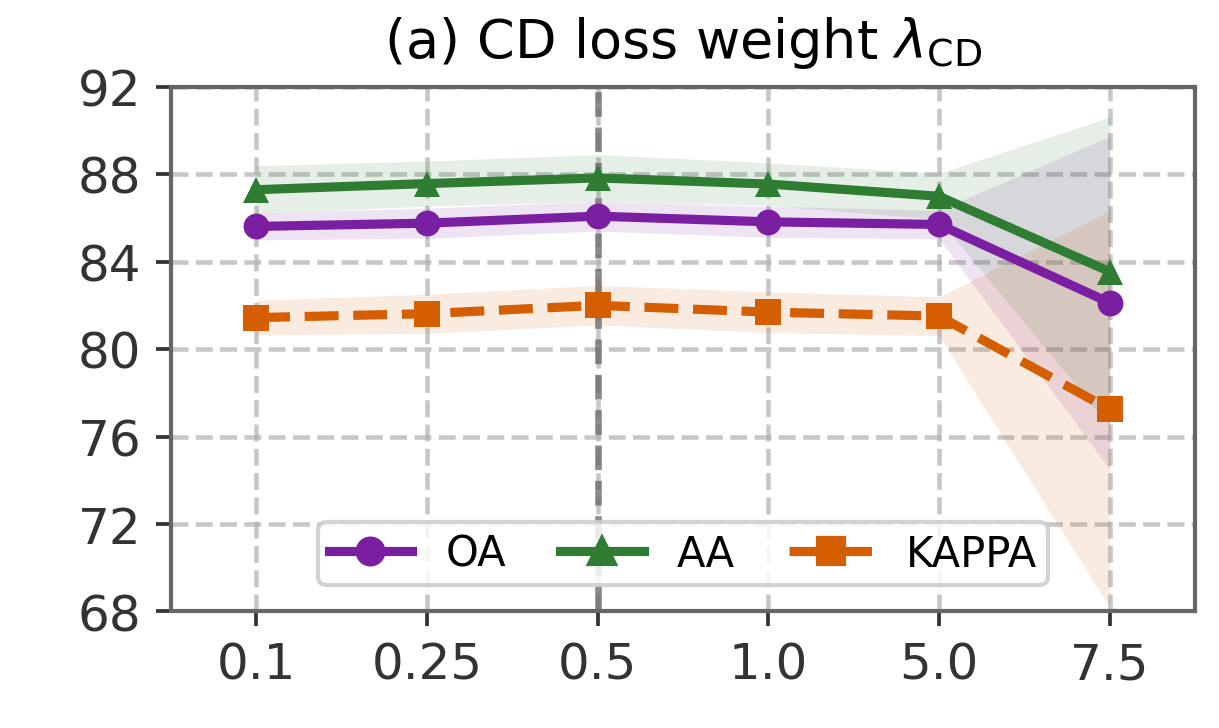}\hfill
    \includegraphics[width=0.325\linewidth]{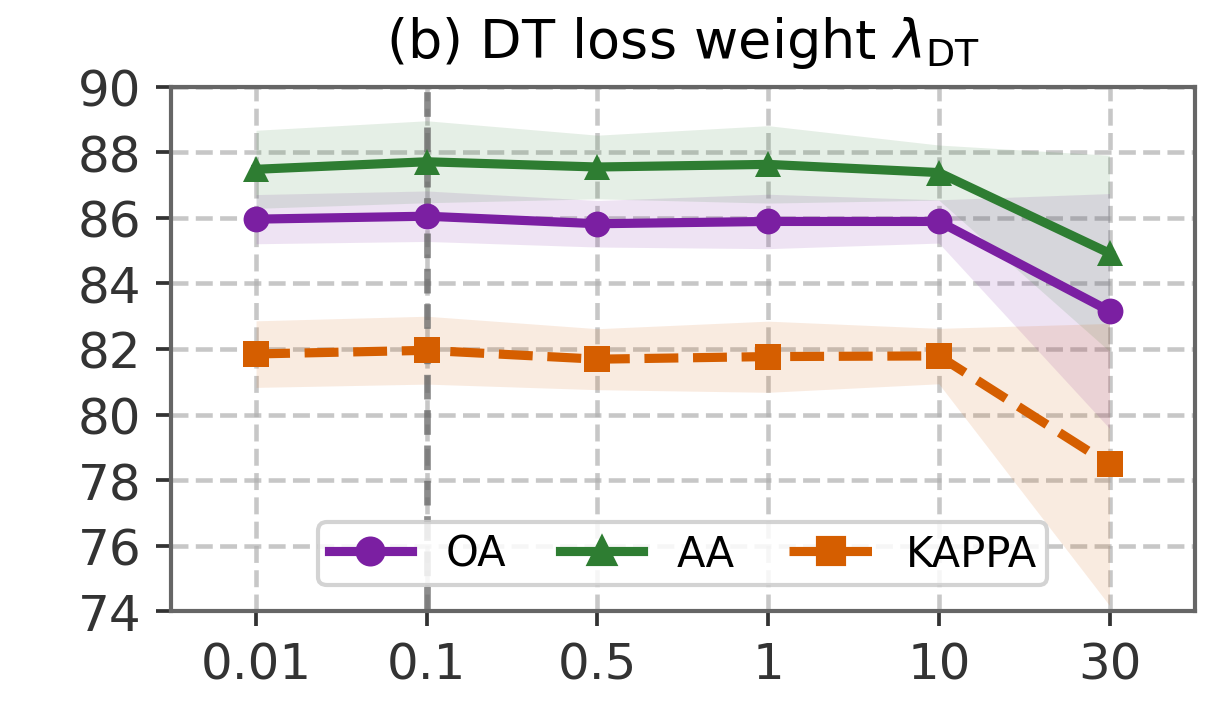}\hfill
    \includegraphics[width=0.325\linewidth]{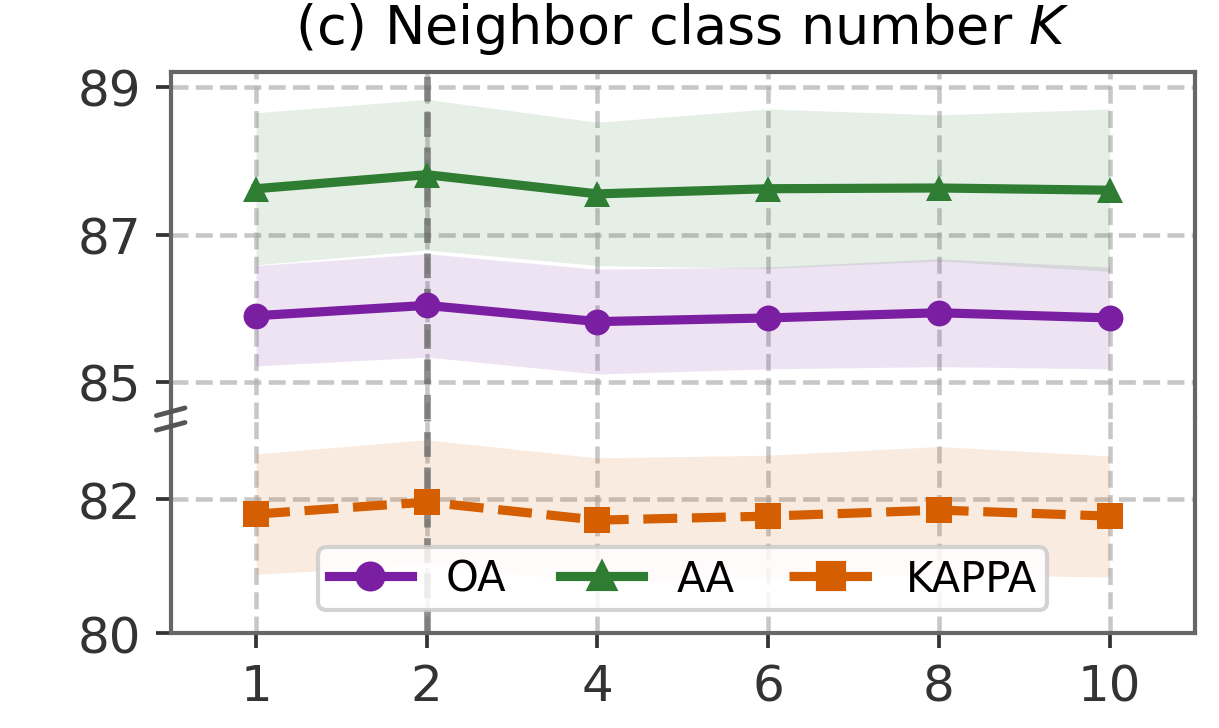}
    \par
    \includegraphics[width=0.325\linewidth]{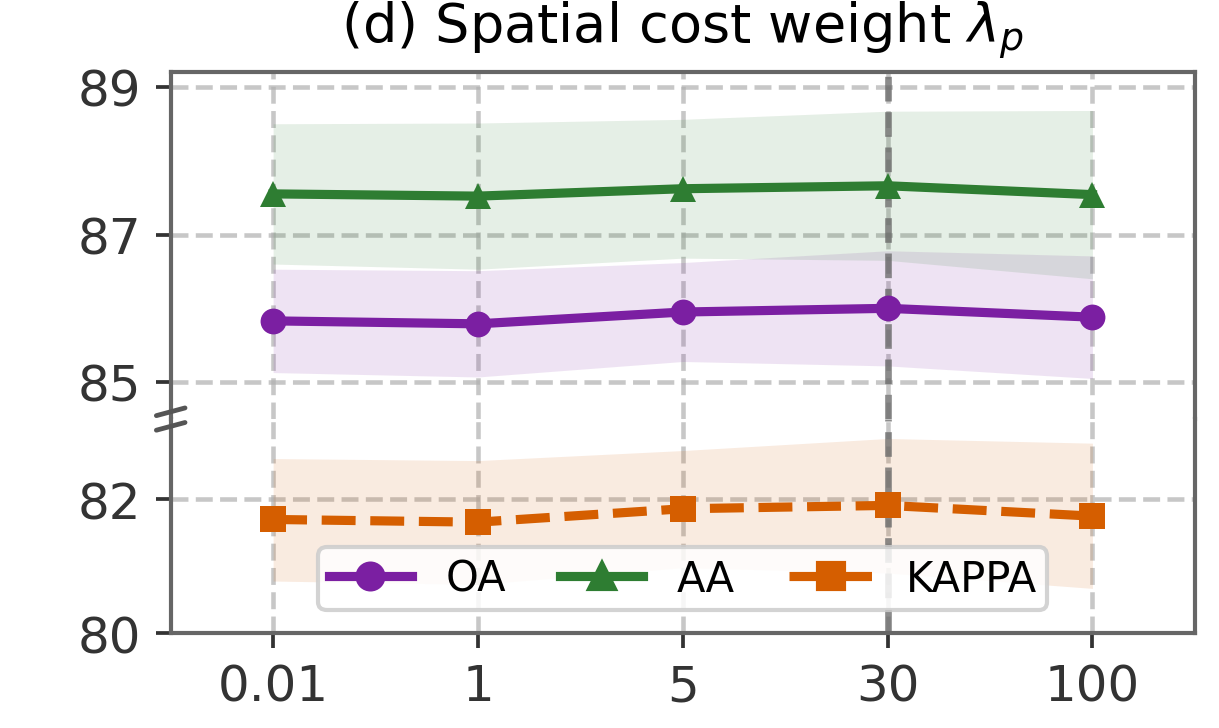}\hfill
    \includegraphics[width=0.325\linewidth]{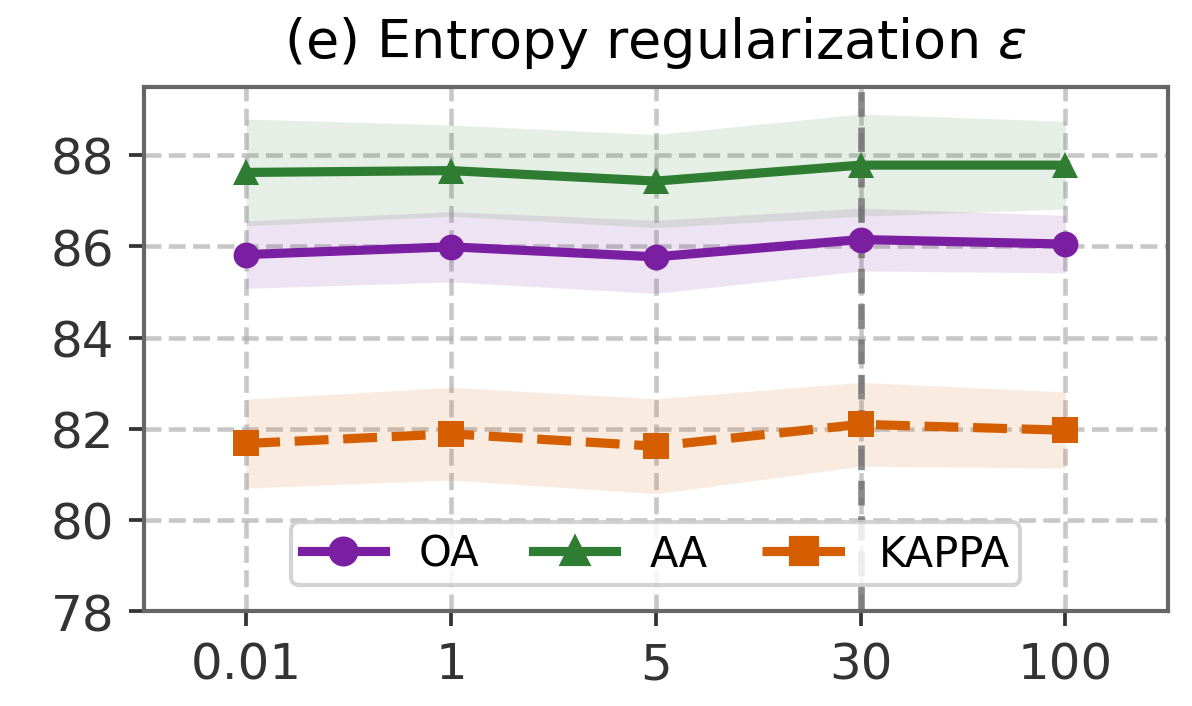}\hfill
    \includegraphics[width=0.325\linewidth]{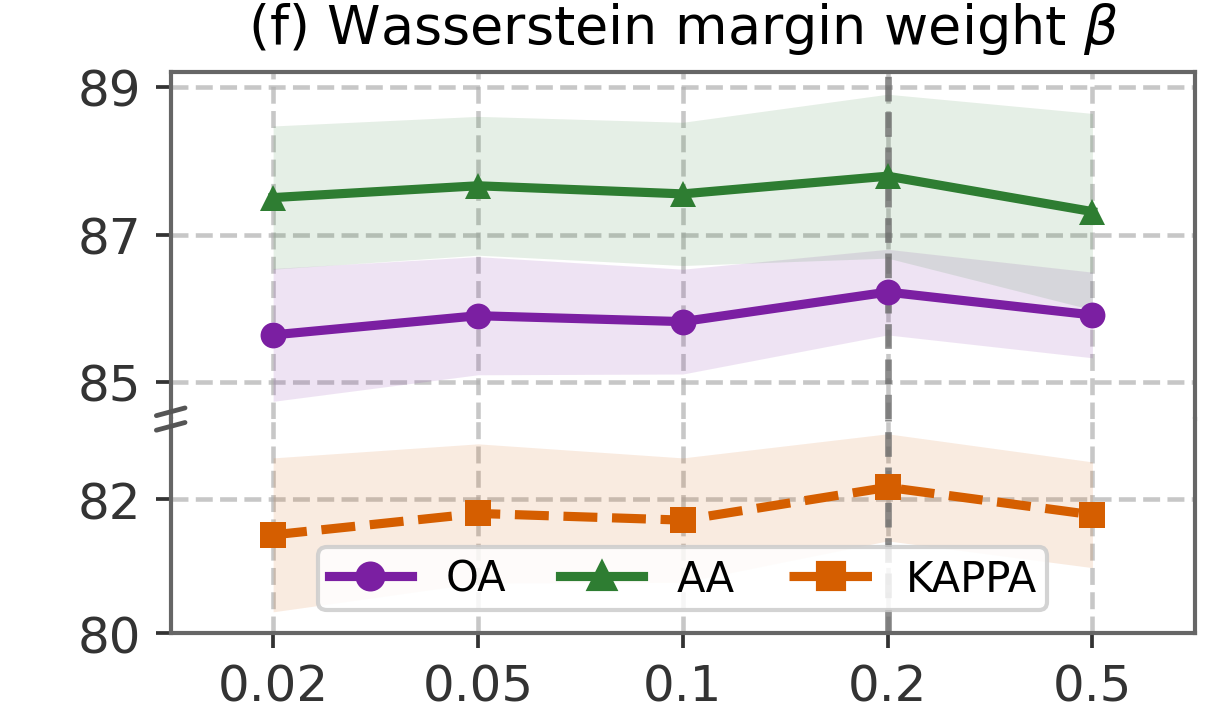}
    \caption{Sensitivity analysis of six important hyperparameters on the MUUFL dataset. (a) CD loss weight $\lambda_{\mathrm{CD}}$, (b) DT loss weight $\lambda_{\mathrm{DT}}$, (c) Neighbor class number $K$ of Eq. \eqref{eq:neighbor_set}, (d) Spatial cost weight $\lambda_p$ in Eq. \eqref{eq:ground_cost}, (e) Entropy regularization $\epsilon$ in Eq. \eqref{eq:entropic_ot}, (f) Wasserstein margin weight $\beta$ of Eq. \eqref{eq:cd_loss}. The shaded area indicates the standard deviations across five runs.}
    \label{fig:sensitivity_results}
\end{figure*}

\subsection{Ablation Studies}

To examine the contribution of each design, we conduct main and component-level ablation studies on the MUUFL dataset.

\begin{figure}[!t]
    \centering
    
    \includegraphics[width=1.0\linewidth]{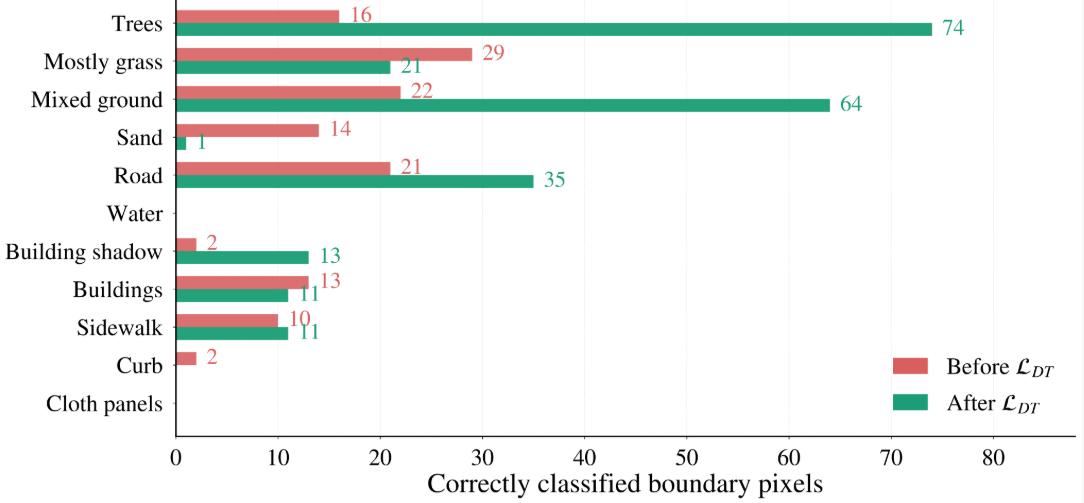}

    \caption{Effect of \(\mathcal{L}_{DT}\) on boundary-pixel classification on the MUUFL dataset. Boundary pixels are defined as samples within three pixels of a class boundary.}
    
    \label{fig:boundary}
\end{figure}

\paragraph{Main Ablation Studies.} As shown in Table \ref{tab:ablation_main}, the baseline denotes the backbone network without any proposed components, including the Flow Matching module, which directly predicts outputs via standard neural operations. The second row `w/ $\mathcal{L}_{CD}$' refers to adding only the Class-Discriminative Optimal Transport Flow process, while `w/ $\mathcal{L}_{DT}$' represents retaining only the Distributional Transition Modeling process. Furthermore, `w/ $\mathcal{L}_{CD}+\mathcal{L}_{DT}$' denotes classifying features directly without integrating through the learned velocity field, where ODE stands for ordinary differential equation. These results demonstrate that all of our proposed modules are effective. Fig. \ref{fig:t-sne} shows the t-SNE visualizations before and after applying $\mathcal{L}_{CD}$, indicating that $\mathcal{L}_{CD}$ enhances inter-class separability among fused features. To characterize the ratio of inter-class distance to intra-class dispersion, we adopt the Fisher ratio. The Fisher ratio improves by 44\%, verifying the effectiveness of $\mathcal{L}_{CD}$. Moreover, Fig. \ref{fig:boundary} depicts the classification of boundary pixels before and after introducing $\mathcal{L}_{DT}$, where correctly classified pixels rise from 129 to 230---a 78\% increase in correctly labeled pixels.

\paragraph{Component-level Ablation Studies.} Table \ref{tab:ablation_components} further evaluates the internal designs of the complete model. `Uniform OT coupling' represents replacing the cost-based coupling matrix learned by the Sinkhorn algorithm with a uniform matrix where all sample pairs share equal weights. In other words, source-to-target correspondences are no longer determined by feature similarity. `w/o Spatial Cost' denotes removing the second term in Eq. \eqref{eq:ground_cost}---namely, the spatial coordinate distance---thereby computing pair correspondences based solely on latent feature distances. Meanwhile, `w/o Wasserstein Margin' refers to removing the final term in Eq. \eqref{eq:cd_loss}, which omits the explicit constraint on the minimum separation distance between fused distributions of different classes. `w/o Top-K selection' indicates considering all alternative classes within the current batch as candidate neighbors in Eq. \eqref{eq:neighbor_set}, rather than filtering them. `Cosine Distance' in Eq. \eqref{eq:ground_cost} and Eq. \eqref{eq:neighbor_set} denotes replacing the distance metric with cosine similarity, which leads to a slight drop in performance. Overall, these results confirm that all of our designed components contribute positively to the final joint classification performance.

\subsection{Parameter Sensitivity Studies}

 We conducted parameter sensitivity analysis on the primary hyperparameters. To minimize the impact of random seed variations, all reported results represent the mean and standard deviation calculated over five independent runs. As shown in Fig. \ref{fig:sensitivity_results}(a), with the increase of $\lambda_{CD}$ (the weight for $\mathcal{L}_{CD}$), the classification performance initially improves and then degrades, exhibiting a sharp drop when $\lambda_{CD}$ exceeds $5$. Consequently, we adopt $\lambda_{CD} = 0.5$ as the optimal setting. Similarly, as depicted in Fig. \ref{fig:sensitivity_results}(b), the model performance rises first and then declines as the weight $\lambda_{DT}$ of $\mathcal{L}_{DT}$ increases, leading us to select $\lambda_{DT} = 0.1$. The sensitivity analysis regarding the number of neighbor classes $K$ in Eq. \eqref{eq:neighbor_set} is presented in Fig. \ref{fig:sensitivity_results}(c). It can be observed that performance increases initially before decreasing as $K$ grows. This suggests that an object typically neighbors only a few distinct categories, which aligns well with the spatial characteristics of real-world remote sensing imagery. Fig. \ref{fig:sensitivity_results}(d)--(f) present the sensitivity evaluation results for the spatial cost weight $\lambda_p$ in Eq. \eqref{eq:ground_cost}, the entropy regularization parameter $\epsilon$ in Eq. \eqref{eq:entropic_ot}, and the Wasserstein margin weight $\beta$ in Eq. \eqref{eq:cd_loss}, respectively. The model exhibits strong robustness against variations in $\lambda_p$ and $\epsilon$. Meanwhile, as $\beta$ grows, the overall performance exhibits a typical trend of initial improvement followed by a degradation.

\section{Conclusion}

In this work, we proposed Class-Structured Optimal Transport Flow Matching (CSOT-FM) for HSI-LiDAR joint classification, reformulating multimodal fusion into a class-structured distribution transport problem. CSOT-FM uses within-class optimal transport to establish correspondences between unimodal and fused features, and learns a velocity field that refines HSI and LiDAR features toward their corresponding fused class distributions. Moreover, our method explicitly constructs transition distributions between neighboring classes to represent boundary pixels that are difficult to characterize using hard class assignments. Extensive experiments on four benchmark datasets demonstrate the effectiveness of our method. Ablation and sensitivity studies validate the effectiveness of our choices.  In the future, we plan to apply this method to other multimodal classification problems.

\section*{Acknowledgments}
This work was supported by the Postgraduate Scientific Research Innovation Project of Hunan Province under Grant No.~XJQZB2026009.

\bibliography{aaai2027}

\clearpage
\appendix

\twocolumn[
\begin{center}
    {\LARGE \bfseries Supplementary Material}
\end{center}
\bigskip
]

\section*{Outline of the Supplementary Material}

To provide a comprehensive overview and support the main manuscript, this supplementary document is organized into the following sections:

\begin{itemize}
    \item \textbf{Sec. \ref{sec:sinkhornsolver}} provides the standard Sinkhorn algorithm for approximately solving the OT problem.


    \item \textbf{Sec. \ref{sec:relatedwork}} expands the literature review through a detailed discussion of traditional and deep learning-based methods for joint HSI-LiDAR classification, as well as generative methods for hyperspectral image processing and multimodal fusion.

    \item \textbf{Sec. \ref{sec:benchmarks}} introduces representative state-of-the-art HSI-LiDAR joint classification methods.

    \item \textbf{Sec. \ref{sec:pseudocode}} presents the pseudocode for the proposed algorithm.
    
    \item \textbf{Sec. \ref{sec:metrics}} provides explicit mathematical formulations and definitions for the evaluation metrics used in our quantitative assessment, including Overall Accuracy (OA), Average Accuracy (AA), the Kappa coefficient, and the \textbf{Fisher Ratio} for measuring feature discriminability.
    
    \item \textbf{Sec. \ref{sec:datasets}} details the specific configurations, spatial resolutions, spectral bands, and sample splits of the multi-modal remote sensing datasets utilized in our comparative experiments.

    \item \textbf{Sec. \ref{sec:robustness}} investigates model stability and generalization capabilities under varying noise levels, modal missing scenarios, and distribution shifts.

    \item \textbf{Sec. \ref{sec:ablation}} provides additional ablation studies.
    
    \item \textbf{Sec. \ref{sec:parameter}} provides additional parameter sensitivity studies.
    
    \item \textbf{Sec. \ref{sec:complexity}} provides a complexity analysis of the proposed framework.

    \item \textbf{Sec. \ref{sec:additional_experiments}} supplies extensive complementary experimental data, comprehensive per-class classification accuracies, and enlarged qualitative classification maps for visual comparison.
\end{itemize}



\section{Sinkhorn Solver}
\label{sec:sinkhornsolver}

The entropically regularized optimal transport problem in Eq.~\eqref{eq:entropic_ot} is approximately solved using the Sinkhorn algorithm. Note that solving entropically regularized optimal transport via the Sinkhorn algorithm (also known as the Sinkhorn-Knopp algorithm) represents a standard matrix iteration pipeline in the field of optimal transport (OT) \cite{cuturi2013sinkhorn}. For each modality-class pair $(m,c)$, the Gibbs kernel is first constructed from the transport cost matrix $\mathbf{J}_{m,c}$ as 
\begin{equation}
\label{eq:gibbs_kernel}
K_{m,c}(i,r)
=
\exp\left(
-\frac{J_{m,c}(i,r)}{\epsilon}
\right),
\end{equation}
where $\epsilon$ is the entropic regularization coefficient. This transformation assigns larger kernel values to source-target pairs with smaller transport costs.

The regularized transport plan can be expressed in the matrix-scaling form
\begin{equation}
\label{eq:sinkhorn_factorization}
\boldsymbol{\pi}_{m,c}
=
\operatorname{diag}(\mathbf{u})
\mathbf{K}_{m,c}
\operatorname{diag}(\mathbf{v}),
\end{equation}
where $\mathbf{u}$ and $\mathbf{v}$ are the row and column scaling
vectors, respectively. They are introduced to enforce the prescribed
marginal constraints
\begin{equation}
\label{eq:sinkhorn_marginal_constraints}
\boldsymbol{\pi}_{m,c}\mathbf{1}_{n_c}
=
\mathbf{a},
\qquad
\boldsymbol{\pi}_{m,c}^{\mathrm{T}}\mathbf{1}_{n_c}
=
\mathbf{b},
\end{equation}
where $\mathbf{a}$ and $\mathbf{b}$ denote the source and target
marginal distributions.

Starting from positive scaling vectors, Sinkhorn iterations alternately
update $\mathbf{u}$ and $\mathbf{v}$ as
\begin{equation}
\label{eq:sinkhorn_update}
\begin{aligned}
\mathbf{u}^{(t+1)}
&=
\mathbf{a}
\oslash
\left(
\mathbf{K}_{m,c}\mathbf{v}^{(t)}
\right),\\
\mathbf{v}^{(t+1)}
&=
\mathbf{b}
\oslash
\left(
\mathbf{K}_{m,c}^{\mathrm{T}}\mathbf{u}^{(t+1)}
\right),
\end{aligned}
\end{equation}
where $\oslash$ denotes element-wise division. $t=10$ denotes the iteration index of the Sinkhorn algorithm. The update of $\mathbf{u}$ rescales the rows of the transport plan to match the source marginal $\mathbf{a}$, while the update of $\mathbf{v}$ rescales its columns to match the target marginal $\mathbf{b}$. Since one normalization may slightly disturb the other marginal constraint, the two updates are performed alternately until convergence.

After convergence, the approximate optimal transport plan is obtained
as
\begin{equation}
\label{eq:sinkhorn_plan}
\boldsymbol{\pi}_{m,c}^{*}
=
\operatorname{diag}(\mathbf{u})
\mathbf{K}_{m,c}
\operatorname{diag}(\mathbf{v}).
\end{equation}
The resulting transport plan approximately satisfies the prescribed source and target marginal constraints and is subsequently used in Eq.~\eqref{eq:entropic_ot}.

\section{Related Work}
\label{sec:relatedwork}

\subsection{Traditional Methods for HSI-LiDAR Joint Classification}

Before deep representation learning became prevalent, HSI-LiDAR joint classification primarily relied on handcrafted feature extraction followed by shallow classifiers. Since HSI provides detailed spectral signatures while LiDAR captures elevation and structural information, early studies commonly constructed spectral-spatial-elevation descriptors from both modalities. Morphological, attribute, and extinction profiles were widely used to encode spatial context and geometric structures from hyperspectral principal components and LiDAR-derived representations \cite{tradition2,extinctionclass,extinctionfusion}. Although these descriptors improve contextual discrimination, they often produce high-dimensional and redundant feature stacks.

To obtain more compact representations, subspace learning, sparse representation, low-rank modeling, and graph-based fusion were explored to project heterogeneous features into latent spaces or model sample relationships \cite{graphfusion,lowrankfusion}. Composite kernel learning also integrated spectral, spatial, and elevation kernels within unified classifiers \cite{composite2,composite3}. However, these methods depend heavily on manually designed descriptors, sensitive parameter settings, and shallow decision models, limiting their ability to capture complex interactions between spectral and elevation information.

\subsection{Deep Learning Methods for HSI-LiDAR Joint Classification}

Deep learning has significantly advanced HSI-LiDAR classification through end-to-end multimodal representation learning. Early CNN-based methods extracted modality-specific features and performed feature- or decision-level fusion. Coupled CNNs \cite{coucnn} employed separate branches with shared high-level layers, while CCR-Net \cite{ccrnet} transferred information through cross-channel reconstruction. FusAtNet \cite{fusatnet} further introduced self- and cross-attention to enhance spectral responses and exploit LiDAR-guided spatial information. CALC \cite{calc} used adversarial learning and adaptive fusion to capture shared semantics and complementary modality-specific features. However, the limited receptive fields of CNNs restrict their ability to model global cross-modal dependencies.

Transformer-based methods were subsequently developed to improve global representation learning. GLT-Net \cite{gltnet} combined multiscale CNNs with Transformers to capture local spatial patterns and global spectral relations. CrossHL \cite{crosshl} and MSAF \cite{msaf} further explored hierarchical CNN-Transformer architectures, modality-specific encoders, LiDAR-guided attention, and masked self-attention. Despite their strong modeling capacity, these methods often incur substantial computational and memory costs because of the quadratic complexity of self-attention.

More recently, Mamba-based models have emerged as efficient alternatives for long-range dependency modeling. E-Mamba \cite{emamba} employs dual-branch state-space blocks and Cross-Mamba modules for cross-modal interaction, while DPMamba \cite{dpmamba} addresses missing modalities through modality-aware Mamba, prompt learning, and text-bridging distillation. Although these approaches improve efficient multimodal fusion, most existing methods primarily capture local, sequential, or pairwise relations, leaving the global distributional relationships among multimodal samples insufficiently explored.

\subsection{Generative Methods for Hyperspectral Image Processing}

Generative models provide a natural framework for learning global data distributions and have been applied to hyperspectral classification \cite{genclassification2}, super-resolution \cite{gensuperresolution2}, target and anomaly detection \cite{gendetection2,gendetection3,genanomaly2}, and spectral unmixing \cite{genunmixing}. Early GAN- and VAE-based methods mainly focused on data augmentation and background modeling. GANs were used to synthesize target and background spectra or improve anomaly discrimination \cite{gendetection2,genanomaly1}, whereas VAE-AD and OS-VAE modeled background distributions for anomaly and target detection \cite{genanomaly2,gendetection3}. Diffusion-based methods later extended generative modeling to spectral-spatial representation learning and synthetic sample generation, as demonstrated by SpectralDiff \cite{genclassification1} and FedDA-HSI \cite{genclassification2}.

Generative approaches for HSI-LiDAR joint classification remain relatively limited. CALC \cite{calc} employs adversarial learning to capture shared and complementary multimodal features. DiffCLIP \cite{diffclip} combines CLIP with mask diffusion for multimodal distribution modeling, while MDFL \cite{mdfl} applies diffusion-based posterior sampling to jointly model spectral, spatial, and frequency-domain information. S3Diffuser \cite{s3diffuser} further integrates frequency reconstruction, state-space modeling, and conditional diffusion to enhance multimodal fusion.

GANs offer fast inference but may suffer from unstable optimization and mode collapse \cite{gendetection2,genanomaly1}, whereas VAEs provide stable latent modeling but often produce over-smoothed representations \cite{genanomaly2,gendetection3}. Diffusion models achieve high-quality and stable generation, but their iterative sampling is computationally expensive, and predefined noise priors may not conform to real spectral structures \cite{mdfl,diffclip,s3diffuser}. In contrast, flow matching \cite{hyperflow} learns continuous transport paths with simpler objectives, faster sampling, and flexible path design, making it well suited to task-specific distribution modeling. Nevertheless, its application to HSI-LiDAR joint classification remains largely unexplored.

\section{Benchmarks}
\label{sec:benchmarks}

\begingroup
\setlength{\leftmargini}{19pt}
\begin{enumerate}

    \item \textbf{FusAtNet} \cite{fusatnet}. Based on the CNN architecture, FusAtNet introduces a dual-attention fusion framework. It uses self-attention to enhance spectral responses from HSI and uses cross-attention to apply LiDAR-derived attention maps to the spatial representation of HSI.

    \item \textbf{CouCNN} \cite{coucnn}. CouCNN uses two coupled CNN branches to extract HSI spectral-spatial features and LiDAR elevation features. It shares parameters in high-level layers and fuses features for multimodal classification.
    
    \item \textbf{CCR-Net} \cite{ccrnet}. CCR-Net is a CNN-based fusion model that uses cross-channel reconstruction to exchange information between modalities and learn compact fused features.
    
    \item \textbf{CALC} \cite{calc}. CALC uses coupled adversarial feature learning to extract shared high-level semantics and modality-specific complementary information, followed by adaptive multi-level fusion.
    
    \item \textbf{CrossHL} \cite{crosshl}. CrossHL is a Transformer-based fusion model that uses LiDAR tokens as queries and hyperspectral tokens as keys and values, allowing LiDAR-guided spectral-spatial cross-attention.
    
    \item \textbf{DPMamba} \cite{dpmamba}. DPMamba combines a modality-aware Mamba backbone with text-bridging distillation to model cross-modal interactions and improve robustness when one modality is missing.
    
    \item \textbf{DiffCLIP} \cite{diffclip}. DiffCLIP combines CLIP with unsupervised mask diffusion learning to learn shared multimodal visual representations and align them with class-label text embeddings.
    
    \item \textbf{MSAF} \cite{msaf}. Based on a hybrid CNN-Transformer architecture,  MSAF extracts multimodal features with lightweight mobile convolution blocks and performs fusion through multi-view token embedding and masked self-attention.
    
    \item \textbf{E-Mamba} \cite{emamba}. E-Mamba uses dual-branch visual state-space blocks for modality-specific feature extraction and Cross-Mamba modules for efficient information exchange between modalities.
    
    \item \textbf{S3Diffuser} \cite{s3diffuser}. S3Diffuser combines frequency reconstruction, selected state-space channel exchange, and conditional diffusion for multimodal feature refinement. Since the official implementation of S3Diffuser is not available, we reimplement it based on the original paper and evaluate it under the same experimental protocol.
    
\end{enumerate}
\endgroup

\section{Algorithm Pseudocode}
\label{sec:pseudocode}
To facilitate a better understanding of the operational logic of our model, the detailed pseudocode is provided in Algorithm \ref{alg:training}.

\begin{algorithm}[!ht]
\caption{Training Procedure of CSOT-FM}
\label{alg:training}
\footnotesize
\begin{algorithmic}[1]
\setlength{\itemsep}{0.18em}

\Require Paired dataset $\mathcal{D}$; epochs $E$; batch size $B$;
ODE steps $S$; neighboring-class number $K$.

\State Initialize CSOT-FM.

\For{$e=1,\ldots,E$}
    \State Sample a mini-batch from $\mathcal{D}$.

    \State Encode HSI and LiDAR into
    $\mathbf{z}^{X}$ and $\mathbf{z}^{Y}$.

    \State Refine both modality features using the
    $S$-step ODE solver.

    \State Dynamically fuse the refined features into
    $\mathbf{z}^{F}$ using Eq.~\eqref{eq:refined_fusion}.

    \State Compute class-wise ground costs $J_{m,c}$
    using Eq.~\eqref{eq:ground_cost}.

    \State Obtain transport plans $\pi_{m,c}^{*}$
    using Eq.~\eqref{eq:entropic_ot}.

    \State Construct the OT-guided flow paths and compute
    $\mathcal{L}_{\mathrm{CD}}$ using Eqs.~\eqref{eq:conditional_path} and \eqref{eq:cd_loss}.

    \State Obtain the fused representation
    $\mathbf{z}^{F}$ using Eq.~\eqref{eq:refined_fusion}.

    \State Select candidate neighboring classes
    $\mathcal{B}_i$ using Eq.~\eqref{eq:neighbor_set}.

    \State Construct the transition distributions using
    Eq.~\eqref{eq:transition_distribution}.

    \State Compute $\mathcal{L}_{\mathrm{DT}}$
    using Eqs.~\eqref{eq:transition_position} and \eqref{eq:dt_loss}.

    \State Compute $\mathcal{L}_{\mathrm{cls}}$
    using Eq.~\eqref{eq:classification_loss}.

    \State Update CSOT-FM using the total objective
    in Eq.~\eqref{eq:total_loss}.
\EndFor

\end{algorithmic}
\end{algorithm}

\section{Evaluation Metrics}
\label{sec:metrics}

To provide a comprehensive and reproducible evaluation of HSI-LiDAR joint classification performance, we report both global and class-level classification metrics. Since land-cover datasets often contain imbalanced category distributions, a single overall metric may not fully reflect the recognition ability of a model across different classes. Therefore, in addition to Overall Accuracy (OA), which evaluates the overall correctness over all test samples, we further report Average Accuracy (AA) and the Kappa coefficient. AA treats each class equally by averaging class-wise accuracies, thereby providing a balanced evaluation across categories. The Kappa coefficient measures the agreement between predicted and ground-truth labels while accounting for agreement that may occur by chance. We also report class-wise accuracy to show the recognition performance of each individual land-cover category. OA and AA are reported as percentages, and Kappa is reported as $\kappa \times 100$ in the experimental tables.

We also report the \textbf{Fisher Ratio} used in Fig.~\ref{fig:t-sne} here.

Let $\mathbf{M}=[m_{ij}] \in \mathbb{R}^{C \times C}$ denote the confusion matrix, where $m_{ij}$ represents the number of samples belonging to class $i$ but predicted as class $j$, and $C$ is the number of land-cover classes. The total number of test samples is denoted as $N=\sum_{i=1}^{C}\sum_{j=1}^{C}m_{ij}$.

The class-wise accuracy measures the classification accuracy of each individual category:
\begin{equation}
    \mathrm{Acc}_i = \frac{m_{ii}}{\sum_{j=1}^{C}m_{ij}},
\end{equation}
where $\mathrm{Acc}_i$ denotes the accuracy of the $i$-th class.

OA measures the proportion of correctly classified samples among all test samples:
\begin{equation}
    \mathrm{OA} = \frac{\sum_{i=1}^{C} m_{ii}}{N}.
\end{equation}

AA calculates the mean of class-wise accuracies and treats each class equally:
\begin{equation}
    \mathrm{AA} = \frac{1}{C}\sum_{i=1}^{C}\frac{m_{ii}}{\sum_{j=1}^{C}m_{ij}}.
\end{equation}

The Kappa coefficient evaluates the consistency between the predicted labels and the ground-truth labels while considering the agreement occurring by chance:
\begin{equation}
    \kappa = \frac{\mathrm{OA}-P_e}{1-P_e},
\end{equation}
where $P_e$ denotes the expected agreement by chance:
\begin{equation}
    P_e = \frac{1}{N^2}\sum_{i=1}^{C} \left(\sum_{j=1}^{C}m_{ij}\right) \left(\sum_{j=1}^{C}m_{ji}\right).
\end{equation}

In addition to the classification metrics, the \textbf{ Fisher Ratio} is used to
quantify the discriminability of the learned feature representations by
comparing inter-class separation with intra-class dispersion. Let
$\{(\mathbf{z}_n,y_n)\}_{n=1}^{N}$ denote a set of feature
representations, where $\mathbf{z}_n\in\mathbb{R}^{d}$ is the feature
vector of the $n$-th sample and $y_n\in\{1,\ldots,C\}$ is its class
label. The centroid of class $c$ is defined as
\begin{equation}
    \boldsymbol{\mu}_c
    =
    \frac{1}{N_c}
    \sum_{n:y_n=c}\mathbf{z}_n,
\end{equation}
where $N_c$ denotes the number of samples belonging to class $c$.

The within-class scatter is calculated as
\begin{equation}
    S_{\mathrm{W}}
    =
    \frac{1}{N}
    \sum_{n=1}^{N}
    \left\|
        \mathbf{z}_n-\boldsymbol{\mu}_{y_n}
    \right\|_2^2,
\end{equation}
where $\boldsymbol{\mu}_{y_n}$ is the centroid of the class to which
$\mathbf{z}_n$ belongs. A smaller $S_{\mathrm{W}}$ indicates that
samples from the same class form more compact clusters.

The between-class scatter is computed as the average squared distance
between all pairs of class centroids:
\begin{equation}
    S_{\mathrm{B}}
    =
    \frac{2}{C(C-1)}
    \sum_{c=1}^{C-1}
    \sum_{c'=c+1}^{C}
    \left\|
        \boldsymbol{\mu}_c-\boldsymbol{\mu}_{c'}
    \right\|_2^2.
\end{equation}
A larger $S_{\mathrm{B}}$ indicates stronger separation between
different classes.

\begin{figure}[!htbp]
    \centering
    
    \subfloat[HSI]{
        \includegraphics[width=0.85\linewidth]{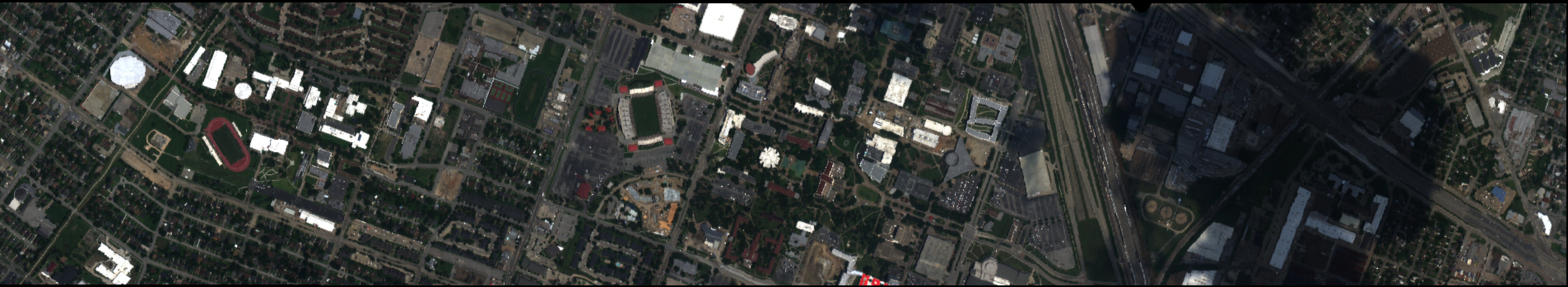}
        \label{fig:houston_hsi}
    }\par\smallskip
    
    \subfloat[LiDAR]{
        \includegraphics[width=0.85\linewidth]{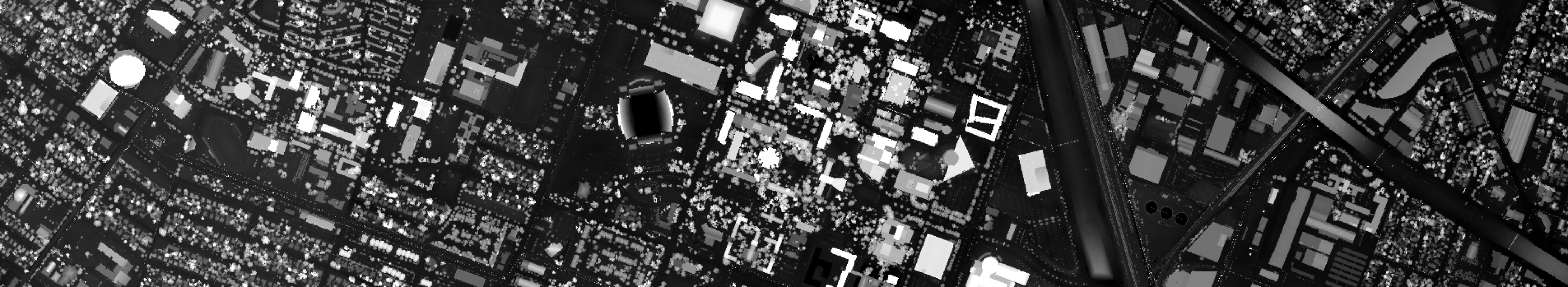}
        \label{fig:houston_lidar}
    }\par\smallskip
    
    \subfloat[Ground truth]{
        \includegraphics[width=0.85\linewidth]{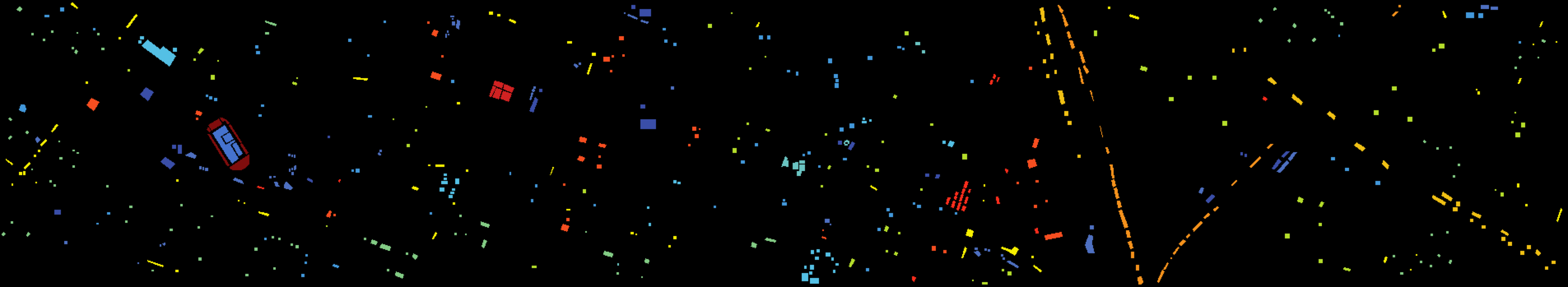}
        \label{fig:houston_gt}
    }
    
    \caption{Visualization of the Houston 2013 dataset. (a) Pseudo-color HSI image. (b) LiDAR map. (c) Ground-truth land-cover map.}
    \label{fig:houston_dataset}
\end{figure}

\begin{figure}[!htbp]
    \centering

    \subfloat[HSI]{
        \includegraphics[width=0.29\linewidth]{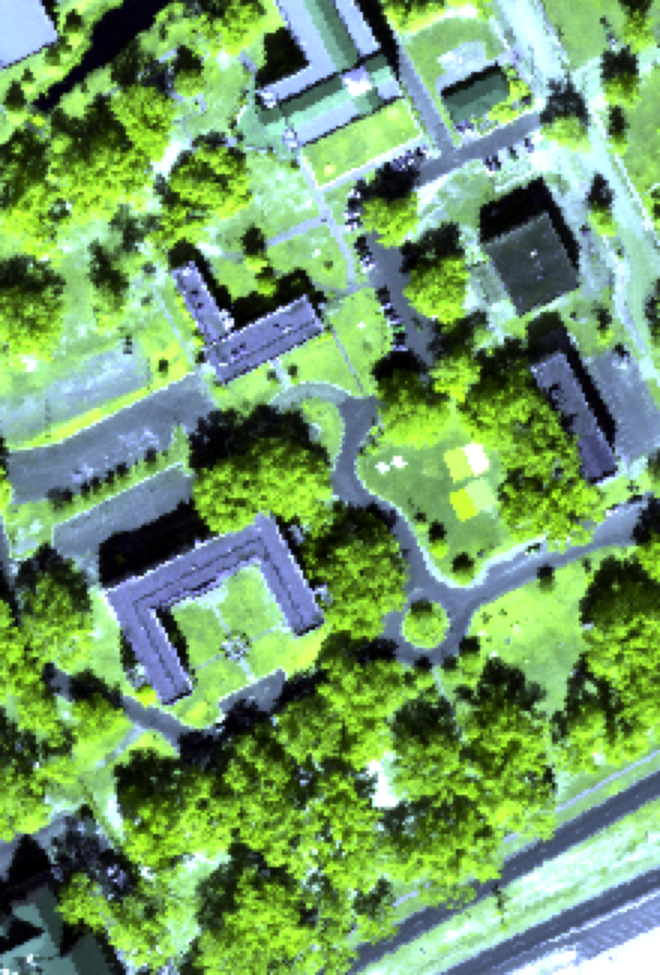}
        \label{fig:muufl_hsi}
    }\hfill
    \subfloat[LiDAR]{
        \includegraphics[width=0.29\linewidth]{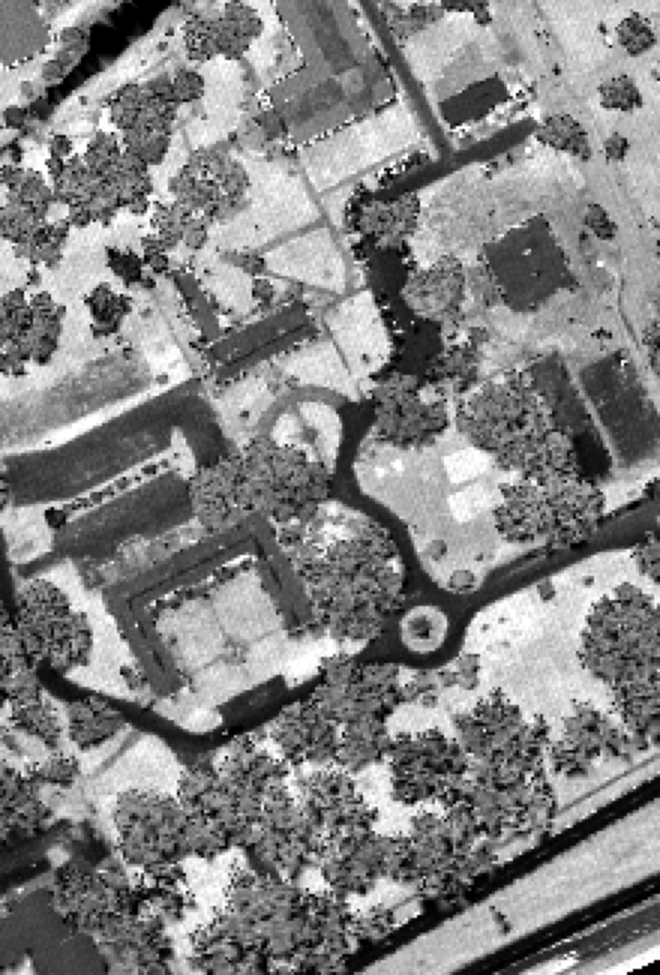}
        \label{fig:muufl_lidar}
    }\hfill
    \subfloat[Ground truth]{
        \includegraphics[width=0.29\linewidth]{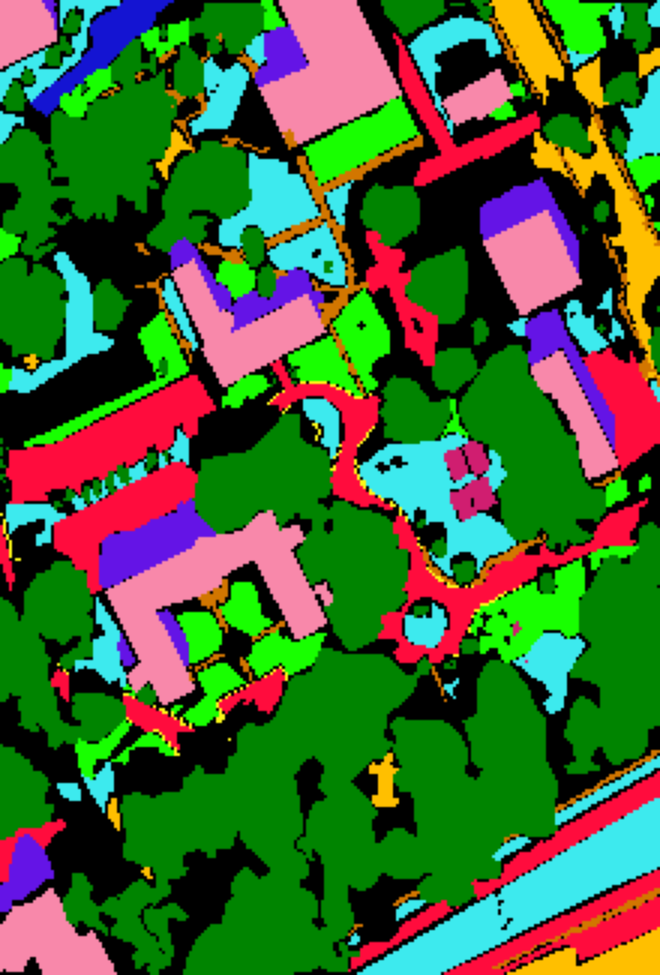}
        \label{fig:muufl_gt}
    }

    \caption{Visualization of the MUUFL dataset. (a) Pseudo-color HSI image. (b) LiDAR map. (c) Ground-truth land-cover map.}
    \label{fig:muufl_dataset}
\end{figure}


Based on the above quantities, the Fisher Ratio is defined as
\begin{equation}
    \mathrm{FR}
    =
    \frac{S_{\mathrm{B}}}
    {S_{\mathrm{W}}}.
\end{equation}
A larger Fisher Ratio indicates more compact
intra-class distributions and stronger inter-class separability. In
our experiments, the Fisher Ratio is calculated in the original
128-dimensional feature space rather than in the two-dimensional
visualization space.

In summary, class-wise accuracy reflects the recognition performance of each specific land-cover category, OA measures the overall correctness over all test samples, AA emphasizes balanced classification performance across categories, and $\kappa$ evaluates the reliability of prediction agreement after excluding random consistency. The Fisher Ratio further evaluates the discriminability of the learned feature space in terms of inter-class separation and intra-class compactness.

\section{Datasets}
\label{sec:datasets}

\textbf{Dataset.} To evaluate the effectiveness of the proposed method, comparison experiments are conducted on four widely used HSI-LiDAR benchmark datasets, including Houston 2013, MUUFL, Augsburg, and Trento.

\begin{figure}[!htbp]
    \centering

    \subfloat[HSI]{
        \includegraphics[width=0.85\linewidth]{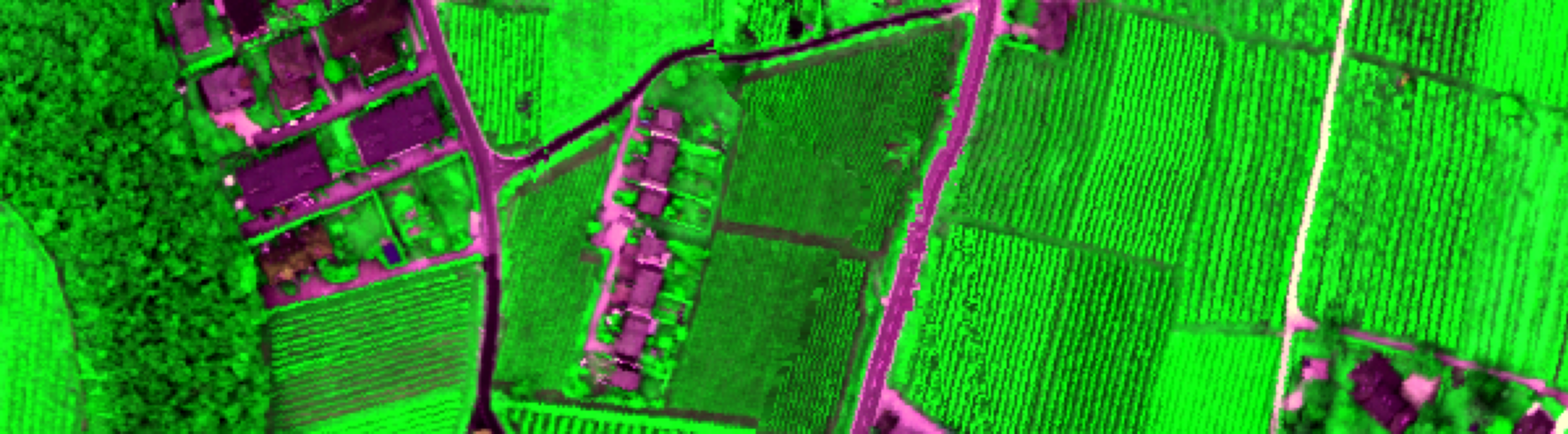}
        \label{fig:trento_hsi}
    }\par\smallskip

    \subfloat[LiDAR]{
        \includegraphics[width=0.85\linewidth]{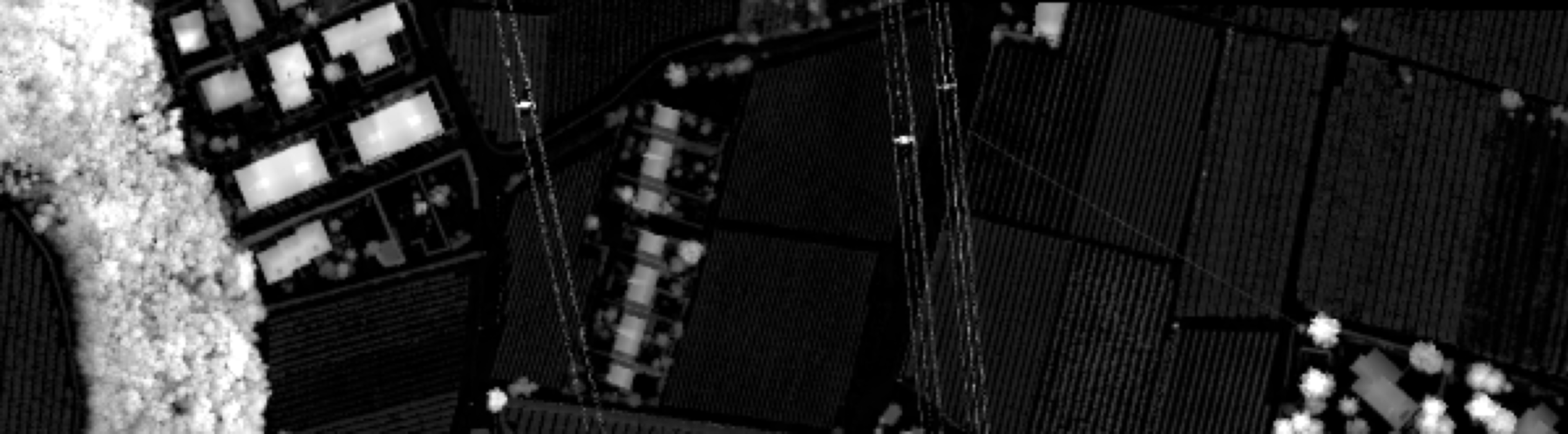}
        \label{fig:trento_lidar}
    }\par\smallskip

    \subfloat[Ground truth]{
        \includegraphics[width=0.85\linewidth]{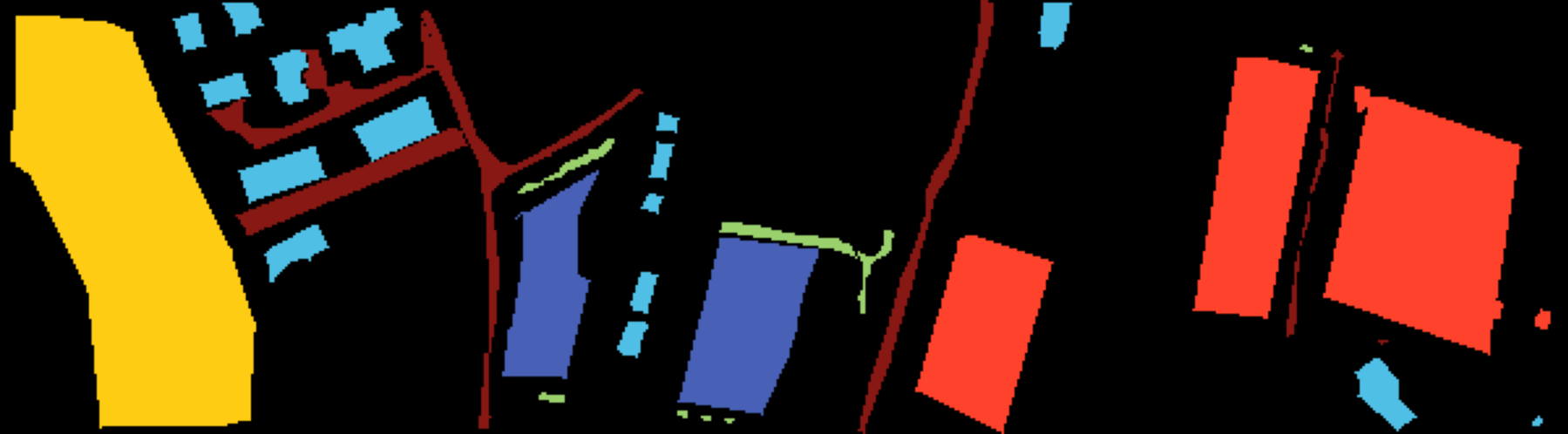}
        \label{fig:trento_gt}
    }

    \caption{Visualization of the Trento dataset. (a) Pseudo-color HSI image. (b) LiDAR map. (c) Ground-truth land-cover map.}
    \label{fig:trento_dataset}
\end{figure}

\begin{figure}[!htbp]
    \centering

    \subfloat[HSI]{
        \includegraphics[width=0.29\linewidth]{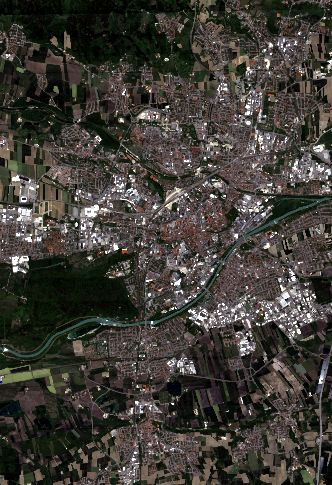}
    }\hfill
    \subfloat[LiDAR]{
        \includegraphics[width=0.29\linewidth]{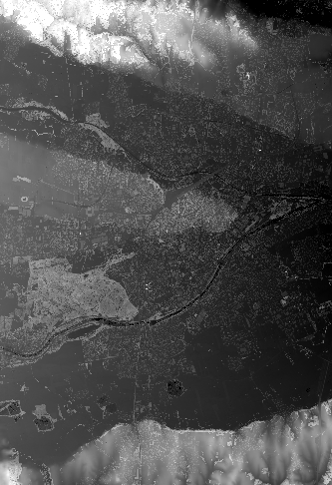}
    }\hfill
    \subfloat[Ground truth]{
        \includegraphics[width=0.29\linewidth]{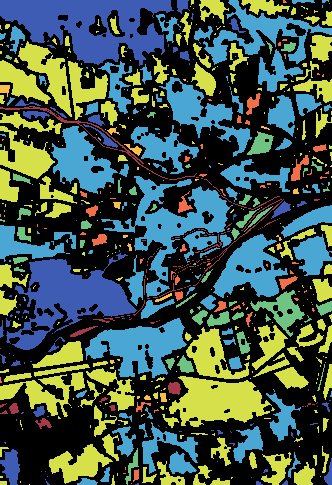}
    }

    \caption{Visualization of the Augsburg dataset. (a) Pseudo-color HSI image. (b) LiDAR map. (c) Ground-truth land-cover map.}
    \label{fig:augsburg_dataset}
\end{figure}

\begin{enumerate}
    \item \textbf{Houston 2013.}
    The Houston dataset was acquired over the University of Houston campus and nearby urban areas. It contains a Compact Airborne Spectrographic Imager (CASI) hyperspectral image and a co-registered LiDAR-derived Digital Surface Model (DSM) with a spatial resolution of 2.5 m. The HSI has 144 bands covering 0.38--1.05 $\mu$m and a spatial size of 349 $\times$ 1905 pixels. This dataset provides 15,029 labeled samples from 15 urban land-cover classes. The visualization of this dataset is shown in Fig.~\ref{fig:houston_dataset}.

    \item \textbf{MUUFL.}
    The MUUFL Gulfport dataset was collected over the Gulf Park campus of the University of Southern Mississippi, USA. It consists of co-registered hyperspectral and LiDAR data, where the HSI has a size of 325 $\times$ 220 pixels and 64 valid spectral bands after removing noisy bands. The dataset contains 53,687 labeled samples from 11 land-cover classes, including vegetation, roads, buildings, water, and other urban materials. The pseudo-color HSI, LiDAR image, and ground-truth map are shown in Fig.~\ref{fig:muufl_dataset}.

    \item \textbf{Trento.} 
    The Trento dataset was acquired in a rural area of southern Trento, Italy. It includes an Airborne Imaging Spectrometer for Applications (AISA) Eagle hyperspectral image and a LiDAR-derived DSM, both with a spatial size of 166 $\times$ 600 pixels and a spatial resolution of 1 m. The HSI contains 63 bands covering 0.42--0.99 $\mu$m. This dataset provides 30,214 labeled samples from six agricultural and rural land-cover classes. The pseudo-color HSI and ground-truth map are shown in Fig.~\ref{fig:trento_dataset}.

    \item \textbf{Augsburg.} The Augsburg dataset was acquired over the city of Augsburg, Germany, and is a multimodal remote sensing dataset consisting of co-registered HSI, LiDAR data, and synthetic aperture radar (SAR) data. The hyperspectral image was captured by the HySpex sensor, containing 180 spectral bands covering the wavelength range from 0.4 to 2.5 $\mu$m. The dataset has a spatial resolution of 30 m and a spatial size of 332 $\times$ 485 pixels. The LiDAR data is provided in the form of a DSM, and the SAR data is acquired from Sentinel-1, offering complementary structural and backscattering information. The dataset contains 7 land-cover classes. Figure~\ref{fig:augsburg_dataset} presents the pseudo-color HSI, LiDAR image, and corresponding ground-truth map.
\end{enumerate}






%

The class names and sample distributions are reported in Table \ref{tab:dataset_info}. 

\definecolor{h_c1}{RGB}{58, 78, 168}     \definecolor{m_c1}{RGB}{0, 132, 0}       \definecolor{t_c1}{RGB}{72, 96, 181}
\definecolor{h_c1}{RGB}{58, 78, 168}     \definecolor{m_c1}{RGB}{0, 132, 0}       \definecolor{t_c1}{RGB}{72, 96, 181}     \definecolor{a_c1}{RGB}{63, 92, 181}
\definecolor{h_c2}{RGB}{78, 112, 193}    \definecolor{m_c2}{RGB}{24, 255, 0}      \definecolor{t_c2}{RGB}{80, 191, 229}    \definecolor{a_c2}{RGB}{74, 166, 210}
\definecolor{h_c3}{RGB}{69, 115, 206}    \definecolor{m_c3}{RGB}{61, 234, 238}    \definecolor{t_c3}{RGB}{154, 209, 108}   \definecolor{a_c3}{RGB}{112, 196, 131}
\definecolor{h_c4}{RGB}{66, 152, 219}    \definecolor{m_c4}{RGB}{255, 191, 0}     \definecolor{t_c4}{RGB}{255, 204, 20}    \definecolor{a_c4}{RGB}{214, 225, 74}
\definecolor{h_c5}{RGB}{84, 192, 229}    \definecolor{m_c5}{RGB}{255, 12, 61}     \definecolor{t_c5}{RGB}{255, 66, 43}     \definecolor{a_c5}{RGB}{247, 191, 70}
\definecolor{h_c6}{RGB}{106, 196, 194}   \definecolor{m_c6}{RGB}{20, 20, 210}     \definecolor{t_c6}{RGB}{136, 24, 20}     \definecolor{a_c6}{RGB}{240, 110, 72}
\definecolor{h_c7}{RGB}{131, 204, 133}   \definecolor{m_c7}{RGB}{100, 20, 230}                                        \definecolor{a_c7}{RGB}{166, 58, 72}
\definecolor{h_c8}{RGB}{181, 222, 43}    \definecolor{m_c8}{RGB}{248, 136, 170}
\definecolor{h_c9}{RGB}{247, 240, 0}     \definecolor{m_c9}{RGB}{210, 118, 0}
\definecolor{h_c10}{RGB}{241, 193, 20}   \definecolor{m_c10}{RGB}{251, 247, 23}
\definecolor{h_c11}{RGB}{245, 146, 28}   \definecolor{m_c11}{RGB}{208, 30, 112}
\definecolor{h_c12}{RGB}{247, 78, 32}
\definecolor{h_c13}{RGB}{252, 45, 28}
\definecolor{h_c14}{RGB}{209, 34, 34}
\definecolor{h_c15}{RGB}{128, 13, 13}

\begin{table*}[htbp]
\centering
\setlength{\tabcolsep}{2.5pt}
\resizebox{\linewidth}{!}{
\begin{tabular}{c | c l c c c | c l c c c | c l c c c | c l c c c}
\hline \hline
\multirow{2}{*}{No.} & \multicolumn{5}{c|}{MUUFL} & \multicolumn{5}{c|}{Houston 2013} & \multicolumn{5}{c|}{Augsburg} & \multicolumn{5}{c}{Trento} \\ \cline{2-21}
 & Color & Class name & Train & Val. & Test & Color & Class name & Train & Val. & Test & Color & Class name & Train & Val. & Test & Color & Class name & Train & Val. & Test \\
\hline
C1  & \colorbox{m_c1}{\rule{0pt}{5pt}\rule{5pt}{0pt}}  & Trees                 & 20 & 10 & 23216 & \colorbox{h_c1}{\rule{0pt}{5pt}\rule{5pt}{0pt}}  & Healthy grass   & 20 & 10 & 1221  & \colorbox{a_c1}{\rule{0pt}{5pt}\rule{5pt}{0pt}}  & Forest           & 20 & 10 & 13477 & \colorbox{t_c1}{\rule{0pt}{5pt}\rule{5pt}{0pt}}  & Apple trees & 20 & 10 & 4004  \\
C2  & \colorbox{m_c2}{\rule{0pt}{5pt}\rule{5pt}{0pt}}  & Mostly grass          & 20 & 10 & 4240  & \colorbox{h_c2}{\rule{0pt}{5pt}\rule{5pt}{0pt}}  & Stressed grass  & 20 & 10 & 1224  & \colorbox{a_c2}{\rule{0pt}{5pt}\rule{5pt}{0pt}}  & Residential area & 20 & 10 & 30299 & \colorbox{t_c2}{\rule{0pt}{5pt}\rule{5pt}{0pt}}  & Buildings   & 20 & 10 & 2873  \\
C3  & \colorbox{m_c3}{\rule{0pt}{5pt}\rule{5pt}{0pt}}  & Mixed ground surface & 20 & 10 & 6852  & \colorbox{h_c3}{\rule{0pt}{5pt}\rule{5pt}{0pt}}  & Synthetic grass & 20 & 10 & 667   & \colorbox{a_c3}{\rule{0pt}{5pt}\rule{5pt}{0pt}}  & Industrial area  & 20 & 10 & 3821  & \colorbox{t_c3}{\rule{0pt}{5pt}\rule{5pt}{0pt}}  & Ground      & 20 & 10 & 449   \\
C4  & \colorbox{m_c4}{\rule{0pt}{5pt}\rule{5pt}{0pt}}  & Dirt and sand         & 20 & 10 & 1796  & \colorbox{h_c4}{\rule{0pt}{5pt}\rule{5pt}{0pt}}  & Trees           & 20 & 10 & 1214  & \colorbox{a_c4}{\rule{0pt}{5pt}\rule{5pt}{0pt}}  & Low plants       & 20 & 10 & 26827 & \colorbox{t_c4}{\rule{0pt}{5pt}\rule{5pt}{0pt}}  & Woods        & 20 & 10 & 9093  \\
C5  & \colorbox{m_c5}{\rule{0pt}{5pt}\rule{5pt}{0pt}}  & Road                  & 20 & 10 & 6657  & \colorbox{h_c5}{\rule{0pt}{5pt}\rule{5pt}{0pt}}  & Soil            & 20 & 10 & 1212  & \colorbox{a_c5}{\rule{0pt}{5pt}\rule{5pt}{0pt}}  & Allotment        & 20 & 10 & 545   & \colorbox{t_c5}{\rule{0pt}{5pt}\rule{5pt}{0pt}}  & Vineyard    & 20 & 10 & 10471 \\
C6  & \colorbox{m_c6}{\rule{0pt}{5pt}\rule{5pt}{0pt}}  & Water                 & 20 & 10 & 436   & \colorbox{h_c6}{\rule{0pt}{5pt}\rule{5pt}{0pt}}  & Water           & 20 & 10 & 295   & \colorbox{a_c6}{\rule{0pt}{5pt}\rule{5pt}{0pt}}  & Commercial area  & 20 & 10 & 1615  & \colorbox{t_c6}{\rule{0pt}{5pt}\rule{5pt}{0pt}}  & Roads        & 20 & 10 & 3144  \\
C7  & \colorbox{m_c7}{\rule{0pt}{5pt}\rule{5pt}{0pt}}  & Buildings shadow      & 20 & 10 & 2203  & \colorbox{h_c7}{\rule{0pt}{5pt}\rule{5pt}{0pt}}  & Residential     & 20 & 10 & 1238  & \colorbox{a_c7}{\rule{0pt}{5pt}\rule{5pt}{0pt}}  & Water            & 20 & 10 & 1500  &  &               &    &    &       \\
C8  & \colorbox{m_c8}{\rule{0pt}{5pt}\rule{5pt}{0pt}}  & Buildings            & 20 & 10 & 6210  & \colorbox{h_c8}{\rule{0pt}{5pt}\rule{5pt}{0pt}}  & Commercial      & 20 & 10 & 1214  &  &                  &    &    &       &  &               &    &    &       \\
C9  & \colorbox{m_c9}{\rule{0pt}{5pt}\rule{5pt}{0pt}}  & Sidewalk             & 20 & 10 & 1355  & \colorbox{h_c9}{\rule{0pt}{5pt}\rule{5pt}{0pt}}  & Road            & 20 & 10 & 1222  &  &                  &    &    &       &  &               &    &    &       \\
C10 & \colorbox{m_c10}{\rule{0pt}{5pt}\rule{5pt}{0pt}} & Yellow curb          & 20 & 10 & 153   & \colorbox{h_c10}{\rule{0pt}{5pt}\rule{5pt}{0pt}} & Highway         & 20 & 10 & 1197  &  &                  &    &    &       &  &               &    &    &       \\
C11 & \colorbox{m_c11}{\rule{0pt}{5pt}\rule{5pt}{0pt}} & Cloth panels         & 20 & 10 & 239   & \colorbox{h_c11}{\rule{0pt}{5pt}\rule{5pt}{0pt}} & Railway         & 20 & 10 & 1205  &  &                  &    &    &       &  &               &    &    &       \\
C12 &  &                       &    &    &       & \colorbox{h_c12}{\rule{0pt}{5pt}\rule{5pt}{0pt}} & Parking lot 1   & 20 & 10 & 1203  &  &                  &    &    &       &  &               &    &    &       \\
C13 &  &                       &    &    &       & \colorbox{h_c13}{\rule{0pt}{5pt}\rule{5pt}{0pt}} & Parking lot 2   & 20 & 10 & 439   &  &                  &    &    &       &  &               &    &    &       \\
C14 &  &                       &    &    &       & \colorbox{h_c14}{\rule{0pt}{5pt}\rule{5pt}{0pt}} & Tennis court    & 20 & 10 & 398   &  &                  &    &    &       &  &               &    &    &       \\
C15 &  &                       &    &    &       & \colorbox{h_c15}{\rule{0pt}{5pt}\rule{5pt}{0pt}} & Running track   & 20 & 10 & 630   &  &                  &    &    &       &  &               &    &    &       \\
\hline
-   &  & Total                 & 220 & 110 & 53357 &  & Total            & 300 & 150 & 14579 &  & Total            & 140 & 70 & 78084 &  & Total        & 120 & 60 & 30034 \\
\hline \hline
\end{tabular}
}
\caption{Class information and dataset partition for four HSI-LiDAR datasets, MUUFL, Houston 2013, Augsburg, and Trento. For each class, the table lists the color, class name, and the number of samples in the training, validation, and test sets.}
\label{tab:dataset_info}
\end{table*}

\begin{table*}[t]
\centering
\small
\setlength{\tabcolsep}{4.0pt}
\renewcommand{\arraystretch}{1.18}

\begin{tabular}{@{}lcccp{0.49\textwidth}@{}}
\toprule
Setting
& OA (\%)
& AA (\%)
& $\kappa \times 100$
& Experimental Description \\
\midrule

Ours (Clean)
& 86.07\std{0.58}
& 87.58\std{1.03}
& 82.01\std{0.74}
& Clean HSI and LiDAR inputs. \\

HSI Radiometric Drift
& 76.18\std{1.24}
& 79.09\std{2.02}
& 70.13\std{1.53}
& Apply band-wise HSI radiometric drift with gain sampled from $\mathcal{U}(0.50,1.50)$ and bias from $\mathcal{U}(-0.30,0.30)$. \\

HSI Band Dropout
& 74.72\std{3.90}
& 73.43\std{3.79}
& 68.23\std{4.15}
& Randomly mask 20\% of HSI bands for the entire test image; masked bands are set to zero. \\

HSI Spatial Occlusion
& 83.32\std{0.83}
& 85.19\std{1.06}
& 78.53\std{1.05}
& Randomly mask two non-overlapping $40\times40$ regions in the full-scene HSI input across all spectral bands. \\

LiDAR Noise
& 85.14\std{0.78}
& 87.46\std{1.02}
& 82.07\std{1.00}
& Add zero-mean Gaussian noise $\mathcal{N}(0,0.30^2)$ to the normalized LiDAR input. \\

LiDAR Spatial Dropout
& 85.50\std{0.58}
& 87.26\std{1.08}
& 81.29\std{0.76}
& Randomly mask two non-overlapping $40\times40$ regions in the full-scene LiDAR input; masked values are set to zero. \\

Joint Corruption
& 71.32\std{4.37}
& 77.50\std{1.59}
& 64.67\std{4.62}
& Combine the HSI radiometric drift with two $40\times40$ LiDAR spatial dropout regions. \\

\bottomrule
\end{tabular}
\caption{Robustness analysis of the proposed HSI--LiDAR classifier on the MUUFL dataset under test-time modality-specific corruptions. All models are trained and selected using clean data only and evaluated without test-time
augmentation. Results are reported as the mean $\pm$ standard deviation over five independent runs.}
\label{tab:robustness}
\end{table*}


\begin{table*}[t]
    \centering
    \small
    \setlength{\tabcolsep}{5pt}
    \renewcommand{\arraystretch}{1.12}

    \begin{tabular}{@{}l l c c c r r@{}}
        \toprule

        Method
        & Solver
        & OA (\%)
        & AA (\%)
        & $\kappa \times 100$
        & FLOPs (M)
        & Steps \\

        \midrule

        DiffCLIP
        & --
        & 81.720\std{2.770}
        & 82.650\std{0.950}
        & 76.720\std{3.180}
        & 642.100
        & 50 \\

        S3Diffuser
        & --
        & 81.290\std{1.500}
        & 80.760\std{0.910}
        & 75.970\std{1.770}
        & 44.610
        & 50 \\

        \midrule

        Ours
        & Euler
        & 85.803\std{0.751}
        & 87.565\std{0.960}
        & 81.669\std{0.970}
        & 12.982
        & 1 \\

        Ours
        & Euler
        & 85.818\std{0.731}
        & 87.570\std{0.952}
        & 81.687\std{0.947}
        & 13.262
        & 3 \\

        Ours
        & Euler
        & 85.819\std{0.725}
        & 87.570\std{0.953}
        & 81.689\std{0.941}
        & 13.543
        & 5 \\

        Ours
        & Euler
        & 85.820\std{0.718}
        & 87.552\std{0.965}
        & 81.689\std{0.933}
        & 14.243
        & 10 \\

        \midrule

        Ours
        & Midpoint RK2
        & 85.822\std{0.715}
        & 87.553\std{0.963}
        & 81.691\std{0.929}
        & 13.122
        & 1 \\

        Ours
        & Midpoint RK2
        & 85.822\std{0.713}
        & 87.554\std{0.964}
        & 81.691\std{0.926}
        & 13.683
        & 3 \\

        Ours
        & Midpoint RK2
        & 85.822\std{0.713}
        & 87.554\std{0.964}
        & 81.691\std{0.926}
        & 14.243
        & 5 \\

        Ours
        & Midpoint RK2
        & 85.822\std{0.712}
        & 87.554\std{0.964}
        & 81.691\std{0.925}
        & 15.643
        & 10 \\

        \midrule

        Ours
        & Heun RK2
        & 85.818\std{0.708}
        & 87.558\std{0.963}
        & 81.686\std{0.920}
        & 13.122
        & 1 \\

        Ours
        & Heun RK2
        & 85.822\std{0.710}
        & 87.555\std{0.963}
        & 81.691\std{0.923}
        & 13.683
        & 3 \\

        Ours
        & Heun RK2
        & 85.822\std{0.711}
        & 87.555\std{0.964}
        & 81.691\std{0.924}
        & 14.243
        & 5 \\

        Ours
        & Heun RK2
        & 85.822\std{0.712}
        & 87.556\std{0.965}
        & 81.692\std{0.926}
        & 15.643
        & 10 \\

        \midrule

        Ours
        & RK4
        & 85.821\std{0.713}
        & 87.554\std{0.964}
        & 81.691\std{0.926}
        & 13.403
        & 1 \\

        Ours
        & RK4
        & 85.822\std{0.712}
        & 87.555\std{0.963}
        & 81.691\std{0.926}
        & 14.523
        & 3 \\

        Ours
        & RK4
        & 85.822\std{0.712}
        & 87.555\std{0.963}
        & 81.691\std{0.926}
        & 15.643
        & 5 \\

        Ours
        & RK4
        & 85.822\std{0.712}
        & 87.555\std{0.963}
        & 81.691\std{0.926}
        & 18.444
        & 10 \\

        \bottomrule
    \end{tabular}
    \caption{Effect of ODE solvers and the number of flow steps on the MUUFL dataset.}
    \label{tab:step_effect}
\end{table*}

\section{Robustness Experiments}
\label{sec:robustness}

\begin{figure*}[!t]
    \centering

    \begin{minipage}{0.9\textwidth}
        \centering

        \newcommand{\robustfigwidth}{0.235\linewidth}

        \subfloat[Ground truth]{%
            \includegraphics[width=\robustfigwidth]
            {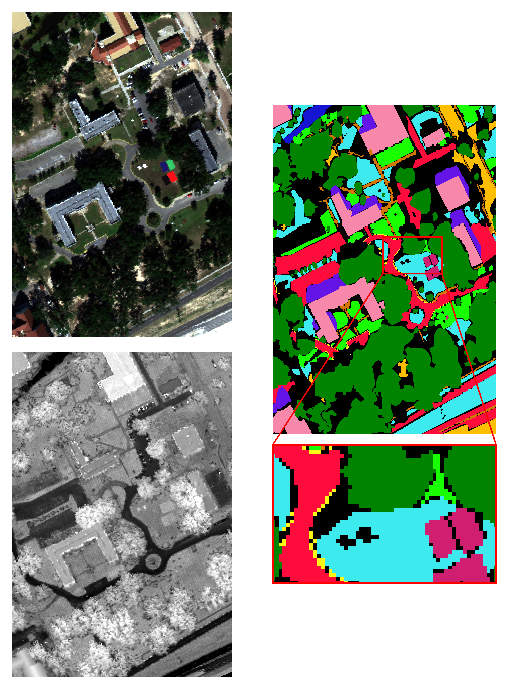}
            \label{fig:robustness_gt}
        }%
        \hfill
        \subfloat[Clean]{%
            \includegraphics[width=\robustfigwidth]
            {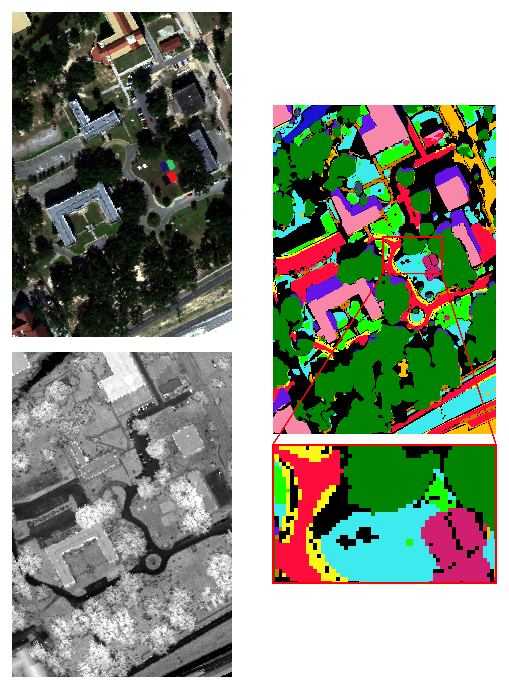}
            \label{fig:robustness_clean}
        }%
        \hfill
        \subfloat[HSI radiometric drift]{%
            \includegraphics[width=\robustfigwidth]
            {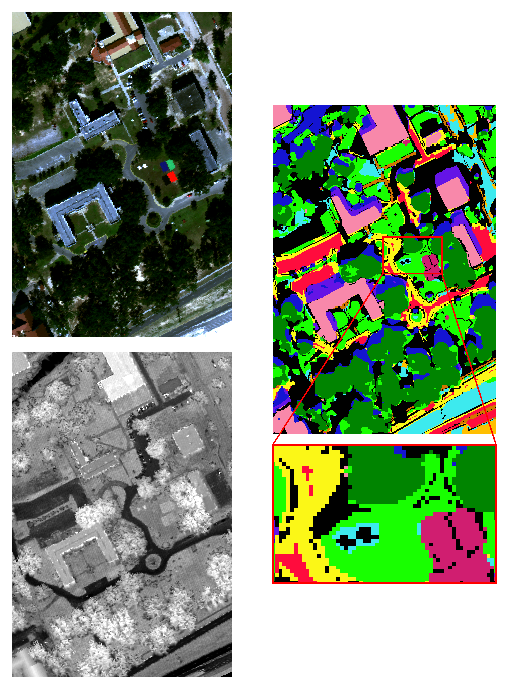}
            \label{fig:robustness_radiometric}
        }%
        \hfill
        \subfloat[HSI band dropout]{%
            \includegraphics[width=\robustfigwidth]
            {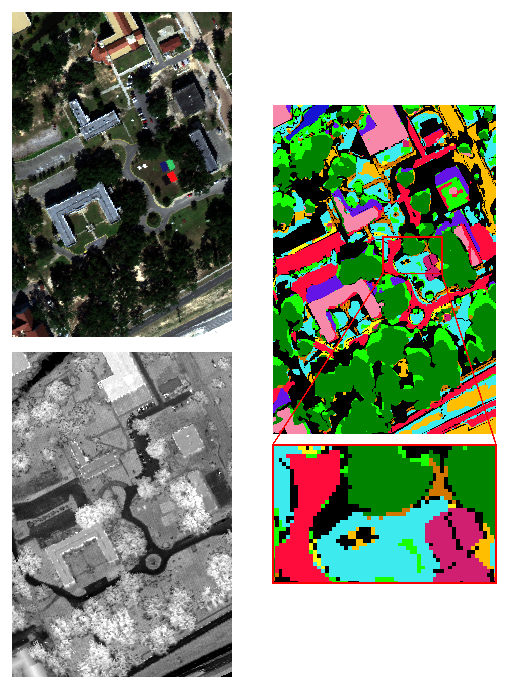}
            \label{fig:robustness_band_dropout}
        }

        \par\vspace{0.8em}

        \subfloat[HSI spatial occlusion]{%
            \includegraphics[width=\robustfigwidth]
            {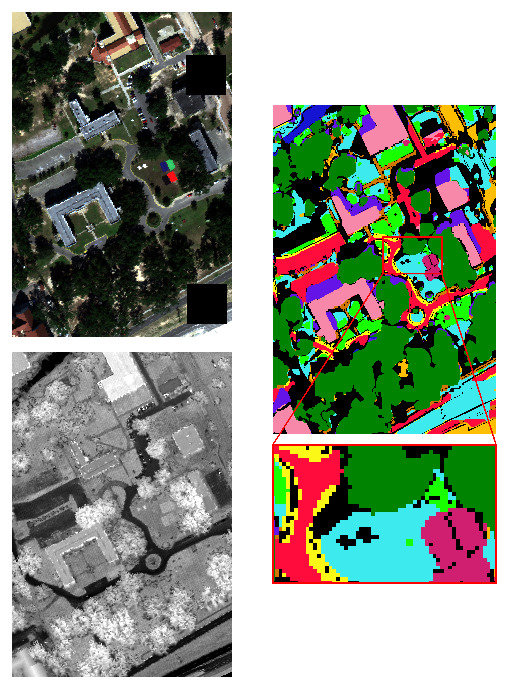}
            \label{fig:robustness_hsi_occlusion}
        }%
        \hfill
        \subfloat[LiDAR noise]{%
            \includegraphics[width=\robustfigwidth]
            {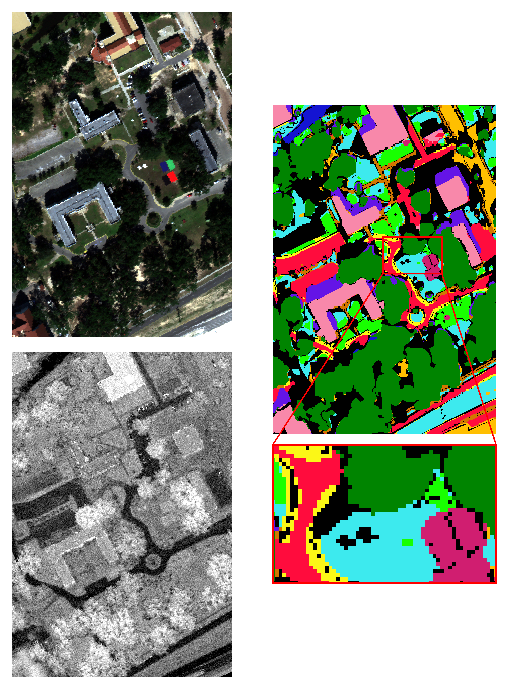}
            \label{fig:robustness_lidar_noise}
        }%
        \hfill
        \subfloat[LiDAR spatial dropout]{%
            \includegraphics[width=\robustfigwidth]
            {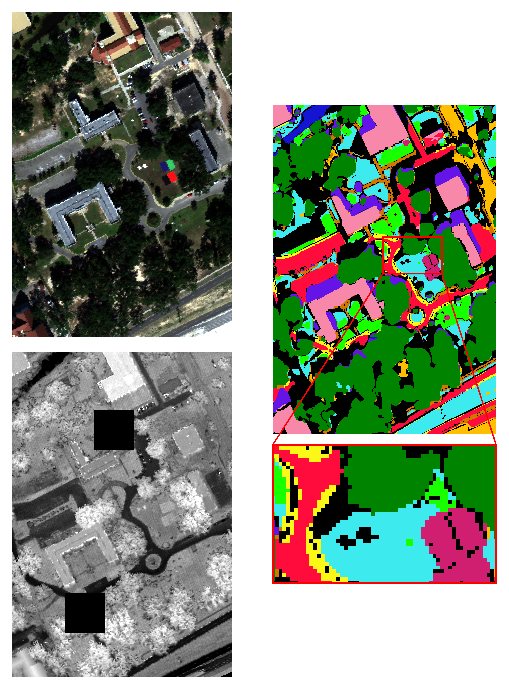}
            \label{fig:robustness_lidar_dropout}
        }%
        \hfill
        \subfloat[Joint corruption]{%
            \includegraphics[width=\robustfigwidth]
            {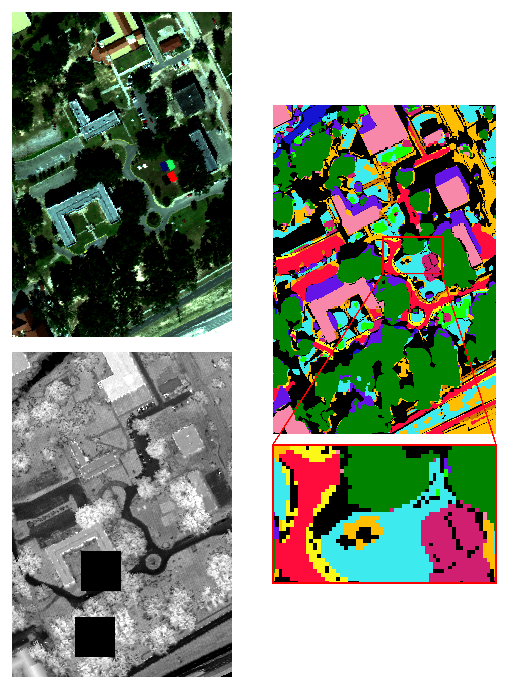}
            \label{fig:robustness_joint}
        }

    \end{minipage}

    \caption{Classification results under different modality corruption settings on the MUUFL dataset.}
    \label{fig:robustness_results}
\end{figure*}

Table~\ref{tab:robustness} reports the robustness of the proposed method under different modality-specific corruptions on the MUUFL dataset, while Fig.~\ref{fig:robustness_results} presents the corresponding classification maps. Under clean inputs, it achieves 86.07\% OA, 87.58\% AA, and 82.01\% Kappa. The model is particularly insensitive to LiDAR corruption: Gaussian noise and spatial dropout yield OAs of 85.14\% and 85.50\%, respectively. These limited changes indicate that moderate LiDAR intensity perturbations and localized elevation-data loss do not substantially disrupt the fused representation, since the intact HSI modality still provides sufficient spectral-spatial evidence. HSI spatial occlusion causes a larger but still moderate reduction, resulting in an OA of 83.32\%. This difference reveals an asymmetric dependence between the modalities: localized LiDAR information can be largely compensated for by HSI, whereas missing HSI regions are more difficult to recover using LiDAR alone.

More pronounced degradation occurs when the HSI spectral content is directly corrupted. Radiometric drift reduces the OA to 76.18\%, because altering the band-wise intensity distributions weakens the consistency between corrupted samples and the spectral patterns learned from clean data. Randomly removing 20\% of the HSI bands further decreases the OA and AA to 74.72\% and 73.43\%, respectively. Unlike radiometric drift, band dropout completely eliminates part of the discriminative spectral evidence, leading to broader confusion among classes with similar spatial structures. The substantial decrease in AA indicates that the degradation affects multiple categories rather than only a few dominant classes. Moreover, the relatively large standard deviations under band dropout suggest that different spectral subsets contribute unequally to class discrimination. These results confirm that HSI provides the primary class-discriminative information, whereas LiDAR mainly contributes complementary structural cues and cannot fully replace missing or distorted spectral information.

Joint corruption, which combines HSI radiometric drift with localized LiDAR spatial dropout, produces the lowest OA and Kappa values of 71.32\% and 64.67\%, respectively. This result shows that multimodal robustness depends on the availability of at least one sufficiently reliable modality. When the HSI spectral distribution is distorted and LiDAR observations are simultaneously missing, the complementary relationship between the two modalities is weakened, limiting their ability to compensate for modality-specific errors. Notably, its AA remains higher than that under HSI band dropout, suggesting that joint corruption produces more spatially concentrated errors, whereas band removal causes broader class-wise confusion. The qualitative results are consistent with these findings: LiDAR corruption largely preserves major structures and boundaries, HSI spatial occlusion mainly introduces localized errors, and spectral degradation leads to more fragmented predictions and inter-class confusion. Joint corruption produces the most evident structural degradation. Overall, the proposed method is robust to moderate LiDAR perturbations and localized single-modality information loss, but remains more sensitive to HSI spectral degradation and simultaneous corruption of both modalities.

\section{More Ablation Studies}
\label{sec:ablation}






\paragraph{Impact of Step Count and ODE Solver.}

To evaluate the impacts of the number of sampling steps and different ODE solvers on the performance of our model, we conduct extensive experiments on the MUUFL dataset. The quantitative results are summarized in Table~\ref{tab:step_effect}. Note that DiffCLIP and S3Diffuser both follow their original default configurations, whereas we systematically evaluate the effects of various solvers. It can be observed that for the HSI-LiDAR joint classification task, the basic Euler solver experiences a noticeable performance degradation as the step count decreases. In contrast, more advanced ODE solvers exhibit much higher stability, maintaining robust accuracy even with fewer steps. However, increasing the complexity of the solver inevitably leads to higher computational costs (FLOPs). To strike an optimal balance between classification accuracy and computational efficiency, we select the Midpoint RK2 solver with $3$ sampling steps as our default configuration. Notably, reducing the step count to $1$ in practical applications introduces negligible performance drop, offering a highly efficient option.


\paragraph{Impact of Backbone Choices.} Our method is an architecture-agnostic framework. To verify the generalizability of our approach, Table \ref{tab:backbone_comparison} illustrates the impact of different backbone choices. Considering model capacity, we carefully control the parameter counts across variants to maintain a comparable level. As can be seen, our scheme achieves consistently favorable convergence across diverse backbones, including U-Net, ResNet, ViT, and Vision Mamba.

\begin{table}[t]
\centering
\footnotesize
\setlength{\tabcolsep}{1.5pt}
\renewcommand{\arraystretch}{1.15}
\begin{tabular}{@{}l c c c c c@{}}
\toprule
\multirow{2}{*}{Backbone} 
& \multicolumn{3}{c}{Metrics} 
& \multicolumn{2}{c}{Complexity} \\
\cmidrule(lr){2-4} 
\cmidrule(lr){5-6}
& OA (\%) & AA (\%) & $\kappa \times 100$ 
& \shortstack{Params\\(M)} & \shortstack{FLOPs\\(M)} \\
\midrule
U-Net 
& 84.08\std{0.65} & 85.96\std{0.78} & 79.51\std{0.71} 
& 1.160 & 14.67 \\

ResNet 
& 84.09\std{1.17} & \second{86.24\std{1.55}} & 79.52\std{1.48} 
& \second{0.562} & \best{9.710} \\

ViT 
& 84.23\std{1.10} & 85.94\std{1.63} & 79.68\std{1.41} 
& 1.040 & 27.76 \\

Mamba 
& \second{84.32\std{0.77}} & 85.58\std{1.32} & \second{79.80\std{0.98}} 
& 1.230 & 108.6 \\

\textbf{Ours} 
& \best{85.82\std{0.71}} & \best{87.55\std{0.97}} & \best{81.69\std{0.93}} 
& \best{0.474} & \second{13.68} \\
\bottomrule
\end{tabular}
\caption{Comparison of backbone architectures on MUUFL. The best value in each column is shown in bold and the second-best value is underlined.}
\label{tab:backbone_comparison}
\end{table}

\section{More Parameter Sensitivity Studies}
\label{sec:parameter}



\begin{figure}[!t]
    \centering
    \includegraphics[width=0.98\linewidth]{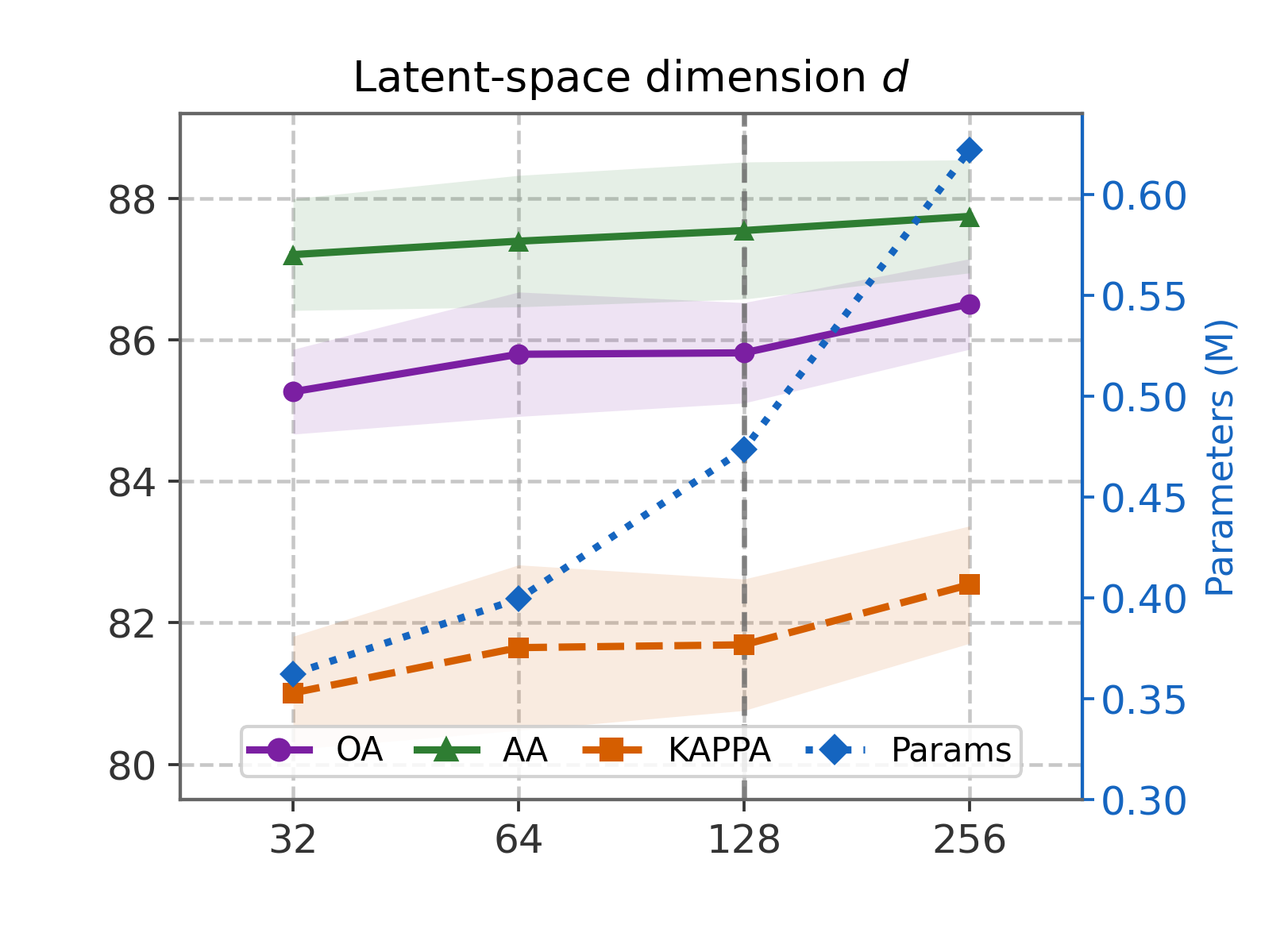}
    \caption{Sensitivity analysis of the latent-space dimension $d$ on the MUUFL dataset. The shaded areas denote the standard deviations across five independent runs, while the blue dotted curve represents the number of trainable parameters measured using the right vertical axis.}
    \label{fig:parameter_sensitivity}
\end{figure}

As shown in Fig.~\ref{fig:parameter_sensitivity}, the classification performance generally improves as the latent-space dimension $d$ increases, owing to the enhanced representation capacity. However, increasing $d$ from $128$ to $256$ yields only limited performance improvements while substantially increasing the number of trainable parameters. Therefore, considering the trade-off between classification performance and model complexity, we set the latent-space dimension to $d=128$.


\textbf{It should be noted that} in both the main manuscript and the supplementary materials, sensitivity analyses are conducted for individual parameters by varying one parameter at a time while keeping all other hyperparameters fixed. Subsequently, the optimal configuration—where all hyperparameters achieve their best-performing values—is adopted for both the ablation studies and comparative experiments.






\section{Complexity Analysis}
\label{sec:complexity}
In the main manuscript, we have provided quantitative complexity analyses regarding parameter counts, FLOPs, and inference time. Here, we present the theoretical time and space complexities of the proposed model.

For convenience, we use $N$ to denote the batch size, $H$ and $W$ to denote the spatial dimensions of each input patch, $C$ to denote the total number of HSI and LiDAR channels, and $D$ to denote the feature dimension. The numbers of classes, Sinkhorn iterations, and boundary sampling steps are fixed and are therefore treated as constants.

The time complexity is mainly determined by multimodal feature encoding and optimal-transport Flow Matching. The two modality encoders require approximately $ O(NHWCD)$ operations, while feature projection, fusion, and classification require $O(ND^2)$. Thus, the inference complexity is $O(NHWCD+ND^2)$. During training, the OT module constructs pairwise semantic samples and evaluates the velocity field, introducing an additional complexity of $O(N^2D^2)$. Therefore, the overall training complexity is approximately $O(NHWCD+N^2D^2)$.

The memory consumption mainly comes from the input patches, intermediate features, network parameters, and pairwise OT tensors. The inference space complexity is approximately $O(NHW(C+D)+D^2)$. During training, the pairwise semantic paths and OT matrices additionally require $O(N^2D)$ memory. Therefore, the overall training space complexity is $O(NHW(C+D)+N^2D+D^2)$, indicating that the OT-based training cost grows quadratically with the batch size.

\section{Additional Quantitative and Visual Results of Comparative Experiments}
\label{sec:additional_experiments}

\begin{table*}[t]
    \centering

    \footnotesize
    \setlength{\aboverulesep}{0pt}
    \setlength{\belowrulesep}{0pt}
    \setlength{\tabcolsep}{0.65mm}
    \renewcommand{\arraystretch}{1.35}

    \resizebox{\linewidth}{!}{%
    \begin{tabular}{c c c c c c c c c c c c}
        \toprule
        \multirow{2}{*}{Class} & \multicolumn{11}{c}{Methods} \\
        \cmidrule(lr){2-12}
        & \begin{tabular}[c]{@{}c@{}}FusAtNet\\CVPR20\end{tabular}
        & \begin{tabular}[c]{@{}c@{}}CouCNN\\TGRS20\end{tabular}
        & \begin{tabular}[c]{@{}c@{}}CCR-Net\\TGRS22\end{tabular}
        & \begin{tabular}[c]{@{}c@{}}CALC\\IF23\end{tabular}
        & \begin{tabular}[c]{@{}c@{}}CrossHL\\TGRS24\end{tabular}
        & \begin{tabular}[c]{@{}c@{}}DPMamba\\IJCAI25\end{tabular}
        & \begin{tabular}[c]{@{}c@{}}DiffCLIP\\AAAI25\end{tabular}
        & \begin{tabular}[c]{@{}c@{}}MSAF\\TIP26\end{tabular}
        & \begin{tabular}[c]{@{}c@{}}E-Mamba\\IF26\end{tabular}
        & \begin{tabular}[c]{@{}c@{}}S3Diffuser\\IF26\end{tabular}
        & Ours \\
        \midrule

        1  & 86.75\std{2.89} & 88.84\std{2.68} & 85.37\std{2.85} & \best{91.64\std{0.83}} & 88.04\std{3.03} & 87.21\std{3.26} & 83.61\std{5.69} & 84.87\std{2.75} & 89.29\std{1.50} & 87.97\std{2.97} & \second{89.98\std{1.67}} \\
        2  & 67.60\std{3.16} & 77.07\std{2.72} & 73.18\std{13.75} & 68.10\std{7.48} & \second{78.80\std{5.79}} & 72.05\std{4.01} & 71.60\std{4.73} & 72.40\std{2.85} & 78.62\std{6.16} & 66.83\std{5.06} & \best{79.02\std{6.56}} \\
        3  & 54.79\std{11.32} & 59.82\std{6.19} & 48.67\std{15.29} & 50.99\std{8.45} & 67.05\std{7.91} & 55.66\std{8.60} & \best{71.87\std{2.08}} & 62.34\std{7.40} & 59.75\std{3.11} & 64.52\std{3.03} & \second{70.57\std{6.64}} \\
        4  & 73.76\std{11.04} & 81.10\std{4.51} & 80.73\std{4.97} & \second{93.94\std{3.44}} & 84.52\std{4.75} & 86.21\std{6.82} & 89.04\std{7.35} & 77.96\std{6.44} & 80.91\std{7.18} & 85.53\std{4.76} & \best{94.12\std{2.31}} \\
        5  & 77.84\std{6.54} & 84.22\std{1.48} & 84.06\std{3.18} & 74.46\std{8.44} & 83.16\std{2.14} & 76.68\std{10.70} & 84.22\std{6.49} & 77.91\std{4.69} & \second{85.16\std{1.96}} & 78.86\std{2.34} & \best{85.65\std{2.40}} \\
        6  & 92.71\std{4.74} & 99.91\std{0.11} & 98.94\std{1.33} & \best{100.00\std{0.00}} & 99.77\std{0.25} & 97.61\std{3.41} & 98.90\std{1.42} & \second{99.95\std{0.09}} & 99.40\std{0.98} & 99.68\std{0.53} & 99.91\std{0.13} \\
        7  & 80.60\std{4.08} & 81.86\std{2.93} & 83.93\std{5.82} & 86.09\std{4.05} & 83.53\std{6.88} & 80.36\std{4.33} & 82.22\std{3.15} & 87.14\std{4.01} & 81.12\std{6.42} & \second{87.37\std{4.17}} & \best{90.93\std{3.12}} \\
        8  & 81.52\std{6.27} & 91.41\std{1.65} & 91.69\std{1.78} & \best{93.76\std{2.10}} & 90.72\std{2.14} & \second{92.61\std{2.06}} & 90.10\std{3.58} & 89.06\std{2.85} & 92.42\std{1.99} & 87.17\std{1.46} & 91.88\std{5.10} \\
        9  & 47.23\std{7.37} & 57.48\std{5.25} & 58.92\std{4.54} & 37.71\std{5.10} & \second{65.39\std{3.27}} & 52.81\std{7.02} & 62.08\std{7.34} & 57.15\std{4.01} & 52.24\std{5.77} & 58.41\std{4.04} & \best{72.22\std{5.28}} \\
        10 & 66.01\std{8.60} & 76.99\std{9.03} & 76.99\std{6.54} & 67.32\std{10.08} & 80.26\std{11.72} & 67.97\std{6.32} & \second{82.22\std{4.52}} & 77.39\std{8.20} & 69.80\std{7.21} & 76.99\std{10.49} & \best{90.20\std{4.69}} \\
        11 & 93.72\std{3.16} & 95.48\std{2.79} & \second{97.49\std{1.57}} & 96.82\std{1.42} & 93.81\std{3.17} & 94.81\std{1.84} & 93.22\std{3.96} & 94.39\std{3.21} & 93.64\std{2.19} & 95.06\std{1.25} & \best{98.24\std{2.04}} \\

        \midrule
        OA (\%) & 77.73\std{1.97} & 82.64\std{1.72} & 79.52\std{1.93} & 81.15\std{1.08} & \second{83.53\std{1.88}} & 80.14\std{1.42} & 81.72\std{2.77} & 79.91\std{2.11} & 82.98\std{0.80} & 81.29\std{1.50} & \best{85.82\std{0.71}} \\
        AA (\%) & 74.78\std{2.26} & 81.29\std{0.94} & 80.00\std{1.35} & 78.26\std{0.85} & \second{83.19\std{1.63}} & 78.55\std{0.82} & 82.65\std{0.95} & 80.05\std{0.83} & 80.21\std{1.11} & 80.76\std{0.91} & \best{87.55\std{0.97}} \\
        $\kappa \times 100$ & 71.34\std{2.49} & 77.63\std{2.06} & 73.81\std{2.31} & 75.54\std{1.32} & \second{78.82\std{2.25}} & 74.57\std{1.67} & 76.72\std{3.18} & 74.41\std{2.49} & 78.02\std{0.98} & 75.97\std{1.77} & \best{81.69\std{0.93}} \\
        \bottomrule
    \end{tabular}
    }
    \caption{Classification results on the MUUFL dataset. The best result in each row is shown in bold and the second-best result is underlined. When the mean values are identical, the result with a smaller standard deviation is regarded as better.}
    \label{tab:muufl_results}
\end{table*}

\begin{table*}[t]
    \centering
    \footnotesize
    \setlength{\aboverulesep}{0pt}
    \setlength{\belowrulesep}{0pt}
    \setlength{\tabcolsep}{0.65mm}
    \renewcommand{\arraystretch}{1.35}

    \resizebox{\linewidth}{!}{%
    \begin{tabular}{c c c c c c c c c c c c}
        \toprule
        \multirow{2}{*}{Class} & \multicolumn{11}{c}{Methods} \\
        \cmidrule(lr){2-12}
        & \begin{tabular}[c]{@{}c@{}}FusAtNet\\CVPR20\end{tabular}
        & \begin{tabular}[c]{@{}c@{}}CouCNN\\TGRS20\end{tabular}
        & \begin{tabular}[c]{@{}c@{}}CCR-Net\\TGRS22\end{tabular}
        & \begin{tabular}[c]{@{}c@{}}CALC\\IF23\end{tabular}
        & \begin{tabular}[c]{@{}c@{}}CrossHL\\TGRS24\end{tabular}
        & \begin{tabular}[c]{@{}c@{}}DPMamba\\IJCAI25\end{tabular}
        & \begin{tabular}[c]{@{}c@{}}DiffCLIP\\AAAI25\end{tabular}
        & \begin{tabular}[c]{@{}c@{}}MSAF\\TIP26\end{tabular}
        & \begin{tabular}[c]{@{}c@{}}E-Mamba\\IF26\end{tabular}
        & \begin{tabular}[c]{@{}c@{}}S3Diffuser\\IF26\end{tabular}
        & Ours \\
        \midrule

        1 & 92.50\std{3.51} & 91.48\std{3.45} & 91.04\std{6.43} & 93.32\std{4.24} & \second{94.91\std{4.10}} & 93.37\std{3.11} & 86.29\std{6.62} & 92.48\std{3.78} & \best{97.51\std{0.68}} & 88.89\std{1.57} & 91.06\std{2.22} \\
        2 & 95.39\std{2.36} & 92.53\std{4.46} & 90.16\std{4.48} & 92.63\std{2.98} & 95.54\std{4.69} & 91.27\std{5.02} & 85.59\std{5.13} & 92.04\std{4.84} & \best{97.32\std{2.83}} & 88.74\std{4.26} & \second{97.11\std{4.07}} \\
        3 & 99.07\std{0.77} & 99.76\std{0.18} & \second{99.88\std{0.17}} & 99.43\std{0.60} & 99.49\std{0.46} & 99.43\std{0.47} & 99.64\std{0.28} & 99.67\std{0.15} & 99.61\std{0.24} & 98.05\std{1.24} & \best{100.00\std{0.00}} \\
        4 & 94.22\std{2.64} & \best{99.19\std{0.53}} & 97.76\std{2.56} & 94.94\std{4.35} & 97.02\std{2.24} & 94.35\std{2.34} & 92.92\std{2.82} & 95.09\std{2.61} & \second{98.65\std{0.32}} & 83.61\std{4.85} & 96.89\std{2.17} \\
        5 & 98.18\std{0.68} & 98.98\std{0.83} & 98.96\std{0.60} & 99.87\std{0.14} & 99.80\std{0.40} & 98.89\std{0.69} & \second{99.98\std{0.03}} & 99.16\std{0.55} & 99.95\std{0.07} & 99.42\std{0.58} & \best{100.00\std{0.00}} \\
        6 & 86.10\std{3.83} & 94.37\std{4.56} & 88.14\std{0.93} & 91.39\std{4.03} & 94.10\std{4.41} & 95.59\std{4.47} & 95.19\std{5.40} & 95.86\std{3.25} & \second{96.00\std{3.37}} & 94.03\std{4.50} & \best{97.76\std{1.63}} \\
        7 & 89.74\std{3.73} & 92.62\std{4.00} & 89.50\std{4.52} & 93.73\std{3.99} & 92.47\std{0.76} & 94.78\std{4.22} & 94.94\std{3.91} & 96.22\std{2.31} & \best{97.87\std{1.57}} & 85.95\std{8.14} & \second{97.04\std{1.48}} \\
        8 & 70.18\std{4.09} & 83.29\std{4.39} & 86.57\std{5.60} & \best{93.03\std{3.25}} & 82.64\std{4.95} & 83.87\std{6.86} & 82.08\std{6.90} & 81.43\std{5.48} & 78.65\std{3.90} & 79.54\std{0.97} & \second{86.84\std{5.65}} \\
        9 & 80.03\std{5.47} & 80.00\std{3.16} & 61.21\std{7.43} & 74.12\std{10.56} & \best{88.25\std{3.12}} & 72.36\std{15.66} & \second{87.09\std{4.03}} & 81.57\std{6.80} & 83.42\std{2.84} & 83.40\std{2.64} & 83.44\std{3.87} \\
        10 & 86.33\std{6.35} & 87.03\std{2.72} & 79.16\std{10.10} & 76.83\std{7.24} & 89.34\std{6.59} & 85.63\std{5.02} & 88.74\std{8.81} & 86.62\std{3.61} & 91.75\std{7.49} & \second{93.22\std{2.46}} & \best{95.66\std{3.32}} \\
        11 & 76.80\std{3.37} & 93.03\std{3.23} & 80.30\std{9.06} & \best{95.92\std{3.56}} & 89.94\std{3.76} & 88.51\std{3.94} & \second{95.12\std{1.19}} & 92.05\std{4.81} & 94.72\std{5.50} & 93.39\std{5.25} & 94.34\std{1.55} \\
        12 & 91.59\std{4.86} & 88.65\std{5.54} & 87.12\std{6.01} & 83.23\std{8.87} & 94.90\std{4.43} & \best{96.14\std{1.34}} & 86.77\std{11.53} & 92.52\std{2.08} & 93.87\std{2.49} & 94.23\std{2.36} & \second{95.43\std{3.50}} \\
        13 & 86.38\std{7.83} & \second{97.95\std{1.31}} & 90.07\std{1.56} & \best{98.18\std{1.81}} & 96.67\std{2.41} & 91.16\std{4.72} & 95.90\std{2.17} & 92.67\std{2.10} & 93.39\std{2.59} & 90.43\std{4.43} & 97.04\std{2.17} \\
        14 & 96.28\std{2.75} & \best{100.00\std{0.00}} & 98.69\std{1.66} & \best{100.00\std{0.00}} & 99.85\std{0.12} & \second{99.90\std{0.12}} & \best{100.00\std{0.00}} & 99.85\std{0.20} & \second{99.90\std{0.12}} & \best{100.00\std{0.00}} & \best{100.00\std{0.00}} \\
        15 & 93.94\std{9.09} & 99.24\std{1.52} & 99.46\std{0.48} & 96.86\std{6.05} & \best{100.00\std{0.00}} & 99.40\std{0.78} & 99.78\std{0.44} & \second{99.94\std{0.08}} & \best{100.00\std{0.00}} & 95.21\std{4.98} & \best{100.00\std{0.00}} \\

        \midrule
        OA (\%) & 88.49\std{1.02} & 92.02\std{0.68} & 87.88\std{2.03} & 91.09\std{1.80} & 93.49\std{0.84} & 91.19\std{2.06} & 91.38\std{1.04} & 92.11\std{0.75} & \second{94.18\std{0.86}} & 90.14\std{1.08} & \best{94.61\std{1.27}} \\
        AA (\%) & 89.12\std{0.94} & 93.21\std{0.71} & 89.20\std{1.69} & 92.23\std{1.56} & 94.33\std{0.73} & 92.31\std{1.81} & 92.67\std{0.77} & 93.14\std{0.62} & \second{94.84\std{0.71}} & 91.21\std{1.20} & \best{95.44\std{1.02}} \\
        $\kappa \times 100$ & 87.56\std{1.10} & 91.37\std{0.74} & 86.90\std{2.19} & 90.37\std{1.95} & 92.96\std{0.91} & 90.47\std{2.23} & 90.68\std{1.12} & 91.47\std{0.81} & \second{93.71\std{0.93}} & 89.34\std{1.17} & \best{94.17\std{1.38}} \\
        \bottomrule
    \end{tabular}
    }
    \caption{Classification results on the Houston 2013 dataset. The best result in each row is shown in bold and the second-best result is underlined. When the mean values are identical, the result with a smaller standard deviation is regarded as better.}
    \label{tab:houston_results}
\end{table*}

\begin{figure*}[!t]
    \centering
    
    \subfloat[Ground truth]{
        \includegraphics[width=0.48\linewidth]{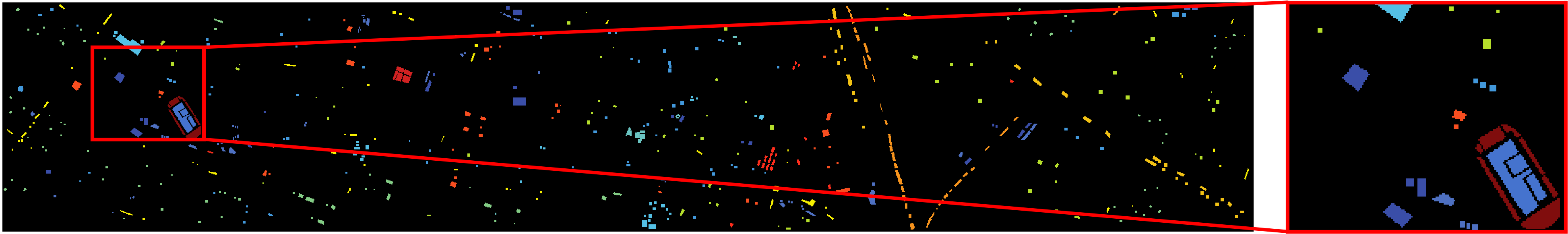}
        \label{fig:houston_map_gt}
    }\hfill%
    \subfloat[FusAtNet]{
        \includegraphics[width=0.48\linewidth]{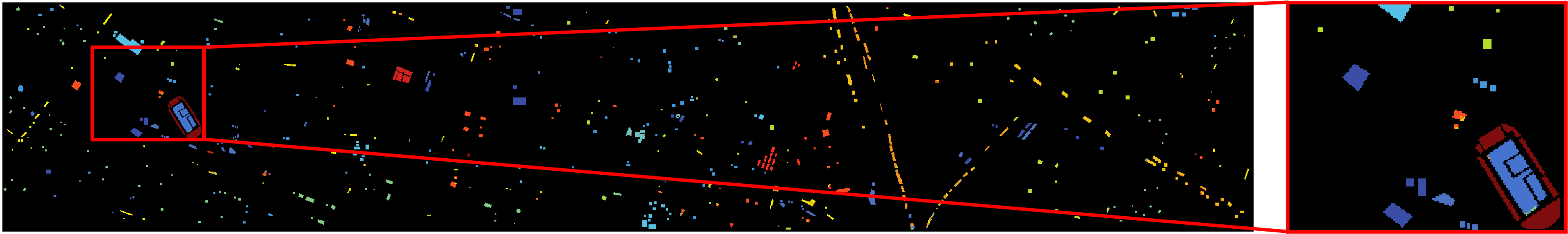}
        \label{fig:houston_map_fusatnet}
    }

    \par\smallskip
    \subfloat[CouCNN]{
        \includegraphics[width=0.48\linewidth]{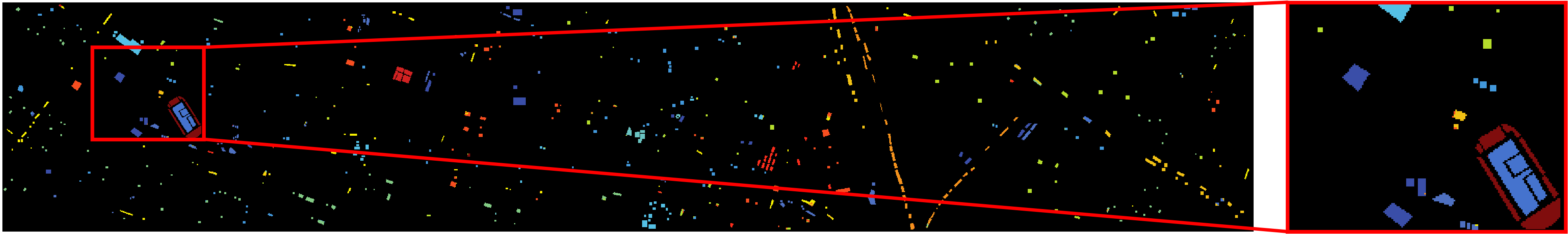}
        \label{fig:houston_map_coucnn}
    }\hfill%
    \subfloat[CCR-Net]{
        \includegraphics[width=0.48\linewidth]{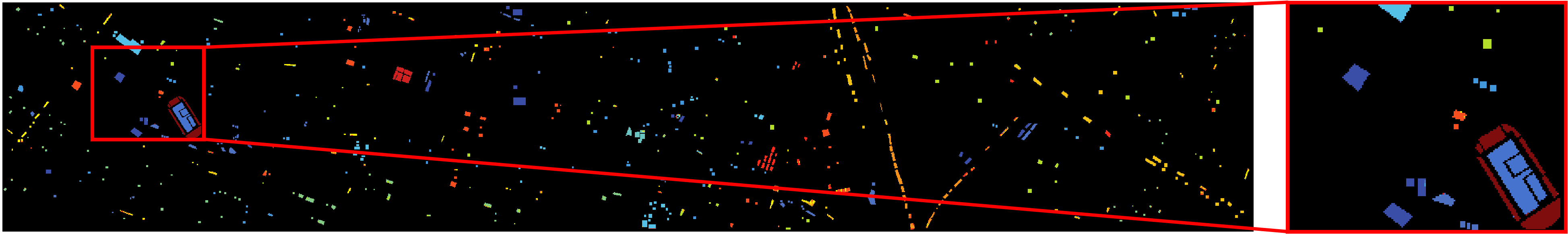}
        \label{fig:houston_map_ccrnet}
    }

    \par\smallskip
    \subfloat[CALC]{
        \includegraphics[width=0.48\linewidth]{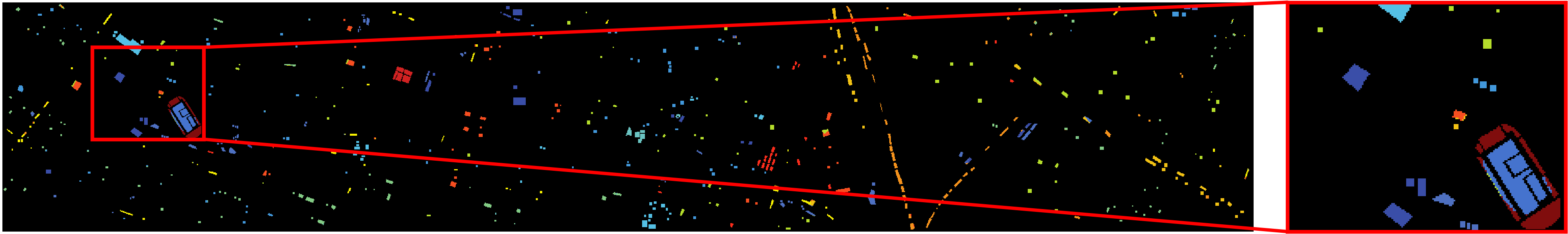}
        \label{fig:houston_map_calc}
    }\hfill%
    \subfloat[CrossHL]{
        \includegraphics[width=0.48\linewidth]{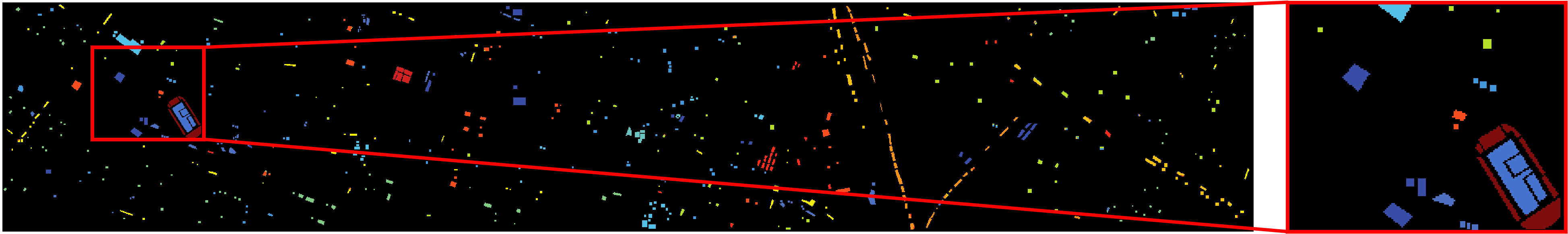}
        \label{fig:houston_map_crosshl}
    }

    \par\smallskip
    \subfloat[DPMamba]{
        \includegraphics[width=0.48\linewidth]{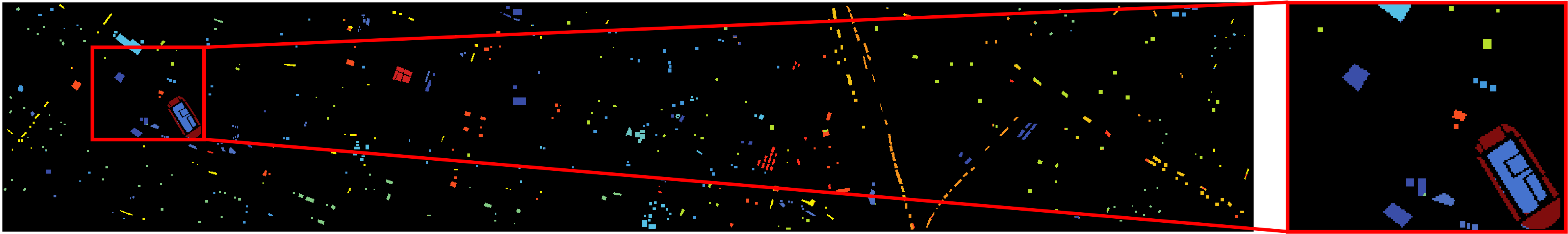}
        \label{fig:houston_map_dpmamba}
    }\hfill%
    \subfloat[DiffCLIP]{
        \includegraphics[width=0.48\linewidth]{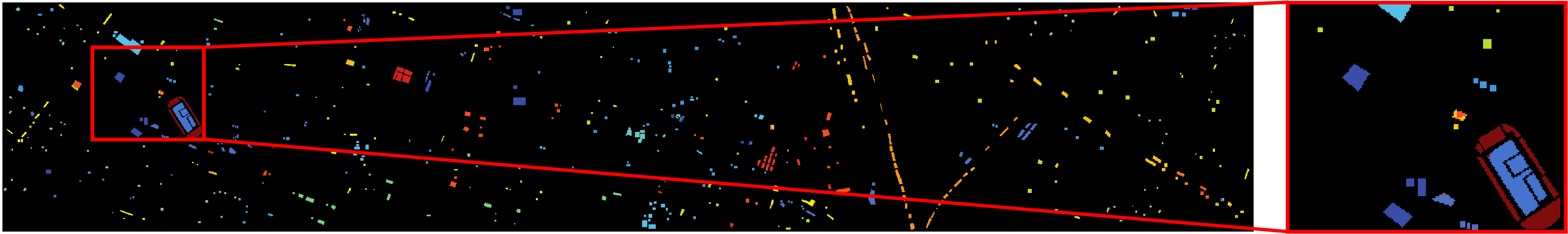}
        \label{fig:houston_map_diffclip}
    }

    \par\smallskip
    \subfloat[MSAF]{
        \includegraphics[width=0.48\linewidth]{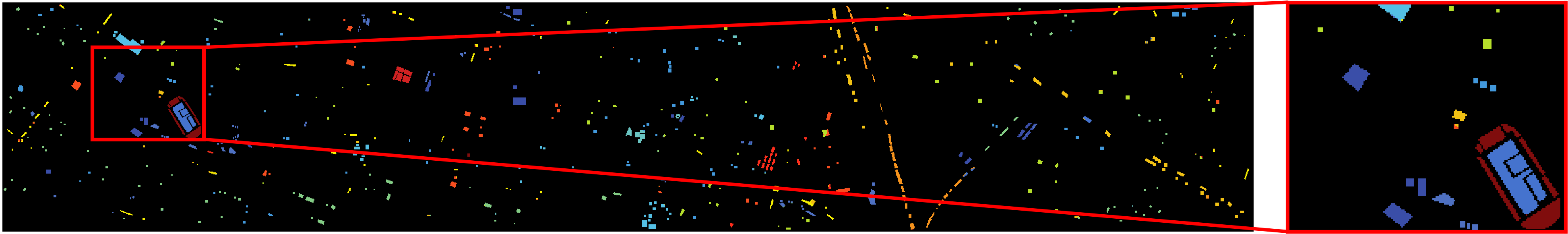}
        \label{fig:houston_map_msaf}
    }\hfill%
    \subfloat[E-Mamba]{
        \includegraphics[width=0.48\linewidth]{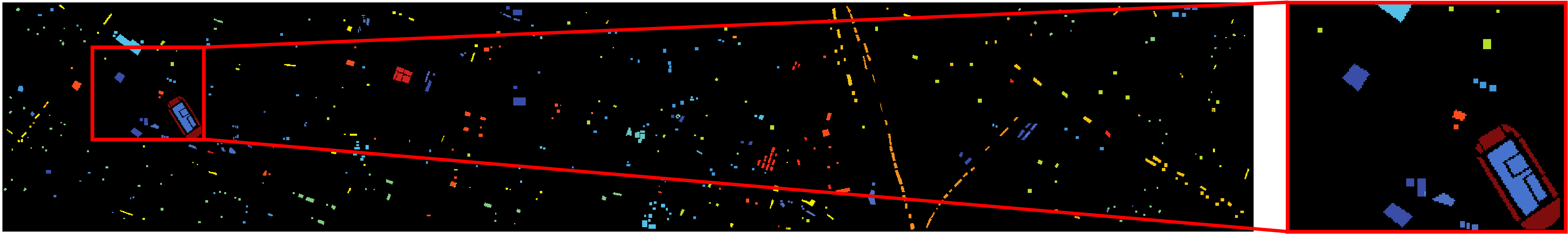}
        \label{fig:houston_map_emamba}
    }

    \par\smallskip
    \subfloat[S3Diffuser]{
        \includegraphics[width=0.48\linewidth]{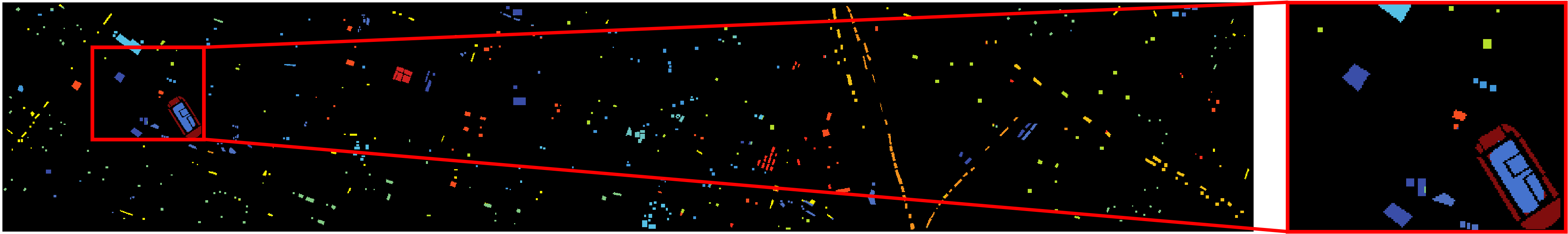}
        \label{fig:houston_map_s3diffuser}
    }\hfill%
    \subfloat[Ours]{
        \includegraphics[width=0.48\linewidth]{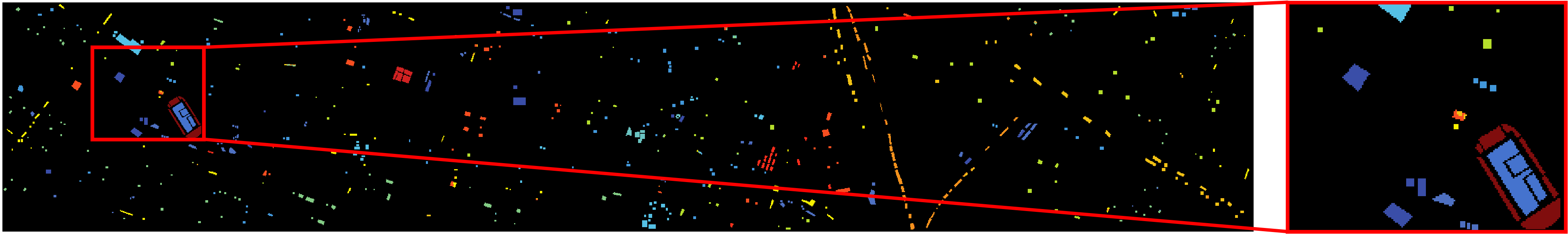}
        \label{fig:houston_map_ours}
    }
    
    \caption{Classification maps obtained by different methods on the Houston 2013 dataset. (a) shows the ground truth, (b)--(k) show the results of comparison methods, and (l) shows the result of Ours.}
    \label{fig:Houston_results}
\end{figure*}

\begin{table*}[t]
    \centering
    \footnotesize
    \setlength{\aboverulesep}{0pt}
    \setlength{\belowrulesep}{0pt}
    \setlength{\tabcolsep}{0.65mm}
    \renewcommand{\arraystretch}{1.35}

    \resizebox{\linewidth}{!}{%
    \begin{tabular}{c c c c c c c c c c c c}
        \toprule
        \multirow{2}{*}{Class} & \multicolumn{11}{c}{Methods} \\
        \cmidrule(lr){2-12}
        & \begin{tabular}[c]{@{}c@{}}FusAtNet\\CVPR20\end{tabular}
        & \begin{tabular}[c]{@{}c@{}}CouCNN\\TGRS20\end{tabular}
        & \begin{tabular}[c]{@{}c@{}}CCR-Net\\TGRS22\end{tabular}
        & \begin{tabular}[c]{@{}c@{}}CALC\\IF23\end{tabular}
        & \begin{tabular}[c]{@{}c@{}}CrossHL\\TGRS24\end{tabular}
        & \begin{tabular}[c]{@{}c@{}}DPMamba\\IJCAI25\end{tabular}
        & \begin{tabular}[c]{@{}c@{}}DiffCLIP\\AAAI25\end{tabular}
        & \begin{tabular}[c]{@{}c@{}}MSAF\\TIP26\end{tabular}
        & \begin{tabular}[c]{@{}c@{}}E-Mamba\\IF26\end{tabular}
        & \begin{tabular}[c]{@{}c@{}}S3Diffuser\\IF26\end{tabular}
        & Ours \\
        \midrule

        1 & 83.09\std{9.65} & \best{96.42\std{0.86}} & 95.17\std{1.85} & 95.81\std{1.22} & 94.84\std{1.67} & 95.23\std{1.53} & 93.17\std{0.98} & 93.96\std{1.55} & \second{96.11\std{1.38}} & 95.11\std{2.18} & 95.83\std{2.17} \\
        2 & 57.35\std{11.22} & 81.33\std{1.40} & 68.51\std{6.94} & 76.86\std{3.91} & 77.53\std{4.82} & \best{88.11\std{2.36}} & \second{86.73\std{2.89}} & 74.49\std{5.67} & 82.83\std{3.36} & 81.54\std{8.86} & 84.31\std{2.31} \\
        3 & 51.39\std{6.94} & 56.02\std{11.64} & 41.50\std{15.05} & \best{74.25\std{7.21}} & 54.57\std{11.60} & 53.46\std{8.14} & 56.97\std{21.64} & 48.38\std{8.34} & 61.89\std{8.07} & \second{64.89\std{11.58}} & 62.67\std{4.06} \\
        4 & 50.98\std{7.48} & 78.60\std{7.65} & 76.02\std{6.54} & \second{89.57\std{2.91}} & 78.94\std{8.41} & 84.58\std{2.02} & 85.04\std{6.16} & 84.08\std{6.12} & 82.62\std{6.32} & 82.81\std{2.50} & \best{90.34\std{2.46}} \\
        5 & 81.28\std{10.65} & 88.92\std{4.67} & 90.50\std{3.87} & 77.17\std{9.97} & 88.04\std{2.94} & 89.83\std{4.28} & \second{95.38\std{2.17}} & 90.50\std{3.73} & 95.01\std{2.42} & 89.80\std{3.75} & \best{96.44\std{0.98}} \\
        6 & 37.63\std{8.97} & 57.77\std{11.03} & 57.24\std{11.82} & 48.87\std{8.05} & 48.26\std{11.88} & \best{67.75\std{7.87}} & 54.84\std{20.64} & \second{61.50\std{10.04}} & 50.01\std{10.42} & 55.07\std{11.25} & 60.76\std{1.56} \\
        7 & 39.91\std{1.97} & \second{72.33\std{3.06}} & 61.97\std{2.73} & 63.41\std{5.30} & 65.96\std{6.36} & 64.76\std{2.40} & 70.28\std{5.63} & 65.31\std{4.01} & 70.65\std{2.89} & 65.21\std{9.04} & \best{77.25\std{2.67}} \\

        \midrule
        OA (\%) & 58.73\std{5.09} & 81.15\std{2.79} & 74.17\std{3.21} & 83.53\std{1.67} & 79.12\std{3.51} & \second{85.58\std{0.38}} & 84.89\std{2.52} & 79.53\std{3.26} & 83.20\std{2.52} & 82.70\std{4.02} & \best{86.90\std{2.21}} \\
        AA (\%) & 57.38\std{1.13} & 75.91\std{1.75} & 70.13\std{1.84} & 75.13\std{1.67} & 72.59\std{2.34} & \second{77.68\std{0.95}} & 77.49\std{1.85} & 74.03\std{0.98} & 77.02\std{1.35} & 76.35\std{1.17} & \best{80.94\std{0.69}} \\
        $\kappa \times 100$ & 46.29\std{5.07} & 74.43\std{3.53} & 65.65\std{3.82} & 77.42\std{2.09} & 71.77\std{4.43} & \second{80.04\std{0.43}} & 79.17\std{3.34} & 72.56\std{4.00} & 76.90\std{3.28} & 76.48\std{4.94} & \best{81.97\std{2.87}} \\
        \bottomrule
    \end{tabular}
    }
    \caption{Classification results on the Augsburg dataset. The best result in each row is shown in bold and the second-best result is underlined. When the mean values are identical, the result with a smaller standard deviation is regarded as better.}
    \label{tab:augsburg_results}
\end{table*}

\begin{table*}[t]
    \centering
    \footnotesize
    \setlength{\aboverulesep}{0pt}
    \setlength{\belowrulesep}{0pt}
    \setlength{\tabcolsep}{0.65mm}
    \renewcommand{\arraystretch}{1.35}

    \resizebox{\linewidth}{!}{%
    \begin{tabular}{c c c c c c c c c c c c}
        \toprule
        \multirow{2}{*}{Class} & \multicolumn{11}{c}{Methods} \\
        \cmidrule(lr){2-12}
        & \begin{tabular}[c]{@{}c@{}}FusAtNet\\CVPR20\end{tabular}
        & \begin{tabular}[c]{@{}c@{}}CouCNN\\TGRS20\end{tabular}
        & \begin{tabular}[c]{@{}c@{}}CCR-Net\\TGRS22\end{tabular}
        & \begin{tabular}[c]{@{}c@{}}CALC\\IF23\end{tabular}
        & \begin{tabular}[c]{@{}c@{}}CrossHL\\TGRS24\end{tabular}
        & \begin{tabular}[c]{@{}c@{}}DPMamba\\IJCAI25\end{tabular}
        & \begin{tabular}[c]{@{}c@{}}DiffCLIP\\AAAI25\end{tabular}
        & \begin{tabular}[c]{@{}c@{}}MSAF\\TIP26\end{tabular}
        & \begin{tabular}[c]{@{}c@{}}E-Mamba\\IF26\end{tabular}
        & \begin{tabular}[c]{@{}c@{}}S3Diffuser\\IF26\end{tabular}
        & Ours \\
        \midrule

        1 & \second{99.00\std{0.48}} & 97.17\std{4.25} & 97.13\std{4.73} & 98.25\std{1.19} & 98.60\std{0.50} & 98.37\std{1.01} & 96.34\std{0.93} & 96.38\std{2.50} & 95.15\std{3.24} & 98.97\std{0.51} & \best{99.51\std{0.13}} \\

        2 & 88.93\std{5.25} & 96.56\std{1.73} & 96.34\std{3.15} & 95.84\std{5.28} & 86.53\std{3.83} & 97.35\std{2.52} & 97.49\std{0.90} & 96.46\std{4.38} & 97.35\std{0.94} & \second{98.25\std{0.83}} & \best{98.45\std{0.87}} \\

        3 & 94.34\std{3.55} & 95.90\std{5.99} & 95.90\std{5.53} & 98.35\std{1.67} & \best{99.11\std{1.10}} & 98.13\std{1.55} & 97.42\std{1.58} & 98.26\std{1.24} & 97.91\std{1.20} & \second{98.80\std{0.99}} & 97.73\std{1.87} \\

        4 & 98.87\std{0.39} & 99.85\std{0.24} & 99.21\std{1.55} & \best{100.00\std{0.00}} & 99.87\std{0.18} & 99.98\std{0.04} & \best{100.00\std{0.00}} & \second{99.99\std{0.01}} & \best{100.00\std{0.00}} & \second{99.99\std{0.01}} & \best{100.00\std{0.00}} \\

        5 & 96.98\std{1.26} & \second{99.77\std{0.35}} & 95.94\std{4.56} & 99.69\std{0.56} & 98.71\std{1.56} & 99.40\std{0.82} & 99.11\std{0.55} & \best{99.87\std{0.14}} & 98.07\std{1.85} & 99.68\std{0.22} & 98.86\std{1.37} \\

        6 & 74.90\std{6.75} & \best{95.38\std{2.80}} & 93.61\std{2.64} & 93.78\std{2.01} & 88.43\std{2.62} & 94.12\std{1.97} & \second{94.74\std{1.71}} & 93.92\std{2.97} & 94.38\std{2.14} & 91.60\std{4.40} & 94.66\std{1.79} \\

        \midrule
        OA (\%) & 94.70\std{0.56} & 98.62\std{0.96} & 96.88\std{1.47} & 98.58\std{0.55} & 96.81\std{0.70} & 98.67\std{0.36} & 98.37\std{0.15} & 98.47\std{0.70} & 97.81\std{1.02} & \second{98.68\std{0.40}} & \best{98.79\std{0.43}} \\

        AA (\%) & 92.17\std{1.06} & 97.44\std{2.27} & 96.36\std{1.67} & 97.65\std{0.88} & 95.21\std{0.47} & \second{97.89\std{0.51}} & 97.52\std{0.12} & 97.48\std{1.33} & 97.14\std{1.18} & 97.88\std{0.64} & \best{98.20\std{0.37}} \\

        $\kappa \times 100$ & 92.94\std{0.74} & 98.16\std{1.30} & 95.85\std{1.94} & 98.11\std{0.74} & 95.75\std{0.92} & 98.23\std{0.48} & 97.83\std{0.20} & 97.96\std{0.94} & 97.07\std{1.36} & \second{98.24\std{0.54}} & \best{98.39\std{0.57}} \\
        \bottomrule
    \end{tabular}
    }
    \caption{Classification results on the Trento dataset. The best result in each row is shown in bold and the second-best result is underlined. When the mean values are identical, the result with a smaller standard deviation is regarded as better.}
    \label{tab:trento_results}
\end{table*}

\begin{figure*}[!t]
    \centering
    
    \subfloat[Ground truth]{
        \includegraphics[width=0.30\linewidth]{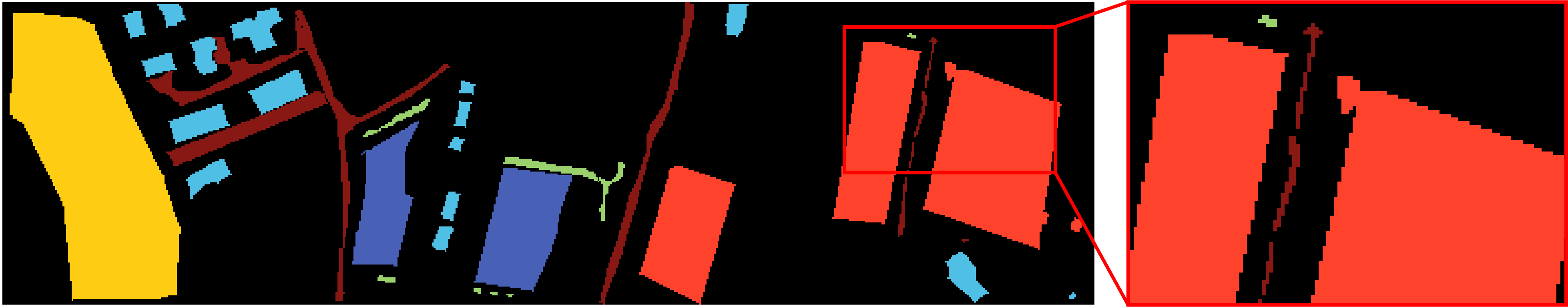}
        \label{fig:trento_map_gt}
    }\hfill%
    \subfloat[FusAtNet]{
        \includegraphics[width=0.30\linewidth]{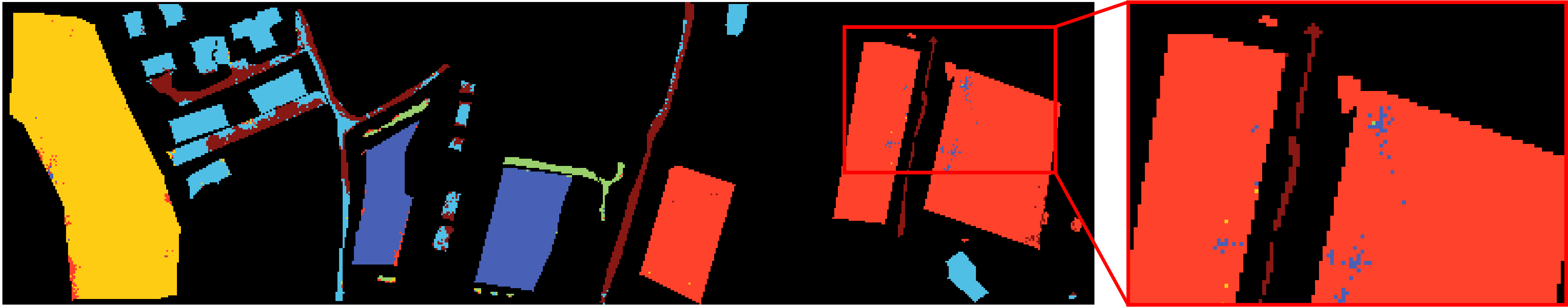}
        \label{fig:trento_map_fusatnet}
    }\hfill%
    \subfloat[CouCNN]{
        \includegraphics[width=0.30\linewidth]{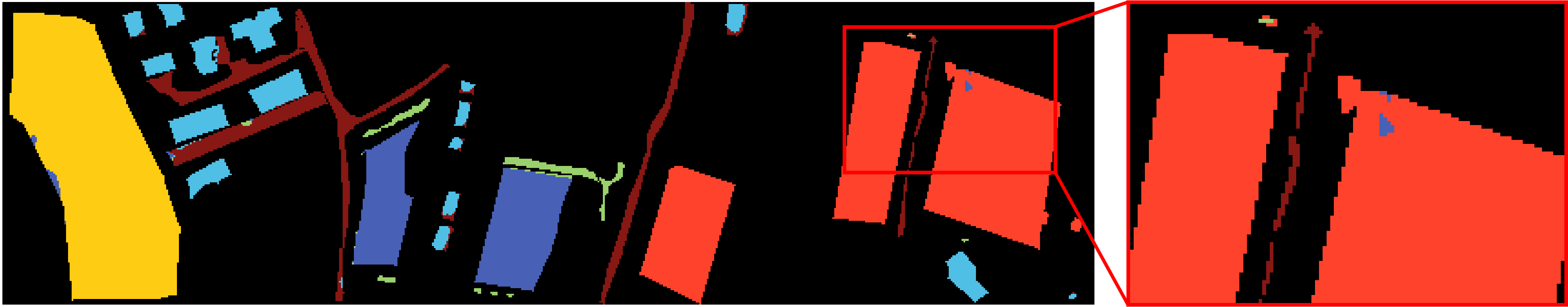}
        \label{fig:trento_map_coucnn}
    }%
    \par\smallskip
    
    \subfloat[CCR-Net]{
        \includegraphics[width=0.30\linewidth]{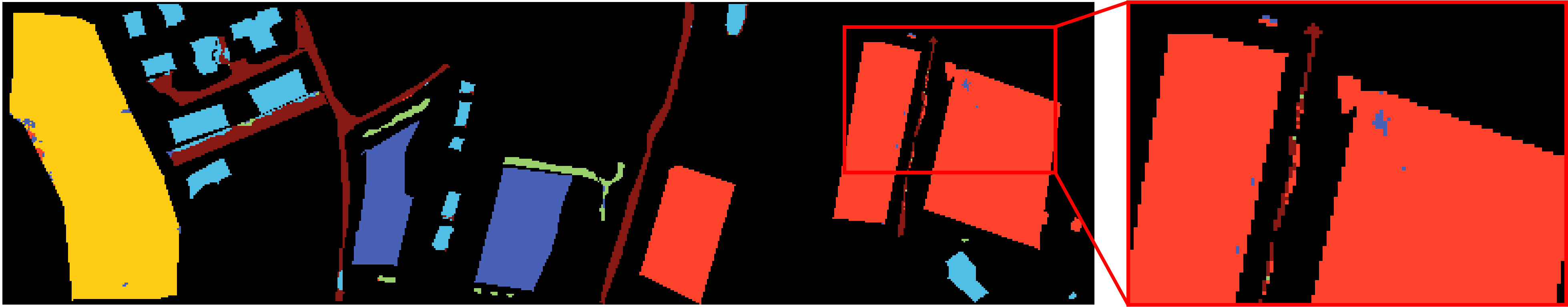}
        \label{fig:trento_map_ccrnet}
    }\hfill%
    \subfloat[CALC]{
        \includegraphics[width=0.30\linewidth]{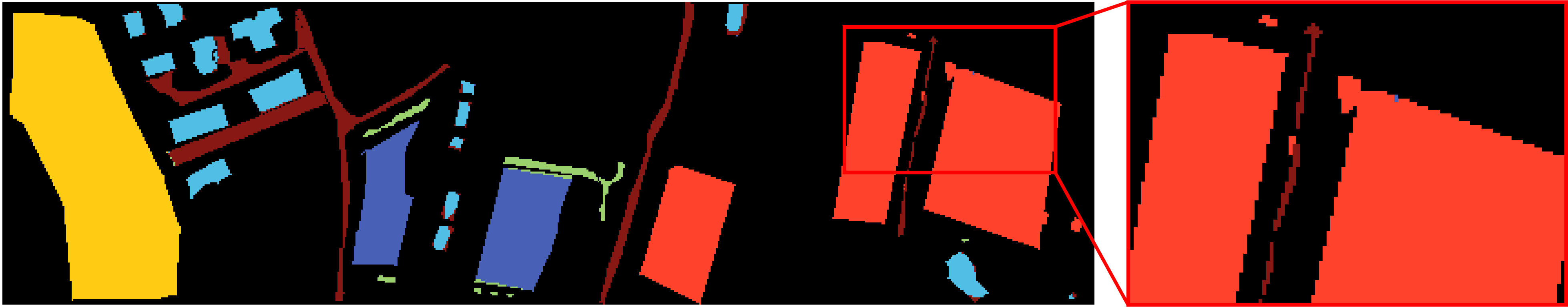}
        \label{fig:trento_map_calc}
    }\hfill%
    \subfloat[CrossHL]{
        \includegraphics[width=0.30\linewidth]{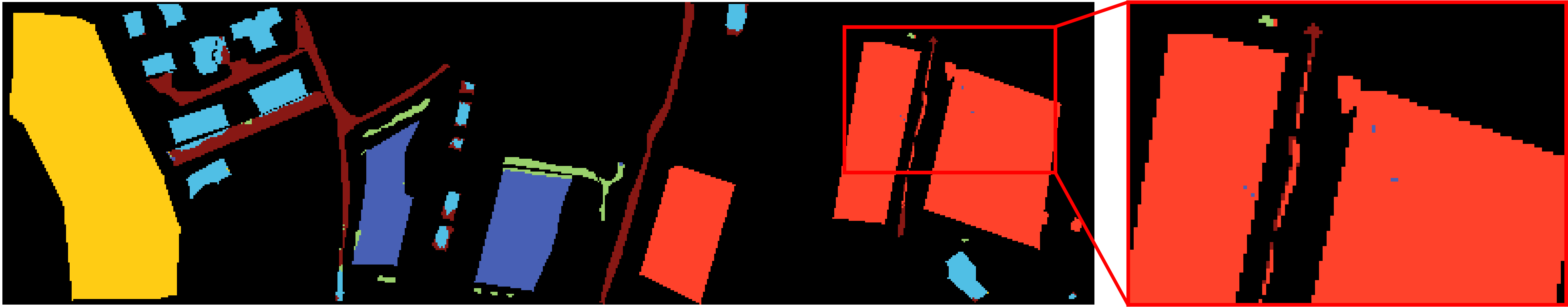}
        \label{fig:trento_map_crosshl}
    }%
    \par\smallskip
    \subfloat[DPMamba]{
        \includegraphics[width=0.30\linewidth]{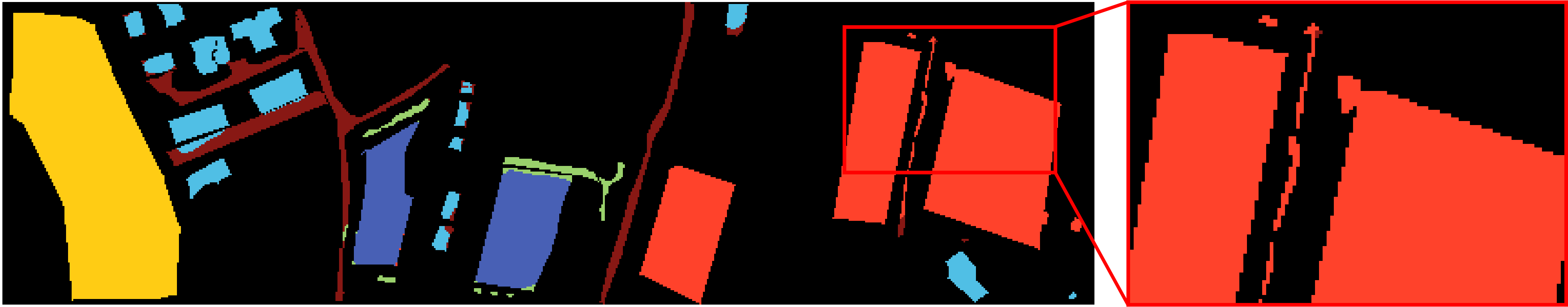}
        \label{fig:trento_map_dpmamba}
    }\hfill%
    \subfloat[DiffCLIP]{
        \includegraphics[width=0.30\linewidth]{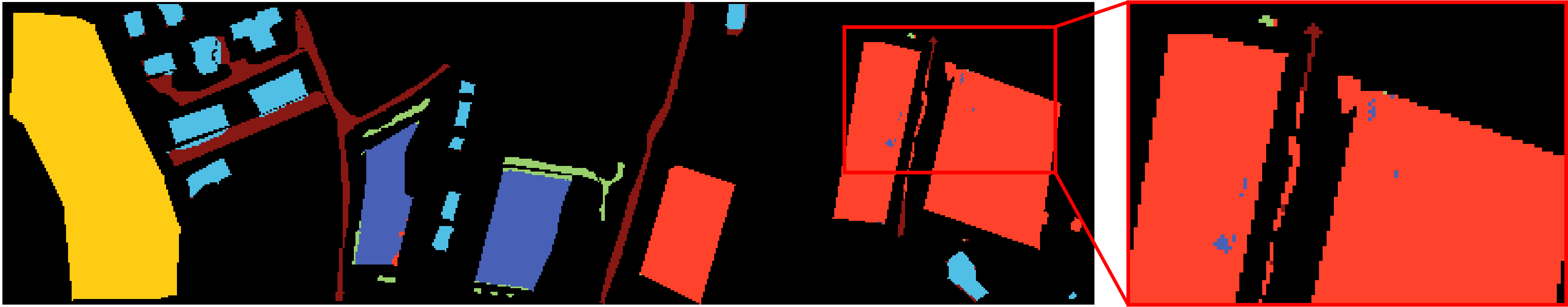}
        \label{fig:trento_map_diffclip}
    }\hfill%
    \subfloat[MSAF]{
        \includegraphics[width=0.30\linewidth]{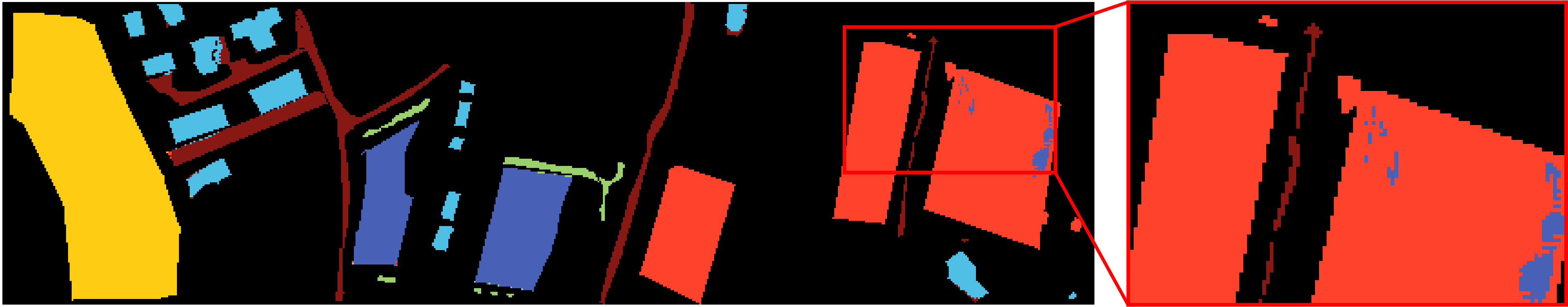}
        \label{fig:trento_map_msaf}
    }%
    \par\smallskip
    
    \subfloat[E-Mamba]{
        \includegraphics[width=0.30\linewidth]{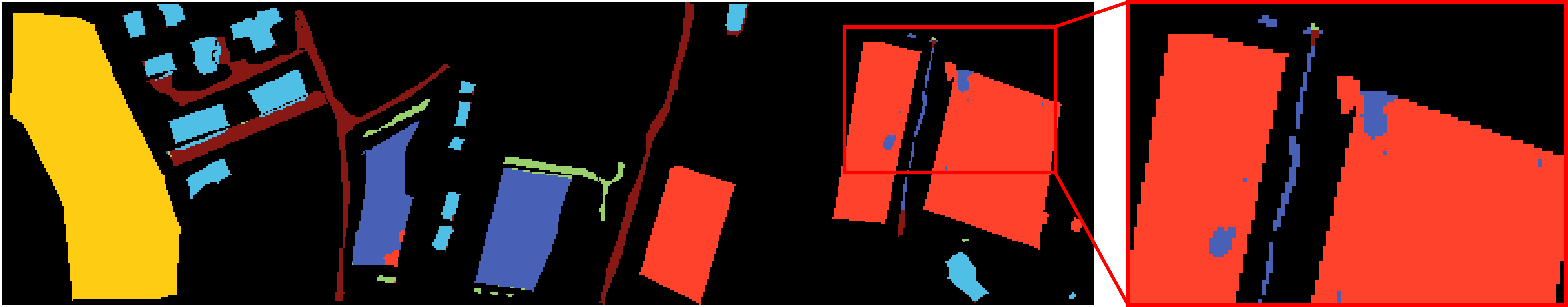}
        \label{fig:trento_map_emamba}
    }\hfill%
    \subfloat[S3Diffuser]{
        \includegraphics[width=0.30\linewidth]{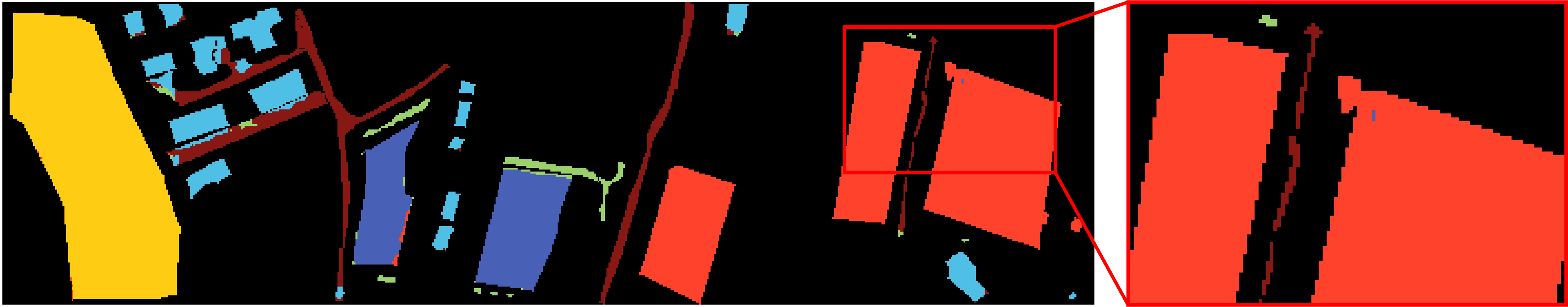}
        \label{fig:trento_map_s3diffuser}
    }\hfill%
    \subfloat[Ours]{
        \includegraphics[width=0.30\linewidth]{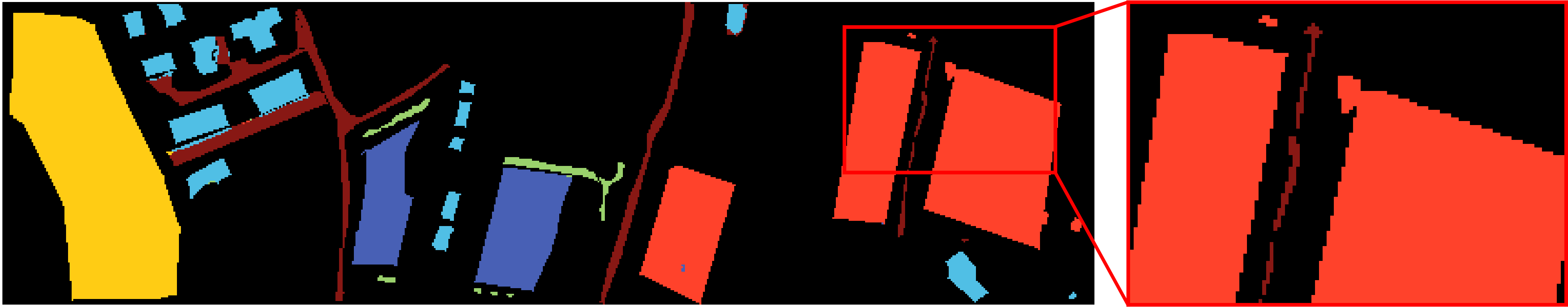}
        \label{fig:trento_map_ours}
    }%
    
    \caption{Classification maps obtained by different methods on the Trento dataset. (a) shows the ground truth, (b)--(k) show the results of comparison methods, and (l) shows the result of Ours.}
    \label{fig:trento_results}
\end{figure*}

\paragraph{MUUFL Dataset.} Table~\ref{tab:muufl_results} presents the classification results on the MUUFL dataset. Our method ranks first in all three global metrics, achieving 85.82\% OA, 87.55\% AA, and 81.69 in $\kappa \times 100$. Compared with the strongest competing method CrossHL, our method improves OA, AA, and $\kappa$ by 2.29 and 4.36 percentage points in OA and AA, respectively, and by 2.87 in $\kappa \times 100$. The improvement in AA is particularly larger than that in OA, indicating that the proposed method does not merely improve the majority classes, but brings more balanced recognition performance across categories. This is important for MUUFL because the dataset contains diverse urban materials and strong class imbalance, where methods that rely on direct feature fusion or boundary-only discrimination may easily favor dominant or visually salient categories. From the class-wise results, our method achieves the best accuracy on 7 out of 11 classes, including classes 2, 4, 5, 7, 9, 10, and 11, and obtains second-best performance on classes 1 and 3. The improvements on classes 9 and 10 are especially notable: our method reaches 72.22\% and 90.20\%, while the corresponding second-best results are 65.39\% and 82.22\%. These results suggest that the proposed class-discriminative OT Flow Matching and boundary-band transition modeling are effective for categories that suffer from spectral ambiguity and boundary uncertainty. By contrast, some competing methods perform well only on a subset of categories. For example, CALC achieves strong results on classes 1, 4, 6, and 8, while CrossHL performs well on class 2 and class 9, but neither of them maintains the same level of balanced performance across all categories. Compared with diffusion-based methods, our method exceeds DiffCLIP and S3Diffuser by 4.10 and 4.53 percentage points in OA, respectively. This further indicates that modeling class-conditional shared distributions through deterministic flow provides a more task-aligned representation refinement process for MUUFL. The visual results in Fig.~\ref{fig:muufl_results} support this observation. Compared with the competing methods, our classification map contains fewer isolated misclassified pixels and exhibits more spatially coherent regions in both the full scene and the enlarged area. These visual results indicate that the proposed method effectively suppresses local classification noise while preserving fine-grained class boundaries.

\paragraph{Houston 2013 Dataset.} Table~\ref{tab:houston_results} reports the quantitative comparison on the Houston 2013 dataset. Our method achieves the best overall performance, with 94.61\% OA, 95.44\% AA, and 94.17 in $\kappa \times 100$. Compared with the second-best method E-Mamba, our method improves OA, AA, and $\kappa$ by 0.43 and 0.60 percentage points in OA and AA, respectively, and by 0.46 in $\kappa \times 100$. Although the improvement margin is not very large, the advantage is consistent across all three global metrics, indicating that the proposed shared-space OT Flow Matching framework improves both overall correctness and balanced class-level recognition. From the class-wise results, our method obtains the best or tied-best accuracy on classes 3, 5, 6, 10, 14, and 15, and achieves second-best performance on classes 2, 7, 8, and 12. This suggests that the proposed method is not driven by a few dominant categories, but provides competitive recognition ability across multiple urban land-cover types. It is worth noting that several comparison methods show strong performance on specific classes, such as CALC on classes 8, 11, and 13, and E-Mamba on classes 1, 2, and 7. However, their advantages are less consistent across the entire dataset. In contrast, our method achieves the best global metrics by maintaining a better balance between easy classes with clear spectral-structural patterns and difficult classes with high inter-class similarity. Compared with diffusion-based methods, DiffCLIP and S3Diffuser obtain 91.38\% and 90.14\% OA, respectively, which are 3.23 and 4.47 percentage points lower than our method. This shows that deterministic shared-space flow modeling is more suitable for discriminative HSI-LiDAR classification than diffusion-style feature refinement in this setting. The visual comparison in Fig.~\ref{fig:Houston_results} further demonstrates the advantage of our method in this sparsely labeled scene. In the enlarged region, our method produces fewer scattered false predictions than most competing methods. The cleaner spatial structures suggest that the proposed framework can better distinguish small targets and elongated regions by effectively exploiting complementary spectral and spatial information.

\paragraph{Augsburg Dataset.} Table~\ref{tab:augsburg_results} reports the classification results on the Augsburg dataset. Compared with the other three datasets, Augsburg is more challenging for several methods, as reflected by the lower overall accuracy and larger performance gaps among methods. Our method achieves the best overall performance, with 86.90\% OA, 80.94\% AA, and 81.97 in $\kappa \times 100$. Compared with the second-best method DPMamba, our method improves OA, AA, and $\kappa$ by 1.32 and 3.26 percentage points in OA and AA, respectively, and by 1.93 in $\kappa \times 100$. The larger gain in AA indicates that our method improves the recognition of hard or less dominant categories more effectively, rather than only increasing the total number of correctly classified samples. From the class-wise results, our method achieves the best accuracy on classes 4, 5, and 7. In particular, it reaches 90.34\% on class 4 and 77.25\% on class 7, outperforming the corresponding second-best methods by 0.77 and 4.92 percentage points, respectively. Although DPMamba performs best on classes 2 and 6, CALC performs best on class 3, and CouCNN performs best on class 1, these methods do not achieve the best overall balance. Our method is not the best on every single category, but it obtains the highest OA, AA, and $\kappa$, which indicates stronger cross-class robustness. This result is important because Augsburg has different scene characteristics from the other benchmark datasets, and the consistent global advantage suggests that the proposed shared-space distribution modeling has good cross-scene generalization ability. The visual results in Fig.~\ref{fig:augsburg_results_main} show that our method generates cleaner and more spatially consistent classification regions. In the enlarged area, it reduces boundary leakage and fragmented predictions compared with the competing methods.

\paragraph{Trento Dataset.} Table~\ref{tab:trento_results} summarizes the results on the Trento dataset. This dataset is relatively saturated, and most advanced methods already achieve high classification accuracy. Even under this condition, our method still obtains the best global performance, with 98.79\% OA, 98.20\% AA, and 98.39 in $\kappa \times 100$. Compared with the second-best results, our method improves OA by 0.11 percentage points over S3Diffuser, AA by 0.31 percentage points over DPMamba, and $\kappa \times 100$ by 0.15 over S3Diffuser. The improvements are smaller than those on MUUFL and Augsburg, but they are consistent across all global metrics. This indicates that the proposed method can still refine multimodal representations when the dataset is already close to performance saturation. Our method achieves the highest class-wise accuracies on classes 1 and 2, at 99.51\% and 98.45\%, respectively. It ties at 100.00\% on class 4 with CALC, DiffCLIP, and E-Mamba. CrossHL and MSAF lead on classes 3 and 5, respectively. On class 6, CouCNN and DiffCLIP reach 95.38\% and 94.74\%, respectively, and our method reaches 94.66\%. Fig.~\ref{fig:trento_results} shows the corresponding classification maps. Since the quantitative performance of most methods on Trento is already high, the visual differences are generally small. Nevertheless, our method maintains clean regional predictions and does not introduce obvious additional fragmentation, which is consistent with its best global quantitative results.

\end{document}